\documentclass[final,3p,numbers]{elsarticle}

\journal{Artificial Intelligence}

\usepackage{amsmath,amssymb,amsthm}
\usepackage{graphicx}
\usepackage{hyperref}

\usepackage{xspace}
\usepackage{wasysym}
\usepackage{latexsym}
\usepackage{bm}  %
\usepackage{url}
\usepackage{paralist}
\usepackage{algorithm}
\usepackage{algorithmic}

\usepackage{tikz}
\usetikzlibrary{positioning,decorations.pathreplacing,arrows.meta}

\providecommand{\llbracket}{\mathopen{[\mkern-3mu[}}
\providecommand{\rrbracket}{\mathclose{]\mkern-3mu]}}

\newtheorem{proposition}{Proposition}
\newtheorem{lemma}{Lemma}
\newtheorem{theorem}{Theorem}

\newcommand{\A}{\mathcal{A}}

\newcommand{\I}{\mathcal{I}} 
 \renewcommand{\L}{\mathcal{L}}

 \newcommand{\R}{\mathcal{R}}
 \newcommand{\T}{\mathcal{T}}
\newcommand{\U}{\mathcal{U}}

\newcommand{\limp}{\mathbin{\rightarrow}}

\newcommand{\Next}{\Circle} %
\newcommand{\Wnext}{\CIRCLE} %
\newcommand{\Until}{\mathop{\U}}
\newcommand{\Release}{\mathop{\R}}
\newcommand{\true}{\mathit{true}}
\newcommand{\Last}{\mathit{Last}}
\newcommand{\length}{\mathit{length}}
\newcommand{\last}{\mathit{last}}
\newcommand{\first}{\mathit{first}}
\newcommand{\nnf}{\mathit{nnf}}
\newcommand{\CL}{\mathit{CL}}
\newcommand{\false}{\mathit{false}}

\newcommand{\BOX}[1]{ [#1]}
\newcommand{\DIAM}[1]{\langle #1 \rangle}

\newcommand{\LTL}{{\sc ltl}\xspace}
\newcommand{\LTLf}{{\sc ltl}$_f$\xspace}

\newcommand{\PPLTL}{{\sc ppltl}\xspace}
\newcommand{\LDL}{{\sc ldl}\xspace}
\newcommand{\LDLf}{{\sc ldl}$_f$\xspace}
\newcommand{\ALDLf}{{\sc aldl}$_f$\xspace}
\newcommand{\RE}{{\sc re}\xspace}
\newcommand{\PDL}{{\sc pdl}\xspace}

\newcommand{\FOL}{{\sc fol}\xspace}
\newcommand{\MSO}{{\sc mso}\xspace}

\newcommand{\AFA}{{\sc afa}\xspace}
\newcommand{\NFA}{{\sc nfa}\xspace}
\newcommand{\DFA}{{\sc dfa}\xspace}

\newcommand{\fol}{\mathit{fol}}

\newcommand{\Nat}{{\rm I\kern-.23em N}}
\newcommand{\Prop}{\mathbb{P}}
\newcommand{\AgentP}{\mathbb{A}}
\newcommand{\EnvP}{\mathbb{E}}
\newcommand{\done}{\mathsf{done}}

\newcommand{\Tail}{\mathit{Tail}}
\newcommand{\blank}{\mathit{blank}}

\newcommand{\PreAdv}{\mathit{PreAdv}}
\newcommand{\Win}{\mathit{Win}}
\newcommand{\tr}{\mathit{tr}}

\usepackage{xcolor}

\begin{document}

\begin{frontmatter}

\title{Linear Temporal Logics on
Finite Traces:\\ Automata-Theoretic Reasoning and Synthesis}
\author[oxford,sapienza]{Giuseppe De Giacomo\corref{cor1}}
\ead{giuseppe.degiacomo@cs.ox.ac.uk}
\cortext[cor1]{Corresponding author}

\author[rice]{Moshe Y. Vardi}
\ead{vardi@cs.rice.edu}

\affiliation[oxford]{
    organization={University of Oxford},
    city={Oxford},
    country={UK}
}
\affiliation[sapienza]{
    organization={Sapienza University of Rome},
    city={Rome},
    country={Italy}
}
\affiliation[rice]{
    organization={Rice University},
    city={Houston},
    state={TX},
    country={USA}
}

\begin{abstract}
Linear Temporal Logic on finite traces (\LTLf) provides a natural declarative language for specifying tasks, constraints, and desired behaviors over finite executions. In this paper, we develop an automata-theoretic approach to reasoning and synthesis in \LTLf. We present translations of \LTLf formulas into alternating, nondeterministic, and deterministic finite automata, and show how these constructions support reasoning through automata nonemptiness and synthesis through reachability games. Reasoning in \LTLf has the same computational complexity as in classical \LTL and benefits from essentially the same well-established automata-theoretic techniques. More significantly, although \LTLf synthesis is 2EXPTIME-complete, as is classical \LTL synthesis, it relies on the simpler determinization of finite-word automata and symbolic reachability games, enabling increasingly effective implementations. We then introduce Linear Dynamic Logic on finite traces (\LDLf), which extends \LTLf with regular-expression modalities and captures the full expressive power of regular languages. We show that the automata-theoretic constructions and techniques developed for \LTLf extend to \LDLf, preserving the same computational complexity and the potential for similarly effective reasoning and synthesis algorithms.

\end{abstract}


\end{frontmatter}

\section{Introduction}\label{sec:introduction}

Several research areas of AI have been attracted by the simplicity and
naturalness of Linear Time Logic (\LTL) \cite{Pnueli77} for temporal
specification of the course of actions of an agent or a system of agents
\cite{FHMV95}. In particular, in reasoning about actions and planning,
\LTL has often been used as a specification mechanism for temporally extended
goals \cite{BacchusK96,DeGiacomoV99,CalvaneseGV02,PatriziLGG11,FelliGL12},
for constraints on plans \cite{BacchusK96,BacchusK00,Gabaldon:2004td},
and for expressing preferences and soft constraints
\cite{Bienvenu:2006tx,BienvenuFM11,SohrabiBM11}.

Quite often, especially in the context of temporal constraints and
preferences, \LTL formulas are used to express properties or
constraints on \emph{finite} traces of actions/states, even though
the standard semantics of \LTL is defined on infinite traces
\cite{Pnueli77}. Indeed, specifications requiring an agent to
\emph{complete a task} are naturally expressed over finite traces,
where the execution terminates once the task has been accomplished.
Similarly, in the area of Business Process Management
\cite{vanderAalst:2009jr,Pesic:2010ul}, variants of \LTL are used to
specify processes declaratively, but these variants are interpreted
over finite traces. The distinction between interpreting \LTL over
finite and infinite traces is significant, both semantically and
computationally, and deserves careful consideration.

In this paper\footnote{
The present work substantially extends and revises our earlier conference papers~\cite{DegVa13,DegVa15}.
The \AFA construction for \LDLf presented here was developed subsequently and appears in later works, including~\cite{BDP18}.}, we study \LTL interpreted over finite traces, referred
to as \LTLf, Linear Temporal Logic on finite traces. \LTLf retains
the familiar syntax and temporal operators of \LTL, including next,
eventually, always, and until, but interprets them over finite
sequences of propositional interpretations. This seemingly simple
change has substantial consequences. For example, the last position
of a trace becomes explicitly definable, the distinction between
strong and weak next becomes essential, and some temporal properties
that are distinct over infinite traces become equivalent over finite
ones. At the same time, \LTLf provides a natural language for
describing tasks that need to be completed.

The connection between \LTLf and finite-state automata provides
the basis for an automata-theoretic approach to reasoning and
synthesis. Every \LTLf formula can be translated into an equivalent
finite automaton that accepts exactly the traces satisfying the
formula. In particular, an \LTLf formula can be translated into an
alternating finite automaton of linear size, which can in turn be
transformed into a nondeterministic finite automaton of at most
exponential size, essentially following the classical automata
construction used in \LTL model checking \cite{VardiW86,Baier:2008vh}.
The nondeterministic automaton can then be determinized, yielding
a deterministic finite automaton of at most doubly exponential
size. Unlike automata on infinite words, determinization of
finite automata can be performed using the simple subset
construction, without resorting to the much more involved
constructions required for automata on infinite words
\cite{Vardi07}. Hence,  despite their worst-case exponential blow-ups,
both constructions are often practically feasible: the former
benefits from the symbolic techniques developed for model checking,
while the latter rarely exhibits its worst-case blow-up in practice
\cite{TabakovV05,ArmoniEtAl06,RozierV12,TabakovRV12}.
These constructions provide a fundamental bridge between declarative
temporal specifications and finite-state machines, and form the
basis for both reasoning and synthesis.

For \emph{reasoning}, the automata-theoretic approach reduces satisfiability
to automata nonemptiness. By constructing the nondeterministic
automaton on the fly, satisfiability can be decided in polynomial
space. Validity and logical implication can be reduced to
satisfiability, yielding PSPACE-complete decision problems.
The same approach also supports \emph{model checking}, by combining
the automaton associated with a specification with a finite-state
representation of the system whose executions are to be checked.
Model checking is polynomial in the size of the transition system
and PSPACE-complete in the size of the specification.
These complexity bounds coincide with those for classical \LTL,
and the corresponding algorithms benefit from essentially the
same well-established automata-theoretic and symbolic techniques,
with somewhat simpler automata constructions in the finite-trace
setting. Thus, automata provide a uniform and practically effective
computational framework for the main reasoning tasks associated
with \LTLf.

Beyond reasoning, a particularly important problem is
\emph{synthesis}: constructing a system or controller that
satisfies a given temporal specification. Synthesis can be formulated by partitioning the
propositions into those controlled by the system and those
controlled by the environment. The objective is to determine
whether the system has a strategy for choosing its propositions
over time so as to guarantee that the specification is satisfied
on a finite execution, regardless of the choices made by the
environment. If such a strategy exists, the synthesis procedure
should construct one.

This problem is closely related to the classical Church
realizability problem \cite{Chu63,Vard96,PnueliR89}, but
finite-trace semantics leads to a particularly simple and
effective automata-theoretic solution. Once an \LTLf specification
has been translated into a deterministic finite automaton,
synthesis reduces to solving a reachability game on the automaton.
The winning region can be computed using symbolic fixpoint
techniques, again closely related to those used in model
checking \cite{Baier:2008vh}, and a winning strategy can be extracted
from it. Although \LTLf synthesis is 2EXPTIME-complete,
as is \LTL synthesis, this simple computational structure
has enabled the development of increasingly scalable synthesis
tools \cite{ZTLPV17,BansalLTV20,DeGiacomoFavorito2021,BansalGSLVZ22,DuretLutzZPGV25}.

Finite-trace synthesis is particularly relevant to AI.
For example, conditional planning in nondeterministic domains
can be understood as a special case of synthesis, where
the controllable propositions represent actions and the
uncontrollable propositions represent the evolution of the
environment. The specification can express both the
dynamics of the domain and the goal to be achieved,
possibly enriched with temporal constraints on the
execution \cite{GHL09} or temporally extended goals
\cite{BacchusK96}. In this way, synthesis provides a
general framework for constructing strategies that achieve
declaratively specified objectives despite the uncertainty
introduced by the environment.

Having established the automata-theoretic foundations for
reasoning and synthesis in \LTLf, a natural question concerns
the expressive power of the logic. As is well known, \LTLf
has exactly the expressive power of First Order Logic (\FOL)
over finite linearly ordered traces, and equivalently of
star-free regular expressions
\cite{DiGa08,McPa71,Pnueli:1985ug,Wilke:1999tf}.
Consequently, although every \LTLf formula defines a regular
language of finite traces, not every regular language can be
expressed in \LTLf. In contrast, regular expressions and
finite-state automata, which have the expressive power of
Monadic Second Order Logic (\MSO) over finite words
\cite{Buchi60,Elgot61,Tra62}, are strictly more expressive
than \LTLf.

This limitation becomes significant when specifications involve
arbitrary regular properties of finite executions. Indeed,
industrial temporal specification languages such as ForSpec,
PSL, and SystemVerilog Assertions (SVA)
\cite{ForSpec02,Eisner:2006tu,SVA} incorporate regular-expression
constructs. Such properties also arise in AI, for example,
when one wishes to impose procedural constraints on the
execution of actions \cite{FritzM07,BaierFBM08}.
Although regular expressions and finite-state automata can
capture these properties, they are often too low-level to
serve as convenient declarative specification languages.
This motivates \LDLf, Linear Dynamic Logic on finite traces,
which combines the declarative nature of temporal logic
with the expressive power of regular expressions.
\LDLf adopts the modal constructs of Propositional Dynamic
Logic (\PDL) \cite{FiLa79}, allowing temporal modalities to
be indexed by regular expressions with tests. It subsumes
\LTLf and has exactly the expressive power of \MSO over
finite traces, and hence of regular languages.

Remarkably, the increase in expressive power from \LTLf
to \LDLf does not increase the worst-case computational
complexity of reasoning and synthesis. \LDLf formulas
can also be translated into alternating finite automata
of polynomial size, and hence into nondeterministic and
deterministic finite automata of at most exponential and
doubly exponential size, respectively. As a consequence,
satisfiability, validity, and logical implication remain
PSPACE-complete, while synthesis remains 2EXPTIME-complete.
More importantly, \LDLf achieves full regular expressiveness while
retaining the same automata-theoretic machinery as \LTLf,
and hence the potential for similarly effective reasoning
and synthesis algorithms.

In this paper, we present a systematic automata-theoretic
account of \LTLf and \LDLf, covering their expressive
power, reasoning, and synthesis. We first develop the
theory of \LTLf, starting from its syntax and semantics,
and present the constructions of alternating,
nondeterministic, and deterministic finite automata
associated with \LTLf formulas. We then show how these
constructions support reasoning and synthesis, highlighting
both their computational complexity and their potential
for practical effectiveness. Building on these foundations,
we introduce \LDLf and show how the same automata-theoretic
constructions and techniques extend to this more expressive
logic, providing a uniform framework for reasoning and
synthesis over finite traces.

\section{Linear Time Logic on Finite Traces (\LTLf)}\label{sec:ltlf}

Linear Temporal Logic (\LTL) over infinite traces was originally
proposed in Computer Science as a specification language for
concurrent programs~\cite{Pnueli77}. The variant of \LTL interpreted
over finite traces that we consider is that of
\cite{Bienvenu:2006tx,Gabaldon:2004td,Pesic:2010ul,vanderAalst:2009jr,Wilke:1999tf},
called here \LTLf.
Formally, \LTLf formulas are built from a set
$\Prop$ of propositional symbols according to the following grammar:
\[
\begin{aligned}
\varphi ::= {}&
 A \mid \lnot\varphi
 \mid \varphi_1\land\varphi_2
 \mid \varphi_1\lor\varphi_2
\mid \Next\varphi
 \mid \Wnext\varphi
 \mid \Diamond\varphi
 \mid \Box\varphi
\mid \varphi_1\Until\varphi_2
 \mid \varphi_1\Release\varphi_2,
\end{aligned}
\]
where $A\in\Prop$. We denote by \(|\varphi|\) the size of the syntactic
representation of a formula \(\varphi\).
We use the standard Boolean abbreviations,
including $\true$, $\false$, $\limp$ (implication), and
$\equiv$ (equivalence). The temporal operators have the
following intuitive meanings and satisfy the following
equivalences:
\begin{itemize}

\item The operator $\Next\varphi$, called \emph{next}, requires $\varphi$
to hold at the next instant.

\item The operator $\Wnext\varphi$,
called \emph{weak next}, satisfies
$\Wnext\varphi\equiv\lnot\Next\lnot\varphi$.
Unlike the (strong) next operator $\Next$, weak next
requires $\varphi$ to hold at the next instant only if such
an instant exists. Hence, at the last instant of a finite
trace, $\Next\varphi$ is false, while $\Wnext\varphi$ is true.

\item The operator $\Diamond\varphi$, called \emph{eventually}, requires
$\varphi$ to hold at some instant between the current and
the last instant (inclusive), and satisfies
$\Diamond\varphi\equiv\true\Until\varphi$.

\item The operator $\Box\varphi$, called \emph{always}, requires
$\varphi$ to hold at every instant from the current one
to the last, and satisfies
$\Box\varphi\equiv\lnot\Diamond\lnot\varphi$.

\item The operator $\varphi_1\Until\varphi_2$, called \emph{until},
requires $\varphi_2$ to hold at some instant at or after
the current one, and $\varphi_1$ to hold at every preceding
instant. The operator $\varphi_1\mathcal{W}\varphi_2$,
called \emph{weak until}, is an abbreviation for
\[
\varphi_1\mathcal{W}\varphi_2
\equiv
(\varphi_1\Until\varphi_2)\lor\Box\varphi_1.
\]
Unlike until, which requires $\varphi_2$ to eventually
hold, weak until also allows $\varphi_1$ to hold throughout
the trace without $\varphi_2$ ever becoming true.

\item The operator $\varphi_1\Release\varphi_2$, called \emph{release},
requires $\varphi_2$ to hold until (and including the instant at which)
$\varphi_1$ releases it from having to hold, or until the end of the trace
if no such release occurs. Release is the dual of until and satisfies
\[
\varphi_1\Release\varphi_2
\equiv
\lnot(\lnot\varphi_1\Until\lnot\varphi_2).
\]
Equivalently, release can be expressed in terms of weak until:
\[
\varphi_1\Release\varphi_2
\equiv
\varphi_2\mathcal{W}(\varphi_1\land\varphi_2).
\]

\item $\Last$, standing for $\lnot\Next\true$, denotes
the last instant of a finite trace. Notice that in \LTL
over infinite traces, $\Last$ is always false, whereas
in \LTLf it is true exactly at the last instant.
\end{itemize}

The semantics of \LTLf is given in terms of (nonempty) \emph{finite
traces}, denoting finite sequences of consecutive instants of time.
Finite traces are represented as finite words $\pi$ over the alphabet
$2^\Prop$, whose letters are propositional interpretations of the symbols
in $\Prop$.
We write a finite trace as
$\pi=\pi_1\cdots\pi_n$, where
$n=\length(\pi)$, and denote by $\pi_i$
the propositional interpretation at position $i$,
for $1\leq i\leq n$.
We write $\pi[i,j]=\pi_i\cdots\pi_j$
for the segment from position $i$ to position $j$,
inclusive, and $\pi[i]=\pi[i,n]$ for the suffix
starting at $i$.
Given a finite trace $\pi$, we inductively define when an
\LTLf formula $\varphi$ \emph{is true} at an instant $i$
(for $1\leq i\leq n$), in symbols $\pi,i\models\varphi$, as follows:

\begin{itemize}
\item $\pi,i\models A$, for $A\in\Prop$, iff $A\in\pi_i$.

\item $\pi,i\models\lnot\varphi$ iff
  $\pi,i\not\models\varphi$.

\item $\pi,i\models\varphi_1\land\varphi_2$ iff
  $\pi,i\models\varphi_1$ and $\pi,i\models\varphi_2$.

\item $\pi,i\models\varphi_1\lor\varphi_2$ iff
  $\pi,i\models\varphi_1$ or $\pi,i\models\varphi_2$.

\item $\pi,i\models\Next\varphi$ iff
  $i<n$ and $\pi,i{+}1\models\varphi$.

\item $\pi,i\models\Wnext\varphi$ iff
  $i=n$ or $\pi,i{+}1\models\varphi$.

\item $\pi,i\models\Diamond\varphi$ iff
  there exists $j$, with $i\leq j\leq n$, such that
  $\pi,j\models\varphi$.

\item $\pi,i\models\Box\varphi$ iff
  for every $j$, with $i\leq j\leq n$,
  $\pi,j\models\varphi$.

\item $\pi,i\models\varphi_1\Until\varphi_2$ iff
  there exists $j$, with $i\leq j\leq n$, such that
  $\pi,j\models\varphi_2$ and, for every $k$ with
  $i\leq k<j$, $\pi,k\models\varphi_1$.

\item $\pi,i\models\varphi_1\Release\varphi_2$ iff
  for every $j$, with $i\leq j\leq n$, either
  $\pi,j\models\varphi_2$ or there exists $k$,
  with $i\leq k<j$, such that $\pi,k\models\varphi_1$.
\end{itemize}

A formula $\varphi$
\emph{is true} in $\pi$, in notation $\pi\models\varphi$, if
$\pi,1\models\varphi$.  A formula $\varphi$ is \emph{satisfiable} if
it is true in some finite trace, and is \emph{valid} if it is true
in every finite trace. A formula $\varphi$ logically implies a
formula $\varphi'$, in notation $\varphi \models \varphi'$ if for every
finite trace $\pi$ we have that $\pi\models\varphi$ implies
$\pi\models\varphi'$. Notice that satisfiability, validity and
logical implication are all immediately mutually reducible to each other.

\paragraph{Examples}%

Consider the following examples of temporal specifications
for an agent or robot:

\begin{itemize}

\item Every request for coffee from person $p$ must
eventually be served:
\[
\Box(\mathit{request}_p \rightarrow
     \Diamond\mathit{coffee}_p).
\]

\item Whenever the robot opens door $d$, it must close
it immediately at the next instant:
\[
\Box(\mathit{openDoor}_d \rightarrow
     \Next\mathit{closeDoor}_d).
\]

\item Before entering restricted area $a$, the robot must obtain
permission; that is, it must remain outside the restricted area until
permission is obtained, or remain outside throughout the trace if
permission is never obtained:
\[
(\neg\mathit{inArea}_a\ \mathcal{U}\
  \mathit{getPerm}_a)
\ \vee\
\Box\neg\mathit{inArea}_a,
\]
or simply $\neg\mathit{inArea}_a\ \mathcal{W}\
  \mathit{getPerm}_a$.

\end{itemize}
Notice that, treating weak next as an abbreviation, \LTLf has the same
syntax as classical \LTL over infinite traces. However, interpreting
formulas over finite traces changes the meaning of certain operators,
most notably at the last instant. In particular, strong and weak next are
equivalent over infinite traces but differ over finite traces.

The distinction between strong and weak next is particularly
significant over finite traces. For example, the formula
\[
\Box\Next A
\]
is unsatisfiable over finite traces, since $\Next A$ is
false at the last instant of every finite trace.
In contrast, the formula
\[
\Box\Wnext A
\]
is satisfiable over finite traces. It requires $A$ to hold
at every instant except possibly the first one, since
$\Wnext A$ is true at the last instant independently
of the truth value of $A$.
Notice that, over infinite traces, both formulas are
equivalent and require $A$ to hold at every instant
except possibly the first one.
More generally, when we consider sophisticated temporal properties,
\LTLf on finite traces may present us with some surprises. To see this, let
us look at some key \LTL formulas \cite{MannaP90} and their meaning on
finite traces.
\begin{itemize}
\item ``Always'': $\Box A$ means that always \emph{till the end of the
  trace} $A$ holds. This is a typical ``safety'' property
  \cite{AlpernS85,MannaP90}.

\item ``Eventually'': $\Diamond A$ means that eventually
  \emph{before the end of the trace} $A$ holds. This is often called a
  liveness property. However, the term ``liveness'' is not fully
  appropriate, since often the class of the liveness properties is
  mathematically characterized exactly as that of those properties that
  cannot be checked within any finite-length run \cite{AlpernS85}; see,
  e.g., Chapter~3 of \cite{Baier:2008vh} for a discussion. A better term
  is ``guarantee'' \cite{MannaP90}, or ``co-safety'' \cite{KupfermanV01}.

\item ``Recurrence'': $\Box\Diamond A$ means that for any point in
  the trace there is a point later in the trace where $A$
  holds. But this is equivalent to say that the \emph{last point in the
  trace satisfies} $A$, i.e., it is equivalent to
  $\Diamond(\Last \land A)$. Notice that this meaning is
  completely different from the meaning on infinite traces and cannot
  be considered a ``fairness'' property as ``recurrence'' is in the
  infinite case.

\item ``Persistence'': $\Diamond\Box A$ means that there
  exists a point in the trace such that from then on till the end of
  the trace $A$ holds. But again this is equivalent to say that
  the \emph{last point in the trace satisfies} $A$, i.e., it is
  equivalent to $\Diamond(\Last \land A)$.
\end{itemize}
In other words, alternations of eventually and always collapse in \LTLf
over finite traces. In contrast, in \LTL over infinite traces,
alternations of eventually and always yield distinct properties up to two
levels of nesting; see, e.g., Chapter~5 of \cite{Baier:2008vh} for
details.
Obviously, if we nest eventually and always indirectly, through
boolean connectives, we do get interesting properties. For
example, $\Box(\psi\limp\Diamond\varphi)$ does have an interesting
meaning also for finite traces: always, before the end of the trace,
if $\psi$ holds then later $\varphi$ holds.

\paragraph{From \LTLf to \LTL}%

\LTLf formulas evaluated over finite traces can be translated into
\LTL formulas evaluated over infinite traces.
To do so, we introduce a fresh
proposition $\Tail\notin\Prop$, which marks the instants that lie beyond the
end of the finite trace, and we consider infinite traces
$w=w_1w_2\cdots$ over the alphabet $2^{\Prop\cup\{\Tail\}}$.
We say that $w$ \emph{extends} a finite trace $\pi=\pi_1\cdots\pi_n$ if
$w_i\cap\Prop=\pi_i$ and $\Tail\notin w_i$ for $1\leq i\leq n$, and
$\Tail\in w_i$ for every $i>n$.
Every finite trace has an extension (e.g., set $w_i=\{\Tail\}$ for $i>n$).
Moreover, an infinite trace $w$ extends some finite trace if and only if
$w,1\models\psi_\Tail$, where
\[
\psi_\Tail \;=\; \lnot\Tail\land(\lnot\Tail\Until\Box\Tail),
\]
and in that case the finite trace it extends is unique.
We define the translation $\tr(\cdot)$ from \LTLf formulas to \LTL formulas
as follows:
\begin{itemize}
\item $\tr(A) = A$, for $A\in\Prop$;
\item $\tr(\lnot\varphi) = \lnot \tr(\varphi)$;
\item $\tr(\varphi_1\land\varphi_2) = \tr(\varphi_1)\land \tr(\varphi_2)$ and
      $\tr(\varphi_1\lor\varphi_2) = \tr(\varphi_1)\lor \tr(\varphi_2)$;
\item $\tr(\Next\varphi) = \Next(\lnot\Tail\land \tr(\varphi))$;
\item $\tr(\Wnext\varphi) = \Next(\Tail\lor \tr(\varphi))$;
\item $\tr(\Diamond\varphi) = \Diamond(\lnot\Tail\land \tr(\varphi))$;
\item $\tr(\Box\varphi) = \Box(\Tail\lor \tr(\varphi))$;
\item $\tr(\varphi_1\Until\varphi_2) =
      (\lnot\Tail\land \tr(\varphi_1))\Until(\lnot\Tail\land \tr(\varphi_2))$;
\item $\tr(\varphi_1\Release\varphi_2) =
      (\Tail\lor \tr(\varphi_1))\Release(\Tail\lor \tr(\varphi_2))$.
\end{itemize}
Clearly, $|\tr(\varphi)|$ is linear in $|\varphi|$. Intuitively, existential
temporal requirements (strong next, eventually, until) must be met before the
end of the finite trace, while universal ones (weak next, always, release)
are trivially met beyond its end.

\begin{theorem}\label{thm:ltlf-to-ltl}
Let $\varphi$ be an \LTLf formula, $\pi$ a finite trace with
$n=\length(\pi)$, and $w$ an infinite trace extending $\pi$. Then, for every
$i$ with $1\leq i\leq n$:
\[
\pi,i\models\varphi
\quad\text{iff}\quad
w,i\models \tr(\varphi).
\]
\end{theorem}

\begin{proof}
By induction on the structure of $\varphi$, proving the claim
simultaneously for all $1\leq i\leq n$. We repeatedly use that, since $w$
extends $\pi$, for every $j\geq 1$ we have $w,j\models\lnot\Tail$ iff
$j\leq n$. The cases of propositions and Boolean connectives are immediate
(for propositions, because $w_i\cap\Prop=\pi_i$).

\emph{Case $\Next\varphi$.}
$w,i\models\Next(\lnot\Tail\land \tr(\varphi))$ iff
$w,i{+}1\models\lnot\Tail$ and $w,i{+}1\models \tr(\varphi)$
iff $i<n$ and (by induction, since $i{+}1\leq n$) $\pi,i{+}1\models\varphi$
iff $\pi,i\models\Next\varphi$.

\emph{Case $\Wnext\varphi$.}
$w,i\models\Next(\Tail\lor \tr(\varphi))$ iff
$w,i{+}1\models\Tail$ or $w,i{+}1\models \tr(\varphi)$.
If $i=n$, then $w,n{+}1\models\Tail$, so both sides are true.
If $i<n$, then $w,i{+}1\not\models\Tail$, and by induction the condition
holds iff $\pi,i{+}1\models\varphi$, that is, iff $\pi,i\models\Wnext\varphi$.

\emph{Case $\varphi_1\Until\varphi_2$.}
$w,i\models \tr(\varphi_1\Until\varphi_2)$ iff there is $j\geq i$ such that
$w,j\models\lnot\Tail\land \tr(\varphi_2)$ and
$w,k\models\lnot\Tail\land \tr(\varphi_1)$ for all $i\leq k<j$.
Since $w,j\models\lnot\Tail$ forces $j\leq n$ (and hence $k<n$), by
induction this holds iff there is $j$ with $i\leq j\leq n$ such that
$\pi,j\models\varphi_2$ and $\pi,k\models\varphi_1$ for all $i\leq k<j$,
that is, iff $\pi,i\models\varphi_1\Until\varphi_2$.

\emph{Case $\varphi_1\Release\varphi_2$.}
$w,i\models \tr(\varphi_1\Release\varphi_2)$ iff for every $j\geq i$, either
$w,j\models\Tail\lor \tr(\varphi_2)$ or there is $k$ with $i\leq k<j$ such
that $w,k\models\Tail\lor \tr(\varphi_1)$.
For $j>n$ the condition holds trivially, since $w,j\models\Tail$.
For $i\leq j\leq n$, we have $w,j\not\models\Tail$ and
$w,k\not\models\Tail$ for all $k<j$, so by induction the condition becomes
$\pi,j\models\varphi_2$ or $\pi,k\models\varphi_1$ for some $i\leq k<j$.
Hence the whole condition holds iff $\pi,i\models\varphi_1\Release\varphi_2$.
The cases $\Diamond\varphi$ and $\Box\varphi$ are analogous to those of until
and release, respectively (or follow from them, since
$\tr(\Diamond\varphi)$ and $\tr(\Box\varphi)$ are equivalent to
$\tr(\true\Until\varphi)$ and $\tr(\false\Release\varphi)$, respectively).
\end{proof}

\noindent
Theorem~\ref{thm:ltlf-to-ltl} immediately gives reductions of the
reasoning tasks of \LTLf to those of \LTL.
Namely, for all \LTLf formulas $\varphi$ and $\varphi'$:
\begin{itemize}
\item $\varphi$ is satisfiable iff the \LTL formula
      $\psi_\Tail\land \tr(\varphi)$ is satisfiable;
\item $\varphi$ is valid iff the \LTL formula
      $\psi_\Tail\limp \tr(\varphi)$ is valid;
\item $\varphi\models\varphi'$ iff
      $\psi_\Tail\land \tr(\varphi)\models \tr(\varphi')$ in \LTL.
\end{itemize}
Indeed, the infinite traces satisfying $\psi_\Tail$ are exactly those that extend
some finite trace, and every finite trace has such an extension. The three
claims then follow from Theorem~\ref{thm:ltlf-to-ltl} with $i=1$. Since $|\tr(\varphi)|$ is linear in $|\varphi|$, it follows that satisfiability, validity, and logical implication for \LTLf can be decided in PSPACE, by resorting to \LTL satisfiability on infinite traces, which is PSPACE-complete~\cite{SiCl85}.

\paragraph{STRIPS Planning as \LTLf Satisfiability}%
\LTLf is able to capture the runs of an arbitrary transition system by
expressing formulas about the current state and the next. In particular,
it can capture the runs over a planning domain, so that plans can be
obtained by \LTLf satisfiability.
A (propositional) STRIPS planning problem is a tuple
$\mathcal{P}=\langle\mathcal{F},\mathit{Act},\mathit{Init},\varphi_g\rangle$,
where $\mathcal{F}$ is a finite set of fluents, $\mathit{Act}$ is a finite
nonempty set of actions, $\mathit{Init}\subseteq\mathcal{F}$ is the initial
state, and $\varphi_g$ is a propositional formula over $\mathcal{F}$ (the
goal). Each action $A\in\mathit{Act}$ has a precondition $\mathit{Pre}(A)$,
a propositional formula over $\mathcal{F}$, and disjoint add and delete
lists $\mathit{Add}(A),\mathit{Del}(A)\subseteq\mathcal{F}$.
A state is a set $s\subseteq\mathcal{F}$. Action $A$ is executable in $s$
if $s\models\mathit{Pre}(A)$, and its execution leads to the state
$\mathit{Res}(s,A)=(s\setminus\mathit{Del}(A))\cup\mathit{Add}(A)$.
A \emph{plan} for $\mathcal{P}$ is a sequence of actions
$A_1\cdots A_m$ ($m\geq 0$) such that, letting $s_0=\mathit{Init}$ and
$s_k=\mathit{Res}(s_{k-1},A_k)$, each $A_k$ is executable in $s_{k-1}$ and
$s_m\models\varphi_g$.
Deciding whether a plan exists is PSPACE-complete~\cite{Bylander94}.

We encode $\mathcal{P}$ as an \LTLf formula over
$\Prop=\mathcal{F}\cup\mathit{Act}$ (with $\mathcal{F}\cap\mathit{Act}=\emptyset$).
An action proposition $A$ labels the instant reached by executing $A$; hence
$\Next A$ holds at an instant iff $A$ is the next action to be executed.
Let $\Phi_{\mathcal{P}}$ be the conjunction of the following formulas:
\begin{enumerate}[(i)]
\item $\bigwedge_{F\in\mathit{Init}}F\land
       \bigwedge_{F\in\mathcal{F}\setminus\mathit{Init}}\lnot F$:
      the trace starts in the initial state;
\item $\Box\big((\bigvee_{A\in\mathit{Act}}A)\land
       \bigwedge_{A,A'\in\mathit{Act},A\neq A'}(A\limp\lnot A')\big)$:
      every instant is labeled by exactly one action;
\item for each $A\in\mathit{Act}$,
      $\Box(\Next A\limp\mathit{Pre}(A))$:
      an action can be executed only if its precondition holds;
\item for each $A\in\mathit{Act}$,
      $\Box\big(\Next A\limp\Next(\bigwedge_{F\in\mathit{Add}(A)}F\land
       \bigwedge_{F\in\mathit{Del}(A)}\lnot F)\big)$:
      after executing an action its effects hold;
\item for each $A\in\mathit{Act}$,
      $\Box\big(\Next A\limp
       \bigwedge_{F\in\mathcal{F}\setminus(\mathit{Add}(A)\cup\mathit{Del}(A))}
       (F\equiv\Next F)\big)$:
      fluents not affected by an action keep their value (frame
      axiom~\cite{McHa69});
\item $\Diamond\varphi_g$: the goal is eventually achieved.
\end{enumerate}
The size of $\Phi_{\mathcal{P}}$ is polynomial in the size of
$\mathcal{P}$. Note that the action labeling the first instant is a dummy
label, since it is not the effect of any executed action.

\begin{theorem}\label{thm:planning-ltlf}
Let $\mathcal{P}$ be a STRIPS planning problem. Then:
\begin{enumerate}[(a)]
\item if $A_1\cdots A_m$ is a plan for $\mathcal{P}$, then there is a
      finite trace $\pi$ with $\length(\pi)=m{+}1$ such that
      $\pi\models\Phi_{\mathcal{P}}$ and $A_k\in\pi_{k+1}$ for
      $1\leq k\leq m$;
\item if $\pi\models\Phi_{\mathcal{P}}$ and $\pi,j\models\varphi_g$, then
      $A_1\cdots A_{j-1}$, where $A_k$ is the unique action in
      $\pi_{k+1}\cap\mathit{Act}$, is a plan for $\mathcal{P}$.
\end{enumerate}
In particular, $\mathcal{P}$ has a plan iff $\Phi_{\mathcal{P}}$ is
satisfiable, and plans can be read off the traces satisfying
$\Phi_{\mathcal{P}}$.
\end{theorem}

\begin{proof}
(a) Let $s_0,\ldots,s_m$ be the states visited by the plan. Pick any
$A_0\in\mathit{Act}$ and let $\pi_{k+1}=s_k\cup\{A_k\}$ for
$0\leq k\leq m$. Formulas (i), (ii) and (vi) hold since $s_0=\mathit{Init}$,
each $\pi_{k+1}$ contains exactly one action, and $s_m\models\varphi_g$.
For (iii)--(v), observe that $\pi,k\models\Next A$ iff $k\leq m$ and
$A=A_k$. For such $k$, $A_k$ is executable in $s_{k-1}=\pi_k\cap\mathcal{F}$,
and $s_k=\pi_{k+1}\cap\mathcal{F}=\mathit{Res}(s_{k-1},A_k)$, which gives
exactly the precondition, effect and frame conditions. At the last instant
$m{+}1$, $\Next A$ is false, so (iii)--(v) hold vacuously there.

(b) Let $s_{k}=\pi_{k+1}\cap\mathcal{F}$ for $0\leq k<j$, and let $A_k$ be
the unique action in $\pi_{k+1}$, which exists by (ii). By (i),
$s_0=\mathit{Init}$. For $1\leq k<j$ we have $\pi,k\models\Next A_k$, so by
(iii) $s_{k-1}\models\mathit{Pre}(A_k)$, and by (iv) and (v)
$s_k=\mathit{Res}(s_{k-1},A_k)$. Finally, $s_{j-1}\models\varphi_g$, since
$\pi,j\models\varphi_g$ and $\varphi_g$ mentions only fluents. Hence
$A_1\cdots A_{j-1}$ is a plan. The last claim follows from (a) and (b),
using (vi) to obtain $j$.
\end{proof}

As a consequence of Theorems~\ref{thm:ltlf-to-ltl} and~\ref{thm:planning-ltlf}, together with PSPACE-membership (in fact completeness) of \LTL satisfiability~\cite{SiCl85} and the PSPACE-hardness of STRIPS planning~\cite{Bylander94}, satisfiability, validity, and logical implication for \LTLf formulas are PSPACE-complete.

\medskip

The encoding above captures STRIPS effects,
but it is equally easy to encode successor state axioms of the situation
calculus (in the propositional case and instantiated to single
actions) \cite{Reit01}. For the successor state axiom $F(do(A,s))
\equiv \varphi^+(s) \lor (F(s)\land\lnot\varphi^-(s))$ we have:
\[\Box(\Next A \limp (\Next F\equiv (\varphi^+\lor F \land \lnot\varphi^- ))).\]
However, precondition axioms $Poss(A,s) \equiv \varphi_A(s)$ can only be
captured in the part that says that if $A$ happens then its
precondition must be true:
\[\Box(\Next A \limp \varphi_A).\]
The part that says that if the precondition $\varphi_A$ holds, then action
$A$ is \emph{possible} cannot be expressed in linear time formalisms
since they talk about the runs that actually happen, not the ones that
are possible. See, e.g., the discussion in \cite{CalvaneseGV02}.

\section{LTLf to Automata}
\label{sec:ltlf-automata}

In this section, we show how to translate \LTLf formulas into
finite automata that recognize exactly the traces satisfying
the formulas. We first construct an alternating finite automaton
(\AFA) of linear size, then transform it into a nondeterministic
finite automaton (\NFA) of at most exponential size, and finally
into a deterministic finite automaton (\DFA) of at most doubly
exponential size. These are worst-case bounds; in practice,
both transformations are often considerably more efficient,
as discussed later.
These constructions provide the automata-theoretic foundations
for reasoning and synthesis in \LTLf.

\subsection{From \LTLf to Alternating Finite Automata}
\label{sec:ltlf-afa}

We start by showing how to translate an \LTLf formula into an
alternating finite automaton (\AFA) that accepts exactly the
finite traces satisfying the formula. The translation is based
on the recursive structure of \LTLf formulas and produces an
automaton whose number of states is linear in the size of the
formula.

\paragraph{Alternating finite automata}
An \emph{alternating finite automaton} (\AFA) over an alphabet
$\Sigma$ is a tuple
\[
  \A=(\Sigma,Q,q_0,\delta,F),
\]
where $Q$ is a finite nonempty set of states, $q_0\in Q$ is
the initial state, $F\subseteq Q$ is the set of accepting
states, and
\[
  \delta:Q\times\Sigma\rightarrow B^+(Q)
\]
is the transition function. Here $B^+(Q)$ denotes the set
of positive Boolean formulas over $Q$, built from states
in $Q$ using conjunction, disjunction, and the constants
$\true$ and $\false$.

A run of an \AFA on a finite word
$w=a_0a_1\cdots a_{n-1}$ is a tree whose nodes are labeled
by states of $Q$. The root is labeled by $q_0$. If a node
at depth $i<n$ is labeled by $q$, and
$\delta(q,a_i)=\Theta$, then the node has one child for
each state in some set $P\subseteq Q$ satisfying $\Theta$.
In particular, if $\Theta=\true$, the empty set may be
chosen, and the corresponding branch terminates
successfully. If $\Theta=\false$, no such set exists.
A run is \emph{accepting} if all its branches terminate
successfully or reach a state in $F$ after the entire
input word has been consumed.
Alternating automata are particularly suited to
representing logical formulas, since conjunction and
disjunction in the formula can be directly reflected
in the Boolean structure of the transition function.

\paragraph{Negation normal form}
We first transform the \LTLf formula into negation
normal form (NNF), in which negation occurs only in
front of atomic propositions.  \LTLf formulas in NNF are generated by the grammar
\[
\varphi ::=
\true \mid \false \mid A \mid \neg A
\mid \varphi\land\varphi
\mid \varphi\lor\varphi \mid \Next\varphi
\mid \Wnext\varphi
\mid \Diamond\varphi
\mid \Box\varphi \mid \varphi\Until\varphi
\mid \varphi\Release\varphi
\]
where $A$ ranges over atomic propositions.

Transforming \LTLf formulas in NNF
is based on the repeated application of the Boolean dualities and the
following temporal equivalences:
\[
\begin{array}{rcl}
\neg\Next\varphi
  &\equiv& \Wnext\neg\varphi,\\
\neg\Wnext\varphi
  &\equiv& \Next\neg\varphi,\\
\neg\Diamond\varphi
  &\equiv& \Box\neg\varphi,\\
\neg\Box\varphi
  &\equiv& \Diamond\neg\varphi,\\
\neg(\varphi_1\Until\varphi_2)
  &\equiv& \neg\varphi_1\Release\neg\varphi_2,\\
\neg(\varphi_1\Release\varphi_2)
  &\equiv& \neg\varphi_1\Until\neg\varphi_2.
\end{array}
\]
Every \LTLf formula $\varphi$ can be transformed
in linear time into an equivalent formula
$\nnf(\varphi)$.

The translation into \AFA relies on the following standard unfolding
equivalences for temporal operators, specialized to finite-trace
semantics \cite{GabbayPSS80,LichtensteinP85,BacchusK00}:
\[
\begin{array}{rcl}
\Diamond\varphi
  &\equiv& \varphi\lor\Next\Diamond\varphi,\\
\Box\varphi
  &\equiv& \varphi\land\Wnext\Box\varphi,\\
\varphi_1\Until\varphi_2
  &\equiv&
  \varphi_2\lor
  (\varphi_1\land\Next(\varphi_1\Until\varphi_2)),\\
\varphi_1\Release\varphi_2
  &\equiv&
  \varphi_2\land
  (\varphi_1\lor\Wnext(\varphi_1\Release\varphi_2)).
\end{array}
\]
Notice that eventually and until unfold using strong
next, whereas always and release unfold using weak
next. This distinction is essential over finite traces.

\paragraph{Syntactic closure}
Let $\varphi$ be an \LTLf formula in NNF. We denote by
$\CL_\varphi$ its \emph{syntactic closure}, which is a variant of the
Fisher--Ladner closure originally developed for propositional dynamic logic (PDL) \cite{FiLa79}. Intuitively, the closure
consists of the subformulas of $\varphi$, augmented with the
formulas obtained by unfolding the temporal operators.
In particular, unfolding $\Until$ and $\Release$ introduces
their recursive counterparts prefixed by $\Next$ and
$\Wnext$, respectively. Formally, $\CL_\varphi$ is the
smallest set of formulas satisfying the following conditions:
\[
\begin{array}{l}
\varphi\in\CL_\varphi;\\
\psi_1\land\psi_2\in\CL_\varphi
  \Rightarrow \psi_1,\psi_2\in\CL_\varphi;\\
\psi_1\lor\psi_2\in\CL_\varphi
  \Rightarrow \psi_1,\psi_2\in\CL_\varphi;\\
\Next\psi\in\CL_\varphi
  \Rightarrow \psi\in\CL_\varphi;\\
\Wnext\psi\in\CL_\varphi
  \Rightarrow \psi\in\CL_\varphi;\\
\Diamond\psi\in\CL_\varphi
  \Rightarrow \psi,\Next\Diamond\psi\in\CL_\varphi;\\
\Box\psi\in\CL_\varphi
  \Rightarrow \psi,\Wnext\Box\psi\in\CL_\varphi;\\
\psi_1\Until\psi_2\in\CL_\varphi
  \Rightarrow
  \psi_1,\psi_2,\Next(\psi_1\Until\psi_2)
  \in\CL_\varphi;\\
\psi_1\Release\psi_2\in\CL_\varphi
  \Rightarrow
  \psi_1,\psi_2,\Wnext(\psi_1\Release\psi_2)
  \in\CL_\varphi.
\end{array}
\]
The cardinality of $\CL_\varphi$ is linear in the
size of $\varphi$. Indeed, each subformula contributes
at most a constant number of additional formulas
arising from the unfolding equivalences.

\paragraph{The alternating automaton associated with
an \LTLf formula}
Let $\Prop$ be the set of atomic propositions occurring
in $\varphi$. For convenience, we introduce a fresh
proposition $\Last$, which marks the last position of
a finite trace.

Given a nonempty trace
$\pi=\pi_1\cdots\pi_n$ over $2^\Prop$, its
\emph{marked trace} $\widehat{\pi}$ is defined by
\[
  \widehat{\pi}_i=
  \begin{cases}
    \pi_i & \text{if }i<n,\\
    \pi_i\cup\{\Last\} & \text{if }i=n.
  \end{cases}
\]
Thus, $\Last$ occurs exactly at the final position
of $\widehat{\pi}$. In the following, we consider
the behavior of the \AFA only on such marked traces.
We associate with $\varphi$ the \AFA
\[
  \A_\varphi=
  (2^{\Prop\cup\{\Last\}},
   \CL_\varphi,\varphi,\delta,\emptyset)
\]
where the states of $\A_\varphi$ are the formulas
in the syntactic closure, the initial state is
$\varphi$, and the set of accepting states is empty.
The transition function
\[
  \delta:\CL_\varphi\times
  2^{\Prop\cup\{\Last\}}
  \longrightarrow B^+(\CL_\varphi)
\]
is defined as follows, where $\Pi$ denotes a propositional interpretation over $\Prop\cup {\Last}$:
\[
\begin{array}{rcl}
\delta(\true,\Pi)&=&\true,\\
\delta(\false,\Pi)&=&\false,\\
\delta(A,\Pi)&=&
  \begin{cases}
    \true & A\in\Pi,\\
    \false & A\notin\Pi,
  \end{cases}\\[3pt]
\delta(\neg A,\Pi)&=&
  \begin{cases}
    \false & A\in\Pi,\\
    \true & A\notin\Pi,
  \end{cases}\\[3pt]
\delta(\psi_1\land\psi_2,\Pi)
  &=&\delta(\psi_1,\Pi)\land\delta(\psi_2,\Pi),\\
\delta(\psi_1\lor\psi_2,\Pi)
  &=&\delta(\psi_1,\Pi)\lor\delta(\psi_2,\Pi).
\end{array}
\]
For strong and weak next:
\[
\delta(\Next\psi,\Pi)=
\begin{cases}
  \psi & \Last\notin\Pi,\\
  \false & \Last\in\Pi,
\end{cases}
\qquad
\delta(\Wnext\psi,\Pi)=
\begin{cases}
  \psi & \Last\notin\Pi,\\
  \true & \Last\in\Pi.
\end{cases}
\]
For the remaining temporal operators:
\[
\begin{array}{rcl}
\delta(\Diamond\psi,\Pi)
 &=&
 \delta(\psi,\Pi)\lor
 \delta(\Next\Diamond\psi,\Pi),
 \\[3pt]
\delta(\Box\psi,\Pi)
 &=&
 \delta(\psi,\Pi)\land
 \delta(\Wnext\Box\psi,\Pi),
 \\[3pt]
\delta(\psi_1\Until\psi_2,\Pi)
 &=&
 \delta(\psi_2,\Pi)\lor
 \bigl(
   \delta(\psi_1,\Pi)\land
   \delta(\Next(\psi_1\Until\psi_2),\Pi)
 \bigr),
 \\[3pt]
\delta(\psi_1\Release\psi_2,\Pi)
 &=&
 \delta(\psi_2,\Pi)\land
 \bigl(
   \delta(\psi_1,\Pi)\lor
   \delta(\Wnext(\psi_1\Release\psi_2),\Pi)
 \bigr).
\end{array}
\]
Notice that $\delta$ returns positive Boolean
combinations of states in $\CL_\varphi$, as required
by the definition of \AFA.

\begin{theorem}[Size of the \AFA]
\label{thm:ltlf-afa-size}
For every \LTLf formula $\varphi$, the corresponding
\AFA $\A_\varphi$ has a number
of states linear in $|\varphi|$.
\end{theorem}

\begin{proof}
First, $\varphi$ is transformed into negation normal
form, which can be done in linear time and produces
a formula of linear size.
The states of $\A_\varphi$ are the formulas in the
syntactic closure $\CL_{\nnf(\varphi)}$. Since each
subformula contributes at most a constant number of
additional formulas through the unfolding rules,
the cardinality of the closure is linear in
$|\varphi|$.
\end{proof}
Notice that the linear bound concerns the number of states of the \AFA, not an explicit representation of its transition function. Indeed, the alphabet $2^{\Prop\cup\{\Last\}}$ is exponential in the number of atomic propositions, and explicitly enumerating the transitions for every alphabet symbol may require exponential space. However, the transition function can be represented symbolically using Boolean expressions and sharing common subexpressions, without explicitly enumerating the alphabet. With such a representation, the entire \AFA can be constructed in linear time in $|\varphi|$.

\begin{theorem}[Correctness]
\label{thm:ltlf-afa-correctness}
Let $\varphi$ be an \LTLf formula in NNF, and let
$\A_\varphi$ be the \AFA
constructed above. Then, for every nonempty finite
trace $\pi$,
\[
  \pi\models\varphi
  \quad\mbox{iff}\quad
  \widehat{\pi}\in\L(\A_\varphi).
\]
\end{theorem}
\begin{proof}
We prove the stronger statement that, for every
$\psi\in\CL_\varphi$ and every position
$1\leq i\leq n$ of a finite trace
$\pi=\pi_1\cdots\pi_n$,
\[
  \pi,i\models\psi
  \quad\mbox{iff}\quad
  \A_\varphi
  \text{ has an accepting run on }
  \widehat{\pi}_i\cdots\widehat{\pi}_n
  \text{ starting from state }\psi,
\]
where $\widehat{\pi}$ is obtained from $\pi$ by
marking its last position with $\Last$.
We proceed by induction on the length of the remaining suffix, with a subsidiary structural induction on $\psi$. The structural induction handles the evaluation of proper subformulas at the current position, while the induction on the suffix length handles temporal requirements propagated to the next position. In particular, although unfolding a temporal operator may reintroduce the same formula, this happens only under a next operator, so the requirement is evaluated on a strictly shorter suffix. At the last position, no requirement is propagated further, since strong next evaluates to $\false$ and weak next to $\true$.

For an atomic proposition $A$, the transition
$\delta(A,\widehat{\pi}_i)$ is $\true$ exactly when
$A\in\pi_i$, which is precisely the condition
$\pi,i\models A$. The case of $\neg A$ is analogous.
For Boolean combinations, the result follows
immediately from the semantics of alternation.
A transition from $\psi_1\land\psi_2$ requires both
corresponding requirements to be satisfied, whereas
a transition from $\psi_1\lor\psi_2$ requires at
least one. Thus, the induction hypothesis yields
the desired equivalence.

Consider next $\Next\psi$. If $i=n$, then
$\Last\in\widehat{\pi}_i$, and
$\delta(\Next\psi,\widehat{\pi}_i)=\false$.
Hence no accepting run exists, in agreement
with the semantics of strong next at the
last position. If $i<n$, the transition
produces the state $\psi$, to be evaluated
at position $i+1$. By the induction
hypothesis, the resulting run is accepting
exactly when $\pi,i+1\models\psi$.
This is equivalent to
$\pi,i\models\Next\psi$.
The case of $\Wnext\psi$ is analogous,
except that at the last position the
transition evaluates to $\true$, reflecting
the fact that weak next holds vacuously
when no next position exists.

For $\Diamond\psi$, the unfolding equivalence
\[
  \Diamond\psi
  \equiv
  \psi\lor\Next\Diamond\psi
\]
states that either $\psi$ holds at the
current position or there is a next
position from which $\Diamond\psi$ holds.
The transition function implements
exactly this disjunction. Since the
second alternative is disabled at the
last position, the automaton accepts
precisely when $\psi$ holds at some
position between $i$ and $n$.
This is exactly the semantics of
$\Diamond\psi$.

Similarly, for $\Box\psi$, the unfolding
equivalence
\[
  \Box\psi
  \equiv
  \psi\land\Wnext\Box\psi
\]
requires $\psi$ to hold at the current
position and at every subsequent position.
The weak-next transition ensures that
this requirement is discharged at the
last position. Hence the automaton
accepts exactly when
$\pi,i\models\Box\psi$.

For $\psi_1\Until\psi_2$ we proceed analogously to $\Diamond\psi$. The transition
function reflects the equivalence
\[
  \psi_1\Until\psi_2
  \equiv
  \psi_2\lor
  \bigl(
    \psi_1\land
    \Next(\psi_1\Until\psi_2)
  \bigr).
\]
Thus, either $\psi_2$ holds at the current
position, or $\psi_1$ holds and the until
requirement is propagated to the next
position. Because strong next is false
at the last position, the requirement
cannot remain pending beyond the end
of the trace. Consequently, an accepting
run exists exactly when there is some
$j$, with $i\leq j\leq n$, such that
$\pi,j\models\psi_2$ and
$\pi,k\models\psi_1$ for all
$i\leq k<j$. This is precisely the
semantics of until.

Finally, for
$\psi_1\Release\psi_2$ we proceed analogously to $\Box\psi$. The transition
function reflects the equivalence
\[
  \psi_1\Release\psi_2
  \equiv
  \psi_2\land
  \bigl(
    \psi_1\lor
    \Wnext(\psi_1\Release\psi_2)
  \bigr).
\]
The transition requires $\psi_2$ at
the current position and either
$\psi_1$ at that position or
continuation of the release requirement.
The use of weak next ensures that the
requirement is discharged correctly
at the last position. Hence the
transition semantics agrees with
the finite-trace semantics of release.
Concluding, we have established the equivalence
for every formula in $\CL_\varphi$.
Taking $\psi=\varphi$ and $i=1$
gives
$
  \pi\models\varphi
  \quad\mbox{iff}\quad
  \widehat{\pi}\in\L(\A_\varphi).
$
\end{proof}

\subsection{From Alternating to Nondeterministic Finite Automata}
\label{sec:afa-nfa}

It is well known that alternating finite automata can be
transformed into equivalent nondeterministic finite automata
with at most an exponential increase in the number of states
\cite{CHANDRA:1981cr}. We now apply this construction to the
\AFA $\A_\varphi$ associated with an \LTLf formula $\varphi$.

The \NFA can be constructed incrementally, starting from $s_0$ and repeatedly generating the successors of the states already discovered. Since the transition formulas are positive Boolean formulas, it is sufficient
to consider their minimal satisfying assignments.\footnote{The construction can be carried out directly from the \LTLf formula, using the transition function $\delta$ as an auxiliary function of Algorithm~\ref{alg:afa-nfa}, without explicitly constructing the \AFA
\cite{DegVa15,BDP18}.}

Recall that the states of $\A_\varphi$ are the formulas in
the syntactic closure $\CL_\varphi$. The states of the
corresponding \NFA are sets of such formulas, interpreted
as their conjunction. In particular, the empty set
represents the empty conjunction, which is $\true$.

Let $\varphi$ be an \LTLf formula in NNF. We construct
the \NFA
\[
  \A_\varphi^N =
  (2^{\Prop\cup\{\Last\}},S,\{s_0\},\rho,\{\emptyset\}),
\]
where
\[
  s_0=\{\varphi\},
\]
and $S\subseteq 2^{\CL_\varphi}$ is the set of states
reachable from $s_0$, together with $\emptyset$.

For every $q\subseteq\CL_\varphi$ and
$\Pi\in 2^{\Prop\cup\{\Last\}}$, let
\[
  \Delta(q,\Pi)=
  \bigwedge_{\psi\in q}\delta(\psi,\Pi).
\]
The transition relation $\rho$ is defined by
\[
  (q,\Pi,q')\in\rho
  \quad\mbox{iff}\quad
  q'\text{ is a minimal satisfying assignment of }
  \Delta(q,\Pi),
\]
where $q'\subseteq\CL_\varphi$ is viewed as a
propositional interpretation of the states occurring
in the positive Boolean formula $\Delta(q,\Pi)$.
Since $\Delta(q,\Pi)$ is a positive Boolean formula,
every satisfying assignment contains a minimal
satisfying assignment. Hence, restricting transitions
to minimal satisfying assignments preserves the
accepted language.

\begin{algorithm}[t]
\caption{\AFA to \NFA for \LTLf}
\label{alg:afa-nfa}
\begin{algorithmic}[1]
\REQUIRE
The \AFA $\A_\varphi = (2^{\Prop\cup\{\Last\}}, \CL_\varphi, \varphi, \delta, \emptyset)$ associated with an \LTLf formula $\varphi$
\ENSURE An \NFA $\A_\varphi^N$
\STATE $s_0\gets\{\varphi\}$
\STATE $S\gets\{s_0,\emptyset\}$
\STATE $\rho\gets\emptyset$
\WHILE{there is an unexplored state $q\in S$}
  \FOR{each $\Pi\in 2^{\Prop\cup\{\Last\}}$}
    \STATE $\Theta \gets \Delta(q,\Pi)$
       \COMMENT{$\Delta(q,\Pi) =
       \bigwedge_{\psi\in q}\delta(\psi,\Pi)$}
    \FOR{each minimal $q'\subseteq\CL_\varphi$
          satisfying $\Theta$}
      \STATE $S\gets S\cup\{q'\}$
      \STATE $\rho\gets\rho\cup\{(q,\Pi,q')\}$
    \ENDFOR
  \ENDFOR
  \STATE Mark $q$ as explored
\ENDWHILE
\STATE \textbf{return}
$(2^{\Prop\cup\{\Last\}},S,\{s_0\},\rho,\{\emptyset\})$
\end{algorithmic}
\end{algorithm}

This is the standard transformation from alternating
to nondeterministic finite automata, specialized to
the \AFA associated with an \LTLf formula. Hence,
the resulting \NFA accepts exactly the marked traces
accepted by $\A_\varphi$.

\paragraph{Eliminating $\Last$}
The construction above uses the special proposition
$\Last$ to identify the last position of a finite trace.
We can easily eliminate this
proposition from the alphabet of the \NFA.
Given
\[
  \A_\varphi^N =
  (2^{\Prop\cup\{\Last\}},S,\{s_0\},\rho,\{\emptyset\}),
\]
we construct
\[
  \A_\varphi^{N'} =
  (2^\Prop,S\cup\{\mathit{ended}\},
   \{s_0\},\rho',\{\emptyset,\mathit{ended}\}),
\]
where $\mathit{ended}$ is a fresh state with no outgoing
transitions, and $\rho'$ is defined, for
$\Pi\subseteq\Prop$, by
\[
\begin{array}{rcl}
(q,\Pi,q')\in\rho'
&\mbox{if}&
(q,\Pi,q')\in\rho,\\[2pt]
(q,\Pi,\mathit{ended})\in\rho'
&\mbox{if}&
(q,\Pi\cup\{\Last\},\emptyset)\in\rho.
\end{array}
\]
Thus, transitions corresponding to nonfinal positions
are preserved, while transitions corresponding to the
last position lead to the new accepting state
$\mathit{ended}$.

Notice that $\emptyset$ remains an accepting state. Indeed, since
$
  \Delta(\emptyset,\Pi)=\true,
$
the state $\emptyset$ has a self-loop for every $\Pi$. Reaching $\emptyset$ means that all obligations have been discharged, independently of the remaining trace.
Moreover, if a transition $(q,\Pi,\emptyset)$ exists with $\Last\notin\Pi$, then $(q,\Pi\cup\{\Last\},\emptyset)$ also exists. Indeed, a transition to $\emptyset$ requires all obligations to be discharged at the current position. Marking this position as the last one cannot invalidate such a transition: strong-next requirements cannot contribute to a transition to $\emptyset$, while weak-next requirements become satisfied at the last position.
Consequently, accepting runs of $\A_\varphi^{N'}$ ending in $\emptyset$ correspond to accepting runs of $\A_\varphi^N$ on properly marked traces, just as accepting runs ending in $\mathit{ended}$ do. It follows that, for every nonempty finite trace $\pi$,
$
  \pi\in\L(\A_\varphi^{N'})
  \quad\mbox{iff}\quad
  \widehat{\pi}\in\L(\A_\varphi^N).
$
and therefore, by
Theorem~\ref{thm:ltlf-afa-correctness},
$
  \pi\models\varphi
  \quad\mbox{iff}\quad
  \pi\in\L(\A_\varphi^{N'}).
$

\begin{theorem}[Size of the \NFA]
\label{thm:ltlf-nfa-size}
For every \LTLf formula $\varphi$, an equivalent
\NFA over $2^\Prop$ with at most exponentially many
states in $|\varphi|$ can be constructed in
exponential time.
\end{theorem}

\begin{proof}
The states of the \NFA are subsets of
$\CL_\varphi$, whose cardinality is linear
in $|\varphi|$ by
Theorem~\ref{thm:ltlf-afa-size}.
Hence the \NFA has at most
$2^{O(|\varphi|)}$ states.

The construction can be carried out in exponential
time by generating the reachable states and their
transitions. Eliminating $\Last$ adds only one
state and does not increase the asymptotic bound.
\end{proof}

The exponential blowup from \AFA to \NFA is unavoidable
in general: there exist families of \AFA for which every
equivalent \NFA requires exponentially many states
\cite{CHANDRA:1981cr,Leiss81}.
Interestingly, this exponential blowup can occur even
for \AFA obtained from \LTLf formulas.

Consider the family of formulas
\[
  \varphi_n=\bigwedge_{i=1}^{n}\Diamond p_i,
\]
where $p_1,\ldots,p_n$ are distinct atomic propositions.
Each formula $\varphi_n$ has size $O(n)$, and hence its
corresponding \AFA has $O(n)$ states. However, every
equivalent \NFA requires at least $2^n$ states.
To see this, let $\A$ be any \NFA recognizing the language of $\varphi_n$. For each subset $I\subseteq\{1,\ldots,n\}$, let $a_I$ be the propositional interpretation in which exactly the propositions $p_i$ with $i\in I$ hold, and let $\overline{I}=\{1,\ldots,n\}\setminus I$.
Since the two-letter word $a_Ia_{\overline{I}}$ satisfies $\varphi_n$, there exists an accepting run of $\A$ on this word. Let $q_I$ be the state reached after reading $a_I$ along one such accepting run.
We claim that all states $q_I$ are distinct. Indeed, suppose that $q_I=q_J$ for two distinct subsets $I$ and $J$. Then, by combining the initial part of the accepting run on $a_Ia_{\overline{I}}$ with the final part of the accepting run on $a_Ja_{\overline{J}}$, we obtain an accepting run on $a_Ia_{\overline{J}}$. Similarly, combining the other two parts yields an accepting run on $a_Ja_{\overline{I}}$.
However, since $I\neq J$, either $J\setminus I\neq\emptyset$ or $I\setminus J\neq\emptyset$. In the first case, $a_Ia_{\overline{J}}$ does not satisfy $\varphi_n$, while in the second case, $a_Ja_{\overline{I}}$ does not satisfy $\varphi_n$. In either case, we obtain a contradiction.
Therefore, the states $q_I$ must be pairwise distinct. Since there are $2^n$ subsets of $\{1,\ldots,n\}$, every \NFA recognizing the language of $\varphi_n$ must have at least $2^n$ states.

Although the translation from \LTLf to \NFA may produce
an exponentially larger automaton in the worst case,
it is essentially the finite-trace counterpart of the
classical Vardi--Wolper translation from \LTL to
nondeterministic B\"uchi automata \cite{VardiW86}.
The latter has proved highly effective in practice
and is routinely used in automata-theoretic model
checking  \cite{Baier:2008vh}, including industrial verification based on
temporal specification languages such as Intel ForSpec
\cite{ForSpec02},  the standard Property Specification
Language (PSL) \cite{Eisner:2006tu}, and SystemVerilog Assertions
(SVA) \cite{SVA}.
This provides strong evidence for the practical
applicability of the corresponding construction for
\LTLf.

\subsection{From Nondeterministic to Deterministic Finite Automata}
\label{sec:nfa-dfa}

Every \NFA can be transformed into
an equivalent \DFA by the classical
subset construction \cite{RaSc59}. We apply this construction
to the \NFA obtained in the previous subsection, after
eliminating the special proposition $\Last$.

Let
\[
  \A_\varphi^{N'} =
  (2^\Prop,S,\{s_0\},\rho,F)
\]
be the \NFA associated with an \LTLf formula $\varphi$.
We construct the \DFA
\[
  \A_\varphi^D =
  (2^\Prop,2^S,\{s_0\},\delta_D,F_D),
\]
where the states are subsets of $S$, the initial state
is $\{s_0\}$, and the transition function is defined by
\[
  \delta_D(T,\Pi)=
  \{q'\in S\mid
    \exists q\in T:\ (q,\Pi,q')\in\rho\}.
\]
The accepting states are
\[
  F_D=
  \{T\subseteq S\mid T\cap F\neq\emptyset\}.
\]

Intuitively, each state of the \DFA represents the set
of states that the \NFA can reach after reading the same
finite trace. The \DFA accepts a trace precisely when
at least one of these states is accepting in the \NFA.
By the correctness of the subset construction,
$\A_\varphi^D$ recognizes exactly the same language as
$\A_\varphi^{N'}$, and hence
\[
  \pi\models\varphi
  \quad\mbox{iff}\quad
  \pi\in\L(\A_\varphi^D).
\]

\begin{theorem}[Size of the DFA]
\label{thm:ltlf-dfa-size}
For every \LTLf formula $\varphi$, an equivalent
\DFA over $2^\Prop$ with at most doubly exponentially
many states in $|\varphi|$ can be constructed in
doubly exponential time.
\end{theorem}

\begin{proof}
By Theorem~\ref{thm:ltlf-nfa-size}, the \NFA
associated with $\varphi$ has at most
$2^{O(|\varphi|)}$ states. By the classical
subset construction \cite{RaSc59}, an \NFA
with $n$ states can be transformed into an
equivalent \DFA with at most $2^n$ states.
Hence the resulting \DFA has at most
$
  2^{2^{O(|\varphi|)}}
$
states. The construction can be performed within
the same asymptotic time bound.
\end{proof}

The exponential blowup from \NFA to \DFA is also
unavoidable in general: there exist families of \NFA
for which every equivalent \DFA requires exponentially
many states \cite{RaSc59}.
Again, this can occur for automata obtained from
\LTLf formulas.

Consider the family
\[
  \psi_n=\Diamond(p\land\Next^{n-1}\Last),
\]
where $\Last=\neg\Next\true$ is the \LTLf
formula characterizing the last position of a trace,
and $\Next^{n-1}$ denotes $n-1$ nested applications
of $\Next$. The formula $\psi_n$ has size $O(n)$
and expresses that $p$ holds at the $n$-th position
from the end of the trace.
An equivalent \NFA with $O(n)$ states can be constructed by nondeterministically guessing a position where $p$ holds and then counting exactly $n-1$ further positions before accepting at the end of the trace.
We now show that every equivalent \DFA requires at least $2^n$ states. Consider all words of length $n$ over the alphabet $\{\emptyset,\{p\}\}$. There are $2^n$ such words. We claim that any two distinct words $u$ and $v$ of length $n$ must lead to distinct states of the \DFA.
Indeed, since $u\neq v$, there exists a position $i$, with $1\leq i\leq n$, at which they differ. Without loss of generality, assume that $p$ holds at position $i$ of $u$ but not at position $i$ of $v$.
Let $w$ be any word of length $i-1$ over $\{\emptyset,\{p\}\}$. In both $uw$ and $vw$, the $n$-th position from the end is precisely position $i$ of the original word. Consequently, $uw$ satisfies $\psi_n$, whereas $vw$ does not.
If the \DFA reached the same state after reading $u$ and $v$, it would necessarily either accept both $uw$ and $vw$ or reject both, contradicting the fact that exactly one of them satisfies $\psi_n$.
Therefore, all $2^n$ words of length $n$ must lead to distinct states, and every \DFA recognizing the language of $\psi_n$ requires at least $2^n$ states.

Although \NFA determinization may produce an exponentially
larger \DFA in the worst case, such blowups are rarely
encountered in practice. The subset construction can be performed
incrementally, generating only states reachable from
the initial state. Moreover, the resulting \DFA can
be minimized in polynomial time using standard automata
minimization algorithms. Indeed, it has been observed
repeatedly that determinization followed by minimization
can produce a \DFA that is smaller than the original \NFA
\cite{TabakovV05,ArmoniEtAl06,RozierV12,TabakovRV12}.

The availability of a \DFA is particularly important
for synthesis. Unlike an \NFA, whose transitions may
lead to several possible successor states, a \DFA
has a uniquely determined successor state for each
input letter. This allows us to use the \DFA as the
basis for a game between an agent and its
environment, as we shall see later.

\section{Reasoning in \LTLf}
\label{sec:ltlf-reasoning}

We now show how the automata constructions developed in the previous section can be used to solve the main reasoning problems in \LTLf, namely satisfiability, validity, and logical implication. We provide direct automata-theoretic procedures for these problems and analyze their computational complexity and algorithmic properties.

\paragraph{Satisfiability}
An \LTLf formula $\varphi$ is satisfiable if there
exists a finite trace $\pi$ such that
$\pi\models\varphi$.
By the automata constructions of the previous section,
we can construct an \NFA $\A_\varphi^{N'}$ that accepts
exactly the finite traces satisfying $\varphi$.
Hence,
\[
  \varphi\mbox{ is satisfiable}
  \quad\mbox{iff}\quad
  \L(\A_\varphi^{N'})\neq\emptyset.
\]

Nonemptiness of an \NFA can be checked by determining
whether an accepting state is reachable from an initial
state. This can be done in time linear in the size of
the automaton and in nondeterministic logarithmic space
\cite{RaSc59}.

Since $\A_\varphi^{N'}$ may have exponentially many
states in $|\varphi|$, explicitly constructing the
automaton would yield an exponential-time procedure.
However, the construction can be performed on the fly.
Indeed, each state of $\A_\varphi^{N'}$ is a subset
of the syntactic closure $\CL_\varphi$, and can
therefore be represented using polynomial space
in $|\varphi|$. Moreover, successor states can be
generated in polynomial space.

We can thus check nonemptiness by nondeterministically
exploring the implicit transition graph, storing only
the current state and a counter bounded by the number
of states. Since the automaton has at most exponentially
many states, both require polynomial space.
Consequently, nonemptiness can be decided in
nondeterministic polynomial space, which coincides
with PSPACE by Savitch's theorem \cite{Savitch70}.

\paragraph{Validity}
An \LTLf formula $\varphi$ is valid if it is satisfied
by every finite trace. By the semantics of negation,
\[
  \varphi\mbox{ is valid}
  \quad\mbox{iff}\quad
  \neg\varphi\mbox{ is unsatisfiable}.
\]
Thus, validity can be checked by constructing the
\NFA for $\neg\varphi$ and testing it for emptiness.
This can also be done in PSPACE.

\paragraph{Logical implication}
Given two \LTLf formulas $\varphi$ and $\psi$,
logical implication is defined by
$\varphi\models\psi$ if every finite trace satisfying
$\varphi$ also satisfies $\psi$.
Equivalently,
\[
  \varphi\models\psi
  \quad\mbox{iff}\quad
  \varphi\land\neg\psi
  \mbox{ is unsatisfiable}.
\]
Hence, logical implication can be checked by
constructing the \NFA for
$\varphi\land\neg\psi$ and testing it for emptiness.
Again, this can be done in PSPACE.
We therefore obtain the following result.

\begin{theorem}[Automata-theoretic reasoning]
\label{thm:ltlf-automata-reasoning}
Satisfiability, validity, and logical implication
for \LTLf can be decided in PSPACE by reducing them
to nonemptiness of nondeterministic finite automata
constructed on the fly.
\end{theorem}

Together with the PSPACE-hardness result established
in Section~\ref{sec:ltlf}, this provides a direct
automata-theoretic characterization of the complexity
of reasoning in \LTLf.

\section{Model Checking in \LTLf}
\label{sec:ltlf-model-checking}

Next, we consider model checking, namely the problem of
verifying whether all executions of a transition system
satisfy a given \LTLf specification.
Let $\T=(S,S_0,R,\lambda)$ be a finite-state
transition system, where $S$ is a finite set of states,
$S_0\subseteq S$ is the set of initial states,
$R\subseteq S\times S$ is the transition relation,
and $\lambda:S\to 2^\Prop$ labels each state with
the propositions that hold in it.
A finite execution of $\T$ is a nonempty sequence
$s_0\cdots s_n$ such that $s_0\in S_0$ and
$(s_i,s_{i+1})\in R$ for $0\leq i<n$.
It induces the finite trace
$\lambda(s_0)\cdots\lambda(s_n)$.
We denote by $\L(\T)$ the language of all such traces.
We say that $\T$ satisfies an \LTLf formula $\varphi$,
written $\T\models\varphi$, if
\[
  \pi\models\varphi
  \qquad\mbox{for every }\pi\in\L(\T).
\]

The key observation is that $\L(\T)$ is a regular
language. Indeed, $\T$
can be represented by an \NFA $\A_\T$ whose states
and transitions correspond to those of $\T$, with an
additional initial state that reads the label of an
initial state of $\T$. Moreover, $\L(\T)$ is closed
under nonempty prefixes, since every finite prefix
of an execution is itself an execution. Accordingly,
all states of $\A_\T$ corresponding to states of $\T$
are accepting.
Thus, $\A_\T$ recognizes exactly $\L(\T)$ and can
be constructed in time linear in the size of $\T$.

Model checking can then be reduced to checking whether
there exists an execution of $\T$ that violates
$\varphi$. More precisely,
\[
  \T\models\varphi
  \quad\mbox{iff}\quad
  \L(\A_\T)\cap\L(\A_{\neg\varphi}^{N'})
  =\emptyset,
\]
where $\A_{\neg\varphi}^{N'}$ is the \NFA associated
with $\neg\varphi$, constructed as in the previous
section.

Since the intersection of two \NFA can be represented
by their synchronous product, model checking reduces
to checking the emptiness of
$\A_\T\times\A_{\neg\varphi}^{N'}$.
The product automaton can be constructed on the fly,
using the \NFA construction of the previous section
for $\neg\varphi$.
The \NFA $\A_\T$ has size linear in $|\T|$,
while $\A_{\neg\varphi}^{N'}$ has at most
exponentially many states in $|\varphi|$.
Hence, the product automaton has at most
\[
  |\A_\T|\cdot 2^{O(|\varphi|)}
\]
states. Its nonemptiness can be checked on the fly,
as in the case of satisfiability, yielding a PSPACE
procedure. Alternatively, explicit construction
and reachability analysis take time polynomial
in $|\T|$ and exponential in $|\varphi|$.
PSPACE-hardness follows from \LTLf unsatisfiability by
considering a transition system that generates all
nonempty finite traces over $2^\Prop$, see~\ref{app:ltlf-mc-hardness}.

\begin{theorem}[\LTLf model checking]
\label{thm:ltlf-model-checking}
Model checking finite-state transition systems against
\LTLf specifications is PSPACE-complete. Moreover,
it can be performed in time polynomial in the size
of the transition system and at most exponential
in the size of the formula.
\end{theorem}

\paragraph{\LTLf model checking over infinite executions}
The model-checking problem considered above concerns all
finite executions of a transition system. A different
problem arises when considering infinite executions
instead of finite ones: we require that every infinite
execution have some finite prefix satisfying the
\LTLf specification $\varphi$.
As in standard automata-theoretic model checking
\cite{Baier:2008vh}, we can now view $\T$ as a
B\"uchi automaton with all states accepting, whose
language $\L_\omega(\T)$ consists of the infinite
traces generated by $\T$. We then consider the property
\[
  \forall\pi\in\L_\omega(\T)\;
  \exists n\geq 1:
  \pi[1,n]\models\varphi.
\]

Notice that the order of quantification is essential:
the length of the satisfying prefix may depend on
the particular infinite execution.
This variant of \LTLf model checking has been studied
by Bansal et al.~\cite{BansalLTVW23}, who established
the following result.

\begin{theorem}[Bansal et al.~\cite{BansalLTVW23}]
\label{thm:ltlf-infinite-model-checking}
\LTLf model checking over infinite
executions, requiring every infinite execution to
have a finite prefix satisfying an \LTLf specification,
is EXPSPACE-complete.
\end{theorem}
This contrasts with the PSPACE-completeness of
model checking over finite executions. In the
infinite-execution setting, the specification must
be satisfied on some finite prefix of every infinite
trace, with no fixed prefix length prescribed
in advance.

\section{Synthesis in \texorpdfstring{$\mathrm{LTL}_f$}{LTLf}}
\label{sec:ltlf-synthesis}

We now turn from reasoning to synthesis:
constructing an agent whose interaction with an environment
fulfills a given \LTLf specification. While satisfiability
asks for a single finite trace satisfying the specification,
synthesis asks for a strategy that guarantees its satisfaction
regardless of the environment's choices. This is a finite-trace
version of the classical Church realizability problem
\cite{Chu63,PnueliR89}.

\subsection{Realizability and synthesis}
\label{subsec:synthesis-semantics}

Let $\Prop$ be a finite set of propositions partitioned
into two disjoint sets
$\Prop=\AgentP\mathbin{\dot\cup}\EnvP$.
The propositions in $\AgentP$ are controlled by the
agent, while those in $\EnvP$ are controlled by the
environment. We introduce a distinguished proposition
$\done\notin\Prop$, controlled by the agent, to signal
completion of the finite trace to be evaluated against
the specification. Raising $\done$ does not terminate
the interaction, nor does it imply that the specification
is satisfied. For simplicity, we assume that $\varphi$ does not mention
$\done$.

We adopt an \emph{agent-first} convention, inspired by
reasoning about actions \cite{Reit01} and planning
\cite{MalikGhallab:2008vl}. At each instant, the agent
first chooses an action, and the environment
produces its reaction to the action. We later consider the alternative
\emph{environment-first} convention, in which the
environment moves before the agent.
These two conventions correspond to the distinction between ``Moore" (output-first) and ``Mealy" (input-first) conventions in classical \LTL reactive synthesis, where the agent/system chooses its output either before or after observing the current environment input, respectively \cite{JacobsKleinSchirmer2016}.

Under the \emph{agent-first} convention, an infinite trace is
\[
  \pi=(a_1,e_1)(a_2,e_2)\cdots
  \in(2^{\AgentP\cup\{\done\}}\times2^{\EnvP})^\omega,
\]
where $a_i\in2^{\AgentP\cup\{\done\}}$ is chosen before
the environment selects $e_i\in2^{\EnvP}$.
We identify $(a_i,e_i)$ with the corresponding
propositional interpretation
$a_i\cup e_i\in2^{\Prop\cup\{\done\}}$
at position $i$.

An agent strategy is a function
\[
  \sigma:(2^{\EnvP})^*
  \longrightarrow 2^{\AgentP\cup\{\done\}}.
\]
Given an infinite sequence of environment reactions
$\zeta=e_1e_2\cdots\in(2^{\EnvP})^\omega$,
the strategy $\sigma$ induces an infinite trace
$\pi(\sigma,\zeta)=(a_1,e_1)(a_2,e_2)\cdots$,
where
\[
  a_i=\sigma(e_1\cdots e_{i-1}).
\]
Thus, the agent can use all previously observed
environment reactions, but not the current one.
Given an \LTLf formula $\varphi$, a strategy $\sigma$ is \emph{winning} if for all
$\zeta=e_1e_2\cdots\in(2^{\EnvP})^\omega$ there exists a $k$ such that $k+1$ is the \emph{first} position at which $\done\in a_{k+1}$, and
\[
                  \pi(\sigma,\zeta)[1,k]\models\varphi.
\]

The position carrying the first $\done$ is excluded
from the finite trace being evaluated: the agent has
already observed the environment reaction at position
$k$ before choosing to signal completion at position
$k+1$. If $\done$ is raised at the first position,
never raised, or raised after a trace that does not
satisfy $\varphi$, the interaction is losing.
An \LTLf formula $\varphi$ over $\Prop$ is
\emph{realizable} if there exists a winning agent
strategy. \emph{Synthesis} is the problem of
constructing such a strategy.

The explicit completion signal $\done$ is not
essential to the definition of synthesis, but
makes the termination of the finite trace explicit.
In particular, for strategies constructed to raise
$\done$ only after satisfying $\varphi$, verifying
successful completion reduces to standard \LTL
model checking of $\Diamond\done$.
Without an explicit completion signal, one must
instead verify that every infinite interaction
has a finite prefix satisfying $\varphi$,
as in the infinite-execution model-checking problem
of Section~\ref{sec:ltlf-model-checking}; see also \cite{BansalLTVW23}.

\subsection{DFA games and winning regions}
\label{subsec:dfa-games}

\emph{\DFA games} are two-player games between an
agent and an environment, played on a deterministic
finite automaton. Let
\[
  G=(2^\Prop,S,s_0,\delta,F)
\]
be a \DFA, where
$\Prop=\AgentP\mathbin{\dot\cup}\EnvP$.
At each round, the agent first chooses
$a\in2^\AgentP$, and the environment then chooses
$e\in2^\EnvP$. The game moves from state $s$ to
$\delta(s,a\cup e)$.
The objective of the agent is to force the automaton
to reach an accepting state in $F$ after finitely
many rounds, regardless of the environment's choices.

For a set of states $Z\subseteq S$, we define the
\emph{adversarial preimage} $\PreAdv(Z)$ as the set
of states from which the agent can force the
automaton into $Z$ in one round, regardless of
the environment's reaction. Formally,
\[
  \PreAdv(Z)=
  \bigl\{s\in S\mid
  \exists a\in2^{\AgentP}\;
  \forall e\in2^{\EnvP}:
  \delta(s,a\cup e)\in Z\bigr\}.
\]

Using the adversarial preimage, we characterize
the \emph{winning region} $\Win(G)$, consisting of
the states from which the agent can force the
automaton to reach an accepting state.
We define $\Win(G)$ as a least fixpoint
\cite{tarski1955lattice,thomas2002infinite},
using the following approximants:
\[
\begin{array}{rcl}
  W_0 &=& F,\\
  W_{i+1} &=& W_i\cup\PreAdv(W_i)\\

  \Win(G)&=&\bigcup_{i} W_i.
  \end{array}
\]
Each $W_i$ consists of the states from which the
agent can force the automaton to reach $F$ in
at most $i$ rounds. Equivalently,
\[
  \Win(G)=\mu Z.\bigl(F\cup\PreAdv(Z)\bigr),
\]
where $\mu$ denotes the least fixpoint of the
monotone operator
$\lambda Z.F\cup\PreAdv(Z)$.
Note that, since each iteration either adds further states of the \DFA or reaches the fixpoint, the computation terminates after at most $|S|$ iterations.

\begin{theorem}[DFA winning region]
\label{thm:dfa-winning-region}
The agent can force the automaton $G$ to reach an
accepting state in $F$ after finitely many rounds
from state $s$ if and only if $s\in\Win(G)$.
\end{theorem}

\begin{proof}
For each $s\in\Win(G)$, let
$r(s)=\min\{i\mid s\in W_i\}$.
At a state of rank $i>0$, the definition of
$\PreAdv$ guarantees an agent choice that sends
every environment reaction to a state of strictly
smaller rank. Hence, the agent eventually reaches
$F$.
Conversely, from a state outside $\Win(G)$,
for every agent choice the environment can select
a reaction that keeps the successor outside
$\Win(G)$.
This is because the iteration has reached its
fixpoint, i.e., $\PreAdv(\Win(G))\subseteq\Win(G)$.
Thus, the environment can prevent
the agent from reaching $F$.
\end{proof}

We observe that a \DFA game can be viewed as a standard two-player
reachability game on a graph \cite{Maza02,Fijalkow2026}.
The states $s\in S$ are positions where the agent
chooses an action $a$. The game then moves to an
intermediate position $(s,a)$, where the environment
chooses its reaction $e$, leading to the successor
state $\delta(s,a\cup e)$. These intermediate
positions belong to the game graph, not to the
automaton itself. This turn-based interpretation
explains the quantifier alternation in $\PreAdv$.

\subsection{Constructing strategies as transducers}
\label{subsec:strategy-transducers}

The winning-region computation also yields a
finite-state agent strategy. For each
$s\in\Win(G)\setminus F$, let
\[
  \omega(s)=
  \bigl\{a\in2^{\AgentP}\mid
  \forall e\in2^{\EnvP}:
  \delta(s,a\cup e)\in W_{r(s)-1}\bigr\}.
\]
By the definition of the winning region,
$\omega(s)$ is nonempty for every
$s\in\Win(G)\setminus F$.

Choose one $a_s\in\omega(s)$ for each
$s\in\Win(G)\setminus F$, and fix an arbitrary
$a_{\mathrm{done}}\in2^{\AgentP\cup\{\done\}}$
containing $\done$.
If $s_0\in\Win(G)$, we construct a Moore transducer
\cite{moore1956gedanken,balachander2023hints}
\[
  T_G=(2^{\EnvP},Q,s_0,\rho,\lambda),
  \qquad Q=\Win(G).
\]
where output function
$\lambda:Q\to2^{\AgentP\cup\{\done\}}$ is
\[
  \lambda(s)=
  \begin{cases}
    a_s, & s\notin F,\\
    a_{\mathrm{done}}, & s\in F,
  \end{cases}
\]
and the transition function
$\rho:Q\times2^{\EnvP}\to Q$ is
\[
  \rho(s,e)=
  \begin{cases}
    \delta(s,a_s\cup e), & s\notin F,\\
    s, & s\in F.
  \end{cases}
\]

Until an accepting state is reached, the transducer
outputs an agent choice that decreases the rank and
updates its state according to the environment's
reaction. Upon reaching an accepting state, it
outputs $\done$ and remains in that state.
Since only the first occurrence of $\done$ matters,
the subsequent interaction is irrelevant to the
satisfaction of the specification.

The construction above selects one agent choice
$a_s\in\omega(s)$ for each winning state outside $F$.
Instead of fixing these choices, we can retain all
of them, obtaining a nondeterministic
\emph{strategy generator}. Its nondeterminism is
of the ``don't-care'' kind: every possible choice
leads to a winning strategy. Thus, any resolution
of the nondeterminism yields a deterministic
transducer implementing a winning strategy.

\begin{theorem}[Strategy transducer]
There exists a winning agent strategy that raises
$\done$ after reaching an accepting state of $G$
if and only if $s_0\in\Win(G)$.
Moreover, whenever $s_0\in\Win(G)$, every transducer
$T_G$ obtained by the construction above implements
such a strategy.
\end{theorem}

\begin{proof}
If $s_0\in\Win(G)$, every such transducer chooses,
at each state outside $F$, an agent action that
decreases the rank, regardless of the environment's
reaction. Hence, it reaches $F$ after finitely many
rounds and raises $\done$ at the next position.
Conversely, any winning agent strategy must raise
$\done$ after a finite trace that takes $G$ to an
accepting state. Therefore, the agent can force
the automaton to reach $F$, implying
$s_0\in\Win(G)$ by the preceding theorem.
\end{proof}

\subsection{Automata-theoretic synthesis}
\label{subsec:ltlf-synthesis-complexity}

Let $\varphi$ be an \LTLf formula over $\Prop$.
By the constructions of Section~\ref{sec:ltlf-automata},
we obtain an equivalent \DFA
\[
  \A_\varphi^D=(2^\Prop,S,s_0,\delta_D,F)
\]
accepting exactly the finite traces satisfying
$\varphi$. We interpret this automaton as a
DFA game, compute its winning region, and,
if $s_0\in\Win(\A_\varphi^D)$, construct a
winning strategy transducer as described above.
The synthesis procedure therefore consists of
the following steps:
\[
  \varphi\longrightarrow\text{\AFA}
  \longrightarrow\text{\NFA}
  \longrightarrow\text{\DFA}
  \longrightarrow\text{reachability game}
  \longrightarrow\text{strategy transducer}.
\]

\begin{theorem}[Correctness of \LTLf synthesis]
An \LTLf formula $\varphi$ is realizable if and
only if $s_0\in\Win(\A_\varphi^D)$.
If $\varphi$ is realizable, a winning agent strategy
can be represented by a finite-state transducer.
\end{theorem}
\begin{proof}
By the correctness of the automata construction,
$\A_\varphi^D$ accepts exactly the finite traces
satisfying $\varphi$. Hence, an agent strategy
is winning for $\varphi$ if and only if it
guarantees that the corresponding \DFA reaches
an accepting state before $\done$ is raised.
Since traces are nonempty, $s_0\notin F$, and hence
reaching $F$ takes at least one round.
By the preceding results, this is possible
if and only if $s_0\in\Win(\A_\varphi^D)$,
and whenever this holds, a winning strategy
can be implemented by a finite-state transducer.
\end{proof}

\begin{theorem}[Complexity of \LTLf synthesis]
\LTLf realizability is $2\mathrm{EXPTIME}$-complete, and a winning
finite-state agent strategy, when one exists, can be constructed in doubly
exponential time.
\end{theorem}
\begin{proof}
Let $n=|\varphi|$. By the automata constructions
of Section~\ref{sec:ltlf-automata}, the \AFA has
$O(n)$ states, the \NFA has at most $2^{O(n)}$
states, and the \DFA has at most
$2^{2^{O(n)}}$ states. Computing the winning region
and constructing a strategy transducer take
polynomial time in the size of the \DFA game.
Hence, the entire synthesis procedure takes
doubly exponential time.
A matching $2\mathrm{EXPTIME}$ lower bound can be shown by reduction from the acceptance problem for alternating Turing machines using exponential space.
Such lower bounds were shown first by Vardi and Stockmeyer~\cite{VardiStockmeyer85} for CTL$^*$ reasoning, and then for \LTL realizability by Rosner~\cite{Rosner92}.
We adapt here that approach to \LTLf realizability.
The detailed reduction is given in \ref{app:ltlf-hardness}.
\end{proof}

The complexity bound matches that of classical
synthesis for infinite-trace \LTL. However, synthesis
for \LTLf relies on ordinary determinization of
finite automata and reachability games, rather than
determinization of automata on infinite words and
games with more complex acceptance conditions
\cite{Vardi07}.

\subsection{Environment-first synthesis}
\label{subsec:environment-first}

We now consider the \emph{environment-first} convention, as an alternative to the agent-first convention.  At each instant, the environment first supplies its
current state or reaction, and the agent then instructs its next action.
Thus, instants consist of $(e_i,a_i)$ pairs formed by the current environment reaction and the
new action instructed by the agent, rather than pairing an executed agent action with its
resulting environment reaction. The agent strategy has the form
\[
 \sigma:(2^{\EnvP})^+\longrightarrow2^{\AgentP\cup\{\done\}},
 \qquad a_i=\sigma(e_1\cdots e_i).
\]

Under the environment-first convention, the first
occurrence of $\done$ at position $k$ identifies
the finite trace \emph{including} position $k$.
The interaction is winning precisely if
$\pi[1,k]\models\varphi$; if $\done$ never occurs,
or the selected trace violates $\varphi$, the
agent loses. As before, $\varphi$ does not mention
$\done$, which only determines the finite trace
on which the specification is evaluated.

The environment-first game has a similarly simple reachability
solution, but the first $\done$-carrying position is part of the checked
trace. Thus the agent may win by choosing $\done$ \emph{on} a transition
leading to $F$.

For the environment-first convention, we define the adversarial preimage by
\[
  \PreAdv_{\mathrm{EF}}(Z)=
  \bigl\{s\in S\mid
  \forall e\in2^{\EnvP}\;
  \exists a\in2^{\AgentP}:
  \delta(s,a\cup e)\in Z\bigr\}.
\]
The winning region is computed by the usual reachability iteration
\[
 V_0=F,\qquad V_{i+1}=V_i\cup\PreAdv_{\mathrm{EF}}(V_i),\qquad
 \Win_{\mathrm{EF}}(G)=\bigcup_{i\geq0}V_i.
\]

Thus, under both agent-first and environment-first
conventions, the winning region is characterized by
a standard reachability fixpoint. The two conventions
differ in the order of quantification in their
predecessor operators and in the treatment of
completion: in the environment-first convention,
$\done$ is raised on a transition into $F$,
whereas in the agent-first convention it is
raised after reaching $F$.

\begin{theorem}[Environment-first synthesis]
The formula $\varphi$ is realizable if and only if
$s_0\in\Win_{\mathrm{EF}}(A^D_\varphi)$.
\end{theorem}

\begin{proof}
For each $s\in\Win_{\mathrm{EF}}(\A_\varphi^D)$, let
$r(s)=\min\{i\mid s\in V_i\}$. If
$s_0\in\Win_{\mathrm{EF}}(\A_\varphi^D)$, then, at each state
$s$ with $r(s)>0$ and for each environment reaction $e$, the
agent can choose $a$ such that $r(\delta_D(s,a\cup e))<r(s)$,
raising also $\done$ if $\delta_D(s,a\cup e)\in F$. Since
$s_0\notin F$, the agent eventually raises $\done$ on a
transition into $F$.
Conversely, suppose that
$s_0\notin\Win_{\mathrm{EF}}(\A_\varphi^D)$. Since the iteration
has reached its fixpoint, from every state outside
$\Win_{\mathrm{EF}}(\A_\varphi^D)$ there is an environment
reaction such that, for every agent choice, the successor is
also outside it. Hence, the environment can prevent the agent
from reaching $F$, and no agent strategy is winning.
\end{proof}

While in the agent-first convention the transducer
outputs the agent's choice based on its current state
(Moore machine), in the environment-first convention
the output also depends on the current environment
input (Mealy machine)
\cite{moore1956gedanken,mealy1955method}.
Specifically, the transducer stores the current
\DFA state $s$ and, after receiving the environment
input $e$, chooses an action $a$ such that
$\delta_D(s,a\cup e)$ has smaller rank than $s$, raising
also $\done$ if $\delta_D(s,a\cup e)\in F$.
After the first completion signal, the transducer
may continue arbitrarily.

\medskip

Although agent-first and environment-first synthesis differ in the
order of moves and in the interpretation of an instant, the two
formulations are essentially equivalent. Indeed, one can translate
specifications from either convention to the other by shifting the
interpretation of agent actions by one position, using an additional
dummy position at the beginning or end of the trace. This shift
preserves the information available to the agent when choosing
its actions. The dummy agent and environment valuations are
unrestricted.

\begin{theorem}[Correspondence of synthesis conventions]
\label{thm:synthesis-correspondence}
Agent-first and environment-first \LTLf synthesis are mutually
reducible by linear-size translations of the specifications.
The translations preserve realizability, and winning strategies
can be effectively transformed in both directions.
\end{theorem}
\begin{proof}
The mutual translations preserve satisfaction on
corresponding finite traces and allow winning
strategies to be transformed in both directions.
The detailed constructions
are given in~\ref{app:synthesis-correspondence}.
\end{proof}

\section{Expressive Power of \LTLf}
\label{sec:ltlf-expressiveness}

We now examine the expressive power of \LTLf over finite
traces. We first relate \LTLf to first-order logic over
finite linear orders, and then compare it with regular
expressions. This allows
us to characterize precisely the class of properties
expressible in \LTLf and identify its limitations with
respect to regular specifications.

\subsection{\LTLf and First-Order Logic}

We show how to translate \LTLf into \emph{first-order logic} (\FOL)
over finite linear order sequences\footnote{More precisely  \emph{monadic first-order logic on finite linearly ordered domains}, sometimes denoted as {\sc fo[$<$]}.}.   Specifically, we consider a
first-order language that is
formed by the two binary predicates $succ$ and $<$ (which we use in the
usual infix notation) plus equality, a unary predicate for each symbol in
$\Prop$ and two constants $\first$ and $\last$.  Then we restrict our interest
to \emph{finite linear ordered \FOL interpretation}, which are \FOL
interpretations of the form $\I=(\Delta^\I,\cdot^\I)$, where the domain is $\Delta^\I = \{1,\ldots,n\}$, with $n\geq 1$, and
the interpretation function $\cdot^\I$  interprets binary predicates and constants in a fixed way:
\begin{itemize}
\item $\mathit{succ}^\I
= \{(i,i+1) \mid 1\leq i<n\}$;
\item $<^\I
= \{(i,j) \mid 1\leq i,j\leq n \text{ and } i<j\}$;
\item $=^\I
= \{(i,i) \mid 1\leq i\leq n\}$;
\item $\first^\I=1$ and
$\mathit{last}^\I=n$.
\end{itemize}
In fact, $succ$, $=$, $\first$ and $last$ can all be defined in terms of $<$.
Specifically:
\begin{itemize}
\item $succ(x,y) ~\doteq~ (x < y) \land \lnot \exists z. x< z < y$;
\item $x = y ~\doteq~
\forall z.\bigl((x<z)\equiv(y<z)\bigr)$;
\item  $\first$ can be defined as that $x$ such that
$\lnot\exists y. succ(y,x)$, and
$last$ as that $x$ such that $\lnot\exists y. succ(x,y)$.
\end{itemize}
For convenience, we keep these symbols in the language.
Also, we use the usual abbreviation $x \leq y$ for
$x < y \lor x = y$.

Despite the obvious notational differences, it is easy to see that
finite linear ordered \FOL interpretations and finite traces are
isomorphic.  Indeed, given a finite trace $\pi$ we define the
corresponding finite \FOL interpretation $\I=(\Delta^\I,\cdot^\I)$ as
follows:
$\Delta^\I = \{1,\ldots,n\}$ (with $n = \length(\pi)$),
where the binary predicates and constants have the
interpretations defined above, and for each $A\in\Prop$,
$A^\I=\{i\mid A\in\pi_i\}$.
Conversely, given a finite linear ordered \FOL interpretation
$\I=(\Delta^\I,\cdot^\I)$, with $\Delta^\I=\{1,\ldots, n\}$, we define the
corresponding finite trace $\pi$ as follows:
$\length(\pi) = n$; and for each position $1\leq i \leq n$, we have $\pi_i = \{A \mid i \in A^\I\}$.

We can then define a translation function $\fol(\varphi,x)$
that, given an \LTLf formula $\varphi$ and a variable $x$,
returns a corresponding \FOL formula with $x$ as its only
free variable. The translation is defined by induction on
the structure of $\varphi$, restricting without loss of
generality to $\lnot$, $\land$, $\Next$, and $\Until$.
In the following clauses, quantified variables are always
chosen fresh to avoid variable capture.

\begin{itemize}
\item $\fol(A,x) =A(x)$

\item $\fol(\lnot \varphi,x) = \lnot \fol(\varphi,x)$

\item $\fol(\varphi \land \varphi',x) = \fol(\varphi,x) \land \fol(\varphi',x)$

\item $\fol(\Next\varphi,x) =
\exists y.\bigl(succ(x,y)\land\fol(\varphi,y)\bigr)$

\item $\fol(\varphi\Until\varphi',x) =
\exists y.\bigl(
x\leq y\leq\last
\land\fol(\varphi',y)
\land\forall z.\bigl(
(x\leq z<y)\rightarrow\fol(\varphi,z)
\bigr)\bigr)$
\end{itemize}
In particular, the \FOL sentence
$\fol(\varphi,\first)$ expresses satisfaction
of $\varphi$ over the entire trace.

\begin{theorem}\label{thm:ltt2fol}
Given a nonempty finite trace $\pi$, its corresponding
finite linear ordered \FOL interpretation $\I$,
and a position $1\leq i\leq\length(\pi)$, we have
\[\pi,i \models \varphi \quad\mbox{iff}\quad \I,[x/i] \models \fol(\varphi,x)\]
where $[x/i]$ stands for a variable assignment that assigns to the free
variable $x$ of $\fol(\varphi,x)$ the value $i$.
\end{theorem}
\begin{proof}
By induction on the \LTLf formula.
\end{proof}

The converse also holds, yielding the following
expressive-power characterization:
\begin{theorem}[\cite{GabbayPSS80}\footnote{Specifically, this result is a direct consequence of Theorem 2.2 in \cite{GabbayPSS80} on ``discrete complete models'', which include finite sequences. That theorem strengthens an analogous one in \cite{Kamp68} by avoiding the use of past operators.}]\label{thm:ltl-fol}
\LTLf has the same expressive power as \FOL.
\end{theorem}

\subsection{Regular Temporal Specifications}
\label{sec:regular-temporal-specifications}

We now introduce regular languages,  concretely represented as regular expressions or finite state automata \cite{Hopcroft:1979ty,Khoussainov:2001ty}, as a form of temporal specification over finite traces. In particular, we focus on regular expressions.

We consider as the alphabet the set of propositional interpretations $2^\Prop$  over the propositional symbols $\Prop$.
Then \RE expressions are defined as follows:
$\varrho ::= \emptyset\mid
                     A \mid  \varrho_1+\varrho_2 \mid \varrho_1; \varrho_2 \mid\varrho^*$,
where $A\in 2^\Prop$ and $\emptyset$ denotes the empty language.
We denote by $\L(\varrho)$ the language recognized
by a \RE expression $\varrho$ ($\L(\emptyset)=\emptyset$).
Unlike \LTLf traces, which we assume to be nonempty,
regular languages may contain the empty word.
Throughout the expressive-power comparison, we
therefore consider the languages defined by regular
expressions restricted to nonempty words.

In fact, it is convenient to introduce some syntactic sugar and redefine
\RE as follows:
\[\varrho ::= \phi \mid  \varrho_1+\varrho_2 \mid \varrho_1; \varrho_2 \mid\varrho^*\]
where $\phi$ is a propositional formula, interpreted as
the union of all one-letter words whose propositional
interpretations satisfy $\phi$, that is,
$\L(\phi)=\{A\in 2^\Prop\mid A\models\phi\}$.
In particular, $\false$ denotes the empty language,
while $\true$ denotes all one-letter words.

Notice that we interpret these expressions (with or without abbreviations)
over the same kind of finite traces used for \LTLf. Namely,
we say that a \RE expression is satisfied by a finite trace
$\pi$ if $\pi\in\L(\varrho)$; we say that $\varrho$ is true at
position $i$ if the suffix of $\pi$ beginning at $i$ belongs to
$\L(\varrho)$.
We say that $\varrho$ is satisfied between
positions $i$ and $j$ of $\pi$ if the segment from $i$
up to, but not including, $j$ belongs to $\L(\varrho)$.
For $i<j$, this segment is $\pi[i,j-1]$;
for $i=j$, it is $\epsilon$.
Here positions are word boundaries, so
$1\leq i\leq j\leq\length(\pi)+1$.
This convention will also be used for the relational
semantics of \LDLf path expressions.
Here are some interesting properties that can be expressed using \RE as a temporal property specification mechanism.

\begin{itemize}
\item ``Always'': $\varphi^*$, which is equivalent to $\Box\phi$,
  and  means that always, \emph{until the end of the trace},
  $\varphi$ holds.

\item ``Eventually'': $\true^*;\varphi;\true^*$, which is equivalent to the
  \LTLf formula $\Diamond\varphi$, and means that eventually \emph{before
    the end of the trace} $\varphi$ holds.

\item ``Response'':
$(\true^*;\varphi)^*;(\neg\psi)^*$,
which is equivalent to the \LTLf formula
$\Box(\psi\rightarrow\Diamond\varphi)$,
and means that whenever $\psi$ holds,
$\varphi$ holds at the same or a later instant.

\item ``Ordered occurrence'': $\true^*;\varphi_1; \true^*;\varphi_2;\true^*$
  that says $\varphi_1$ and $\varphi_2$ will happen in order.

\item ``Alternating sequence'': $(\psi;\varphi)^*$ that means that $\psi$
  and $\varphi$, not necessarily disjoint, alternate for the whole
  sequence starting with $\psi$ and ending with
  $\varphi$.  %

\item ``Pair sequence'': $(\true;\true)^*$ that means that the
  sequence is of even
  length. %

\item ``Eventually on an even path $\varphi$'':
  $(\true;\true)^*;\varphi;\true^*$, i.e., we can constrain the path
  fulfilling the eventuality to satisfy some structural (regular)
  properties, in particular in this case that of
  $(\true;\true)^*$.
\end{itemize}
The latter three examples express properties that cannot
be captured in \LTLf, provided that the propositional
formulas involved are satisfiable. In particular,
$(\true;\true)^*$ expresses the parity of the trace
length, which is not definable in \FOL over finite
linear orders~\cite{McPa71}.
More generally, \LTLf cannot express arbitrary regular
structural properties of paths, as noted in \cite{Wolper83}.

Next, we consider \emph{monadic second-order logic} \MSO over bounded
ordered sequences; see e.g., Chapter~2 of \cite{Khoussainov:2001ty}.
This is a strict extension of the \FOL language introduced above, where we
add the possibility of writing formulas of the form $\forall X.\varphi$
and $\exists X.\varphi$ where $X$ is a monadic (i.e., unary) predicate
variable and $\varphi$ may include atoms whose predicate is such variable.
Binary predicates and constants remain exactly those introduced above
for \FOL.  The following classical result clarifies the relationship
between \RE and \MSO; see e.g., \cite{Thomas:1997wv}, or Chapter~2 of
\cite{Khoussainov:2001ty}.
\begin{theorem}[\cite{Buchi60,Elgot61,Tra62}]\label{thm:re-mso}
\RE has the same expressive power as \MSO.
\end{theorem}

Notice that \MSO is strictly more expressive than \FOL on finite
ordered sequences.

\begin{theorem}[\cite{McPa71}]\label{FOL-MSO}
The expressive power of \FOL over finite ordered sequences is strictly
less than that of \MSO.
\end{theorem}
Recalling Theorem~\ref{thm:ltl-fol}, this immediately implies that:
\begin{theorem}\label{thm:re-ltl}
\RE is strictly more expressive than \LTLf.
\end{theorem}

In fact, this theorem can be refined by isolating which sort of \RE expressions correspond to \LTLf.
These are the so-called \emph{star-free regular expressions},
which characterize the counter-free regular languages
\cite{McPa71}.
Star-free regular expressions are defined by the grammar:
\[\varrho ::= \phi \mid  \varrho_1+\varrho_2 \mid \varrho_1; \varrho_2 \mid\overline \varrho\]
where $\overline \varrho$ stands for the complement of $\varrho$, i.e.,
$\L(\overline \varrho)=(2^\Prop)^*/\L(\varrho)$.  Star-free regular
expressions are strictly less expressive than \RE since they do not
allow for unrestrictedly expressing properties involving the Kleene star
$*$, which appears implicitly only to generate the universal language
used in complementation.
Note, however, that several \RE expressions involving $*$ can be rewritten by
using complementation instead, including, it turns out, all the ones that
correspond to \LTLf properties.
Here are some examples of \RE expressions, which are indeed star-free.
\begin{itemize}
\item
$(2^\Prop)^*=\true^*$ is in fact star-free,
as it can be expressed as $\overline\false$
\item
$\true^*;\phi;\true^*$ is  star-free, as $\true^*$  is  star-free.
\item
$\phi^*$ for a propositional $\phi$ is also star-free, as it is equivalent
to $\overline{\true^*;\lnot\phi;\true^*}$.

\end{itemize}

A classical result on star-free regular expressions is that:

\begin{theorem}[\cite{McPa71}]
Star-free \RE have the same expressive power as \FOL.
\end{theorem}

Hence, by Theorem~\ref{thm:ltl-fol}, we get the following result, see
\cite{GabbayPSS80,Pnueli:1985ug,Wilke:1999tf,DiGa08}.
\begin{theorem}[\cite{GabbayPSS80}]
\LTLf has the same expressive power as star-free \RE.
\end{theorem}

\section{Linear-time Dynamic Logic (\LDLf)}

As we have seen above, \LTLf is strictly less
expressive than \RE. On the other hand, \RE is often considered too low-level as a formalism for expressing temporal specifications. For
example, \RE expressions lack direct constructs for negation and conjunction (to see these limiting factors, one can try to encode in \RE
the STRIPS domain or the successor state axioms coded in \LTLf in
Section~\ref{sec:ltlf}). So it is natural to look for
a formalism that merges the declarativeness and convenience of \LTLf
with the expressive power of \RE. This need is also motivated by practical considerations. Indeed, industrial linear time
specification languages, such as Intel \textit{ForSpec}
\cite{ForSpec02} and the standard \textit{PSL} (Property Specification
Language) \cite{Eisner:2006tu}, enhance \LTL (on infinite strings)
with forms of specifications based on regular expressions.

It may be tempting to simply add
directly complementation and intersection to \RE, but it is known
that such extensions result in very high complexity; in particular,
the nonemptiness problem (corresponding to satisfiability in our setting) for star-free regular expressions extended with intersection and complement is
\emph{nonelementary}, which means that the complexity cannot be
bounded by any fixed-height stack of exponentials \cite{StMe02}.
Here we take a different approach and introduce a temporal logic that merges
\LTLf with \RE in a very natural way. The logic is called \LDLf,
\emph{Linear Dynamic Logic on Finite Traces}, and adopts the
syntax of the well-known logic of programs \PDL, \emph{Propositional Dynamic
Logic}, \cite{FiLa79,Hare84,HaKT00}, with semantics defined over finite traces.  This logic is an adaptation of \LDL, introduced in
\cite{Var11}, which, like \LTL, is interpreted over infinite traces.

Formally, \LDLf formulas are built as follows:
\[
\begin{array}{lcl}
\varphi &::=& \mathsf{tt} \mid \mathsf{ff} \mid \varphi_1\land\varphi_2
\mid \varphi_1\lor\varphi_2 \mid \DIAM{\rho}\varphi
\mid \BOX{\rho}\varphi,\\
\rho &::=& \phi \mid \varphi? \mid \rho_1+\rho_2
\mid \rho_1;\rho_2 \mid \rho^*,
\end{array}
\]
where $\phi$ denotes a propositional formula over the atomic
propositions in $\Prop$; $\rho$ denotes path expressions, which are
\RE expressions over propositional formulas $\phi$, with the addition
of the test construct $\varphi?$ typical of \PDL; and $\varphi$
stands for \LDLf formulas built by applying Boolean connectives and
the modal connectives $\DIAM{\rho}\varphi$ and $\BOX{\rho}\varphi$.
Tests are used to insert into the execution path checks for
satisfaction of additional \LDLf formulas. We use the usual Boolean abbreviations when needed.
As usual, the box modality is dual to the diamond modality,
i.e., $\BOX{\rho}\varphi \equiv
\lnot\DIAM{\rho}\lnot\varphi$.
Intuitively, $\DIAM{\rho}\varphi$ states that, from the current instant,
there exists an execution satisfying the \RE expression $\rho$
such that its last instant satisfies $\varphi$. Similarly
$\BOX{\rho}\varphi$ states that, from the current instant, all
executions satisfying the \RE expression $\rho$ are such that
their last instant satisfies $\varphi$.
Notice that propositional formulas occur in \LDLf only as atomic path expressions, and not as formulas themselves. For example, an atomic proposition $A$ can be expressed as $\DIAM{A}\mathsf{tt}$. However, $\lnot\DIAM{A}\mathsf{tt}$ (equivalently, $\BOX{\lnot A}\mathsf{ff}$) and $\DIAM{\lnot A}\mathsf{tt}$, while equivalent on nonempty suffixes, differ on the empty suffix: the former is true, and the latter is false. To avoid this ambiguity, we do not use propositional formulas as abbreviations for \LDLf formulas.
We also introduce the abbreviation
\[\mathit{end}=\BOX{\true}\mathsf{ff},\]
which holds precisely when the remaining suffix
of the trace is empty.

\paragraph{\LDLf semantics}
As with \LTLf, the logic \LDLf is interpreted over finite traces. To define its semantics, we proceed by simultaneous induction on formulas and path expressions.
Let $\pi=\pi_1\cdots\pi_n$ be a finite trace over
$2^\Prop$, possibly empty.
We consider proper positions $1\leq i\leq n$ within
the trace, but also, for convenience, positions $i>n$,
all of which represent the empty suffix of the trace,
which has already ended at position $n$.
Accordingly, we extend the suffix notation by setting
$\pi[i]=\epsilon$ for every $i>n$.
An \LDLf formula $\varphi$ is satisfied by $\pi$
at position $i$, written $\pi,i\models\varphi$,
according to the following clauses:
\[
\begin{array}{rcl}
\pi,i\models\mathsf{tt}
&&\\[2pt]
\pi,i\not\models\mathsf{ff}
&&\\[2pt]
\pi,i\models\varphi_1\land\varphi_2
&\text{iff}&
\pi,i\models\varphi_1
\text{ and }\pi,i\models\varphi_2,\\[2pt]
\pi,i\models\varphi_1\lor\varphi_2
&\text{iff}&
\pi,i\models\varphi_1
\text{ or }\pi,i\models\varphi_2,\\[2pt]
\pi,i\models\DIAM{\rho}\varphi
&\text{iff}&
\exists j\geq i:
(i,j)\in R_\rho^\pi
\text{ and }\pi,j\models\varphi,\\[2pt]
\pi,i\models\BOX{\rho}\varphi
&\text{iff}&
\forall j\geq i:
(i,j)\in R_\rho^\pi
\text{ implies }\pi,j\models\varphi.
\end{array}
\]
The relation $R_\rho^\pi$, describing the possible
executions of a path expression $\rho$ over $\pi$,
is defined inductively as follows:
\[
\begin{aligned}
R_\phi^\pi
&=\{(i,i+1)\mid
    1\leq i\leq n,\ \pi_i\models\phi\},\\
R_{\varphi?}^\pi
&=\{(i,i)\mid
    i\geq 1,\ \pi,i\models\varphi\},\\
R_{\rho_1+\rho_2}^\pi
&=R_{\rho_1}^\pi\cup R_{\rho_2}^\pi,\\
R_{\rho_1;\rho_2}^\pi
&=R_{\rho_1}^\pi\circ R_{\rho_2}^\pi,\\
R_{\rho^*}^\pi
&=(R_\rho^\pi)^*,
\end{aligned}
\]
where $\circ$ denotes relational composition in
execution order and $^*$ denotes reflexive transitive
closure over the positive integers.

Note that for every $i>n$, the suffix of $\pi$ starting at $i$ is empty, and no transition corresponding to a propositional formula is possible. Thus,
\[
\pi,i\not\models\DIAM{\phi}\varphi,
\qquad
\pi,i\models\BOX{\phi}\varphi.
\]
Tests and Kleene star may still admit zero-length
executions. Since all positions beyond $n$ represent
the same empty suffix, the satisfaction of any \LDLf
formula at such positions is independent of the
particular choice of $i>n$.
We write $\pi\models\varphi$ if
$\pi,1\models\varphi$, and denote by $L(\varphi)$
the set of finite traces satisfying $\varphi$.

\paragraph{Examples of \LDLf specifications}

We illustrate \LDLf through some examples.

\begin{itemize}

\item
Every coffee request from person $p$ must eventually
be served:
\[
\BOX{\true^*}
\bigl(
  \BOX{\mathit{request}_p}\mathsf{ff}
  \lor
  \DIAM{\true^*}
    \DIAM{\mathit{coffee}_p}\mathsf{tt}
\bigr).
\]
This is the \LDLf counterpart of the \LTLf formula
$\Box(\mathit{request}_p\rightarrow
\Diamond\mathit{coffee}_p)$.

\item
Whenever the robot opens door $d$, it must close
it at the next instant:
\[
\BOX{\true^*}
\BOX{\mathit{openDoor}_d}
\DIAM{\true}
\DIAM{\mathit{closeDoor}_d}\mathsf{tt}.
\]
This corresponds to the \LTLf formula
$\Box(\mathit{openDoor}_d\rightarrow
\Next\mathit{closeDoor}_d)$.

\item
Before entering restricted area $a$, the robot
must obtain permission:
\[
\DIAM{(\lnot\mathit{inArea}_a)^*}
\DIAM{\mathit{getPerm}_a}\mathsf{tt}
\;\lor\;
\BOX{\true^*}
\BOX{\mathit{inArea}_a}\mathsf{ff}.
\]
This illustrates how \LDLf can express
familiar temporal constraints by combining
regular paths with modalities.

\item
The formula
\[
\DIAM{(\true;\true)^*}\mathit{end}
\]
requires the trace to have even length,
a property not expressible in \LTLf.

\item
The formula
\[
\DIAM{
(\mathit{inspect};\mathit{repair})^*;
\mathit{success}?
}\mathsf{tt}
\]
requires zero or more inspection--repair
pairs followed by a final check that $\mathit{success}$ holds at the resulting position, without consuming that position. It does not require the trace to end there.

\item
A stronger requirement is that the robot must
obtain a new permission each time it enters
the restricted area. This can be expressed as
\[
\begin{array}{l}
\DIAM{
  ((\lnot\mathit{inArea}_a)^*;
    \mathit{getPerm}_a;
    (\lnot\mathit{inArea}_a)^*;
    \mathit{inArea}_a;\\
    \qquad
    (\mathit{inArea}_a)^*)^*;
  (\lnot\mathit{inArea}_a)^*
}\mathit{end}.
\end{array}
\]
Unlike the previous permission constraint,
this formula imposes a regular structure on
successive entries into the restricted area.

\end{itemize}

A particularly interesting application of \LDLf
is the specification of procedural constraints
on executions, as arise in reasoning about actions and planning.
While declarative trajectory constraints \cite{BacchusK00} can be
expressed in \LTLf, procedural constraints~\cite{FritzM07,BaierFBM08}
typically cannot, but they can be expressed
in \LDLf.
For example, consider a propositional variant
of Golog~\cite{LRLLS97,DeGiacomoLL00}.
We assume that program arguments range over
finite sets, so that parameterized actions
and conditions can be instantiated into
finitely many propositional instances.
In particular, we write $\delta(c)$ for
the ground instance $\delta_c$ of a
parameterized program $\delta(x)$ obtained
by substituting $c$ for $x$.
We consider the following program constructs:

\[
\begin{array}{r@{\quad}l}
a & \text{atomic action}\\
\phi? & \text{test for a condition}\\
\delta_1;\delta_2 & \text{sequence}\\
\mathbf{if}\ \phi\ \mathbf{then}\ \delta_1\
  \mathbf{else}\ \delta_2 & \text{conditional}\\
\mathbf{while}\ \phi\ \mathbf{do}\ \delta
  & \text{while loop}\\
\delta_1\mid\delta_2 & \text{nondeterministic branch}\\
\pi x.\delta(x) & \text{nondeterministic choice of argument}\\
\delta^* & \text{nondeterministic iteration}
\end{array}
\]

Such programs can be translated into \LDLf
path expressions by the following function:
\[
\begin{array}{rcl}
gl(a) &=& \true;a?,\\[.5ex]
gl(\phi?) &=& \phi?,\\[.5ex]
gl(\delta_1;\delta_2)
  &=& gl(\delta_1);gl(\delta_2),\\[.5ex]
gl(\mathbf{if}\ \phi\ \mathbf{then}\ \delta_1\
  \mathbf{else}\ \delta_2)
  &=& \phi?;gl(\delta_1)
      +\lnot\phi?;gl(\delta_2),\\[.5ex]
gl(\mathbf{while}\ \phi\ \mathbf{do}\ \delta)
  &=& (\phi?;gl(\delta))^*;\lnot\phi?,\\[.5ex]
gl(\delta_1\mid\delta_2)
  &=& gl(\delta_1)+gl(\delta_2),\\[.5ex]
gl(\pi x.\delta(x))
  &=& \sum_x gl(\delta(x)),\\[.5ex]
gl(\delta^*)
  &=& gl(\delta)^*.
\end{array}
\]
Here $\phi$ is a propositional formula.
When used in a test, $\phi?$ abbreviates
$(\DIAM{\phi}\mathsf{tt})?$.
The nondeterministic choice of argument is
understood over a finite set of ground instances.
Notice that an atomic action $a$ is translated
into a test of the action proposition $a$
at the next position, meaning that $a$ has
just been performed.

We can then express procedural constraints
directly through \LDLf modalities. For example,
\[
\DIAM{gl(\delta)}\mathsf{tt}
\]
states that an execution of $\delta$ is possible,
while
\[
\DIAM{gl(\delta)}\varphi
\]
states that some execution of $\delta$ reaches
a position satisfying $\varphi$. Dually,
\[
\BOX{gl(\delta)}\varphi
\]
requires $\varphi$ to hold after every possible
execution of $\delta$.
These examples illustrate how \LDLf combines
the declarative nature of temporal logic with
the procedural constructs of high-level agent
programming languages.

\paragraph{\LTLf to \LDLf}
It is easy to encode \LTLf into \LDLf.
We do so by
introducing a translation function $\tr$ defined
by induction on the structure of the input \LTLf
formula as follows (for convenience, we assume
the \LTLf formula to be in NNF).

\[
\begin{array}{rcl}
\tr(\phi)
  &=& \DIAM{\phi}\mathsf{tt}
       \qquad(\phi\text{ propositional}),\\[3pt]
\tr(\varphi_1\land\varphi_2)
  &=& \tr(\varphi_1)\land\tr(\varphi_2),\\[3pt]
\tr(\varphi_1\lor\varphi_2)
  &=& \tr(\varphi_1)\lor\tr(\varphi_2),\\[3pt]
\tr(\Next\varphi)
  &=& \DIAM{\true}
       (\tr(\varphi)\land\lnot\mathit{end}),\\[3pt]
\tr(\Wnext\varphi)
  &=& \BOX{\true}
       (\tr(\varphi)\lor\mathit{end}),\\[3pt]
\tr(\Diamond\varphi)
  &=& \DIAM{\true^*}
       (\tr(\varphi)\land\lnot\mathit{end}),\\[3pt]
\tr(\Box\varphi)
  &=& \BOX{\true^*}
       (\tr(\varphi)\lor\mathit{end}),\\[3pt]
\tr(\varphi_1\U\varphi_2)
  &=& \DIAM{(\tr(\varphi_1)?;\true)^*}
       (\tr(\varphi_2)\land\lnot\mathit{end}),\\[3pt]
\tr(\varphi_1\R \varphi_2)
  &=& \BOX{((\lnot\tr(\varphi_1))?;
                 \true)^*}
       (\tr(\varphi_2)\lor\mathit{end}).
\end{array}
\]
By induction on the structure of the input formula,
and by exploiting the semantics of \LTLf and \LDLf,
we obtain the following result.

\begin{theorem}[Embedding of \LTLf into \LDLf]
\label{thm:ltlf-ldlf}
Let $\varphi$ be an \LTLf formula in NNF,
$\pi=\pi_1\cdots\pi_n$ a (nonempty) finite trace,
and $1\leq i\leq n$. Then
\[
\pi,i\models\varphi
\quad\text{iff}\quad
\pi,i\models\tr(\varphi).
\]
\end{theorem}
\begin{proof}
We proceed by structural induction on $\varphi$.
If $\varphi=\phi$, with $\phi$ propositional, then
$\tr(\phi)=\DIAM{\phi}\mathsf{tt}$.
By the semantics of \LDLf, this formula holds at
position $i$ precisely when $i\leq n$ and
$\pi_i\models\phi$, which is exactly the semantics
of $\phi$ in \LTLf.
The cases of conjunction and disjunction follow
immediately from the induction hypotheses.

Consider $\varphi=\Next\psi$.
By the semantics of \LTLf,
$\Next\psi$ holds at $i$ iff $i+1\leq n$
and $\psi$ holds at $i+1$.
By the induction hypothesis, the latter is
equivalent to $\tr(\psi)$ holding at $i+1$.
Since $\lnot\mathit{end}$ holds precisely at
 positions within the finite trace, this is equivalent to
$
\DIAM{\true}
(\tr(\psi)\land\lnot\mathit{end}),
$
which is $\tr(\Next\psi)$.
For $\varphi=\Wnext\psi$, the \LTLf semantics
requires $\psi$ at $i+1$ if such a proper
position exists, and is otherwise true.
By the induction hypothesis, this is equivalent
to
$
\BOX{\true}
(\tr(\psi)\lor\mathit{end}),
$
which is $\tr(\Wnext\psi)$.

Consider $\varphi=\Diamond\psi$.
By the semantics of \LTLf, this holds at $i$
iff there exists a proper position $j$,
with $i\leq j\leq n$, such that
$\pi,j\models\psi$.
By the induction hypothesis, this is equivalent
to $\tr(\psi)$ holding at some such position.
Since $\true^*$ reaches exactly the
positions $j$ with $i\leq j\leq n+1$
when $i\leq n$, and $\lnot\mathit{end}$
excludes the empty suffix, this is precisely
$
\DIAM{\true^*}
(\tr(\psi)\land\lnot\mathit{end}),
$
which is $\tr(\Diamond\psi)$.

For $\varphi=\Box\psi$, the \LTLf semantics
requires $\psi$ at every proper position
$j$ with $i\leq j\leq n$.
By the induction hypothesis, this is equivalent
to $\tr(\psi)$ at every such position.
The formula
$
\BOX{\true^*}
(\tr(\psi)\lor\mathit{end})
$
expresses exactly this condition, since
$\mathit{end}$ holds at the empty suffix.
Hence the translation is correct.

Consider $\varphi=\varphi_1\U\varphi_2$.
By the semantics of \LTLf, this holds at $i$
iff there exists $j$ with $i\leq j\leq n$
such that $\varphi_2$ holds at $j$ and
$\varphi_1$ holds at every position
$k$ with $i\leq k<j$.
By the induction hypotheses, these conditions
are equivalent to $\tr(\varphi_2)$ holding
at $j$ and $\tr(\varphi_1)$ holding at
every such $k$.
The path expression
$
(\tr(\varphi_1)?;\true)^*
$
reaches exactly the positions $j\geq i$
for which the latter condition holds.
The conjunct $\lnot\mathit{end}$ restricts
the endpoint to proper positions.
Consequently, the condition is equivalent to
$
\DIAM{(\tr(\varphi_1)?;\true)^*}
(\tr(\varphi_2)\land\lnot\mathit{end}),
$
which is $\tr(\varphi_1\U\varphi_2)$.

Finally, consider
$\varphi=\varphi_1\R\varphi_2$.
By the duality between release and until,
$
\varphi_1\R\varphi_2
\equiv
\lnot(\lnot\varphi_1\U\lnot\varphi_2).
$
Applying the induction hypotheses and the
semantics of \LDLf, the release condition
is equivalent to requiring
$\tr(\varphi_2)$ at every proper position
reachable through
$
((\lnot\tr(\varphi_1))?;\true)^*.
$
At the empty suffix this requirement is
automatically satisfied by $\mathit{end}$.
Thus it is expressed by
$
\BOX{((\lnot\tr(\varphi_1))?;
             \true)^*}
(\tr(\varphi_2)\lor\mathit{end}),
$
which is $\tr(\varphi_1\R\varphi_2)$.
This completes the induction.
\end{proof}

\paragraph{\RE to \LDLf}
We can translate \RE into \LDLf by defining
a translation function $\tr_\RE$ as follows:
\[
\tr_\RE(\varrho)=\DIAM{\varrho}\mathit{end}.
\]

\begin{theorem}\label{thm:re2ldl}
\RE can be translated into \LDLf in linear time.
\end{theorem}
\begin{proof}
Let $\pi=\pi_1\cdots \pi_n$ be a finite trace,
possibly empty. A regular expression $\varrho$
matches the complete word $\pi$ if and only if
$(1,n+1)\in R_\varrho^\pi$.
Since $\mathit{end}$ holds precisely at positions
beyond the end of the trace, this is equivalent to
\[
\pi,1\models\DIAM{\varrho}\mathit{end}.
\]
The construction is linear in $|\varrho|$.
\end{proof}

Conversely, we can translate \LDLf into \RE by exploiting
the automata-theoretic characterization of \LDLf
developed in the next section. In particular, every \LDLf formula can be translated into an
equivalent \AFA of linear
size. As discussed above, an \AFA can be transformed
into an equivalent \NFA of at most exponential size. The NFA can then
be translated into an equivalent regular expression
using standard constructions \cite{Kleene1956,GruberH15},
yielding a doubly exponential upper bound.

\begin{theorem}\label{thm:ldl2re}
Every \LDLf formula can be translated into an
equivalent \RE of at most doubly exponential size.
\end{theorem}

Theorems~\ref{thm:re2ldl}, \ref{thm:ldl2re},
and~\ref{thm:re-mso} allow us to characterize
the expressive power of \LDLf.

\begin{theorem}\label{thm:ldl-mso}
\LDLf has the same expressive power as \MSO.
\end{theorem}

\section{\LDLf to Automata}
\label{sec:ldlf-automata}

We now turn to automata-theoretic reasoning in \LDLf. As in \LTLf, we do so by translating \LDLf formulas into \AFA. We use the definitions and results on \AFA
introduced in Section~\ref{sec:ltlf-afa}.
We show that every \LDLf formula $\varphi$ can be translated into an equivalent \AFA $\A_\varphi$ whose number of states is linear in the size of $\varphi$.

\subsection{From \LDLf to Alternating Finite Automata}
\label{sec:ldlf-afa}

The construction
extends the one for \LTLf presented in
Section~\ref{sec:ltlf-afa}, taking into account
the regular path expressions and tests of \LDLf.
The key idea is again to use ``subformulas'' as
states of the automaton and generate suitable
transitions that mimic their semantics.
As in \LTLf, however, we need to generalize
the notion of subformula, since the decomposition
of regular path expressions introduces formulas
that are not necessarily syntactic subformulas
of the original formula.

\paragraph{Syntactic closure}
As for \LTLf, the construction of the \AFA relies on unfolding equivalences that allow us to decompose \LDLf modalities according to the structure of their path expressions, as in \PDL~\cite{FiLa79}. In particular, we have:
\[
\begin{array}{rcl}
\DIAM{\rho_1+\rho_2}\varphi&\equiv&\DIAM{\rho_1}\varphi\lor\DIAM{\rho_2}\varphi,\\
\BOX{\rho_1+\rho_2}\varphi&\equiv&\BOX{\rho_1}\varphi\land\BOX{\rho_2}\varphi,\\[2pt]
\DIAM{\rho_1;\rho_2}\varphi&\equiv&\DIAM{\rho_1}\DIAM{\rho_2}\varphi,\\
\BOX{\rho_1;\rho_2}\varphi&\equiv&\BOX{\rho_1}\BOX{\rho_2}\varphi,\\[2pt]
\DIAM{\psi?}\varphi&\equiv&\psi\land\varphi,\\
\BOX{\psi?}\varphi&\equiv&\lnot\psi\lor\varphi,\\[2pt]
\DIAM{\rho^*}\varphi&\equiv&\varphi\lor\DIAM{\rho}\DIAM{\rho^*}\varphi,\\
\BOX{\rho^*}\varphi&\equiv&\varphi\land\BOX{\rho}\BOX{\rho^*}\varphi.
\end{array}
\]
These equivalences follow directly from the relational semantics of path expressions. Notice that the unfolding of sequencing and Kleene star introduces formulas that need not be syntactic subformulas of the original formula. This motivates the use of the syntactic closure.

As for \LTLf, every \LDLf formula $\varphi$ can be transformed in linear time into an equivalent formula $\nnf(\varphi)$ in NNF, by using the Boolean dualities together with $\lnot\DIAM{\rho}\psi\equiv\BOX{\rho}\lnot\psi$ and $\lnot\BOX{\rho}\psi\equiv\DIAM{\rho}\lnot\psi$. If $\rho$ contains tests $\chi?$, the formulas $\chi$ are transformed into NNF as well.
Let $\varphi$ be an \LDLf formula in NNF. We denote by $\CL_\varphi$ its \emph{syntactic closure}, defined as the smallest set of formulas satisfying the following conditions:
\[
\begin{array}{rcl}
\varphi&\in&\CL_\varphi;\\
(\psi_1\land\psi_2)\in\CL_\varphi&\Rightarrow&\psi_1,\psi_2\in\CL_\varphi;\\
(\psi_1\lor\psi_2)\in\CL_\varphi&\Rightarrow&\psi_1,\psi_2\in\CL_\varphi;\\
\DIAM{\rho}\psi\in\CL_\varphi&\Rightarrow&\psi\in\CL_\varphi;\\
\BOX{\rho}\psi\in\CL_\varphi&\Rightarrow&\psi\in\CL_\varphi;\\
\DIAM{\chi?}\psi\in\CL_\varphi&\Rightarrow&\chi\in\CL_\varphi;\\
\BOX{\chi?}\psi\in\CL_\varphi&\Rightarrow&\operatorname{nnf}(\lnot\chi)\in\CL_\varphi;\\
\DIAM{\rho_1+\rho_2}\psi\in\CL_\varphi&\Rightarrow&\DIAM{\rho_1}\psi,\DIAM{\rho_2}\psi\in\CL_\varphi;\\
\BOX{\rho_1+\rho_2}\psi\in\CL_\varphi&\Rightarrow&\BOX{\rho_1}\psi,\BOX{\rho_2}\psi\in\CL_\varphi;\\
\DIAM{\rho_1;\rho_2}\psi\in\CL_\varphi&\Rightarrow&\DIAM{\rho_1}\DIAM{\rho_2}\psi\in\CL_\varphi;\\
\BOX{\rho_1;\rho_2}\psi\in\CL_\varphi&\Rightarrow&\BOX{\rho_1}\BOX{\rho_2}\psi\in\CL_\varphi;\\
\DIAM{\rho^*}\psi\in\CL_\varphi&\Rightarrow&\DIAM{\rho}\DIAM{\rho^*}\psi\in\CL_\varphi;\\
\BOX{\rho^*}\psi\in\CL_\varphi&\Rightarrow&\BOX{\rho}\BOX{\rho^*}\psi\in\CL_\varphi.
\end{array}
\]
The cardinality of $\CL_\varphi$ is linear in the size of $\varphi$: each formula and path-expression occurrence gives rise to only a constant number of distinct components in the syntactic closure.

\paragraph{Auxiliary expressions} A path expression $\rho$ may have \emph{zero-length executions}, that is, executions that do not advance in the trace, so that $(i,i)\in R_\rho^\pi$ for some position $i$. This is the case, for instance, for tests and for Kleene star. With such executions, unfolding $\DIAM{\rho^*}\psi$ into $\psi\lor\DIAM{\rho}\DIAM{\rho^*}\psi$ requires evaluating $\DIAM{\rho^*}\psi$ again at the same position, and similarly for $\BOX{\rho^*}\psi$. To avoid this, the transition function unfolds $\DIAM{\rho^*}\psi$ into $\psi\lor\DIAM{\rho}\mathsf{ff}_{\DIAM{\rho^*}\psi}$ and $\BOX{\rho^*}\psi$ into $\psi\land\BOX{\rho}\mathsf{tt}_{\BOX{\rho^*}\psi}$, where $\mathsf{ff}_\eta$ and $\mathsf{tt}_\eta$ are \emph{auxiliary expressions} that are, respectively, false and true at the current position.

Since Kleene stars may be nested, so may auxiliary expressions. Hence, the subscript $\eta$ ranges over \emph{extended expressions}, defined as follows:
\[
\eta ::= \mathsf{tt} \mid \mathsf{ff} \mid \eta_1\land\eta_2 \mid \eta_1\lor\eta_2 \mid \DIAM{\rho}\eta \mid \BOX{\rho}\eta \mid \mathsf{ff}_\eta \mid \mathsf{tt}_\eta,
\]
where $\rho$ is an \LDLf path expression. Notice that auxiliary expressions may follow a path expression, as in the unfoldings above, but do not occur in its tests.

When the execution advances to the next position, $\mathsf{ff}_\eta$ and $\mathsf{tt}_\eta$ are both replaced by $\eta$, recursively. This is done by the \emph{expansion function} $e$, which maps extended expressions to \LDLf formulas and is defined inductively as follows:
\[
\begin{array}{rcl@{\qquad}rcl}
e(\mathsf{tt})&=&\mathsf{tt},&e(\mathsf{ff})&=&\mathsf{ff},\\
e(\eta_1\land\eta_2)&=&e(\eta_1)\land e(\eta_2),&e(\eta_1\lor\eta_2)&=&e(\eta_1)\lor e(\eta_2),\\
e(\DIAM{\rho}\eta)&=&\DIAM{\rho}e(\eta),&e(\BOX{\rho}\eta)&=&\BOX{\rho}e(\eta),\\
e(\mathsf{ff}_\eta)&=&e(\eta),&e(\mathsf{tt}_\eta)&=&e(\eta).
\end{array}
\]
For example, $e(\DIAM{\rho}\mathsf{ff}_{\DIAM{\rho^*}\psi})=\DIAM{\rho}\DIAM{\rho^*}\psi$. Clearly, $e(\eta)=\eta$ if $\eta$ contains no auxiliary expressions.

The auxiliary expressions are used only during
the computation of the transition function.
They are not states of the automaton, whose
state set remains the syntactic closure
$\CL_\varphi$.

\paragraph{\AFA construction}
Let $\varphi$ be an \LDLf formula in NNF.
We construct the \AFA
\[
\A_\varphi=(2^\Prop,Q,\varphi,\delta,F),
\]
where $Q=\CL_\varphi$ is the syntactic closure
of $\varphi$, the formula $\varphi$ itself is the initial state,
and
\[
F=\{q\in Q\mid\delta(q,\epsilon)=\top\}.
\]

The transition function
$\delta:Q\times 2^\Prop\to B^+(Q)$
is defined by the following recursive equations,
where $a\in 2^\Prop$ and $\eta$ may contain
auxiliary expressions:
\[
\begin{aligned}
\delta(\mathsf{tt},a)&=\top,\\
\delta(\mathsf{ff},a)&=\bot,\\
\delta(\eta_1\land\eta_2,a)
  &=\delta(\eta_1,a)\land\delta(\eta_2,a),\\
\delta(\eta_1\lor\eta_2,a)
  &=\delta(\eta_1,a)\lor\delta(\eta_2,a),\\[3pt]
\delta(\DIAM{\phi}\eta,a)
  &=
  \begin{cases}
  e(\eta) & \text{if }a\models\phi,\\
  \bot & \text{otherwise},
  \end{cases}\\
\delta(\BOX{\phi}\eta,a)
  &=
  \begin{cases}
  e(\eta) & \text{if }a\models\phi,\\
  \top & \text{otherwise},
  \end{cases}\\[3pt]
\delta(\DIAM{\psi?}\eta,a)
  &=\delta(\psi,a)\land\delta(\eta,a),\\
\delta(\BOX{\psi?}\eta,a)
  &=\delta(\nnf(\lnot\psi),a)
    \lor\delta(\eta,a),\\[3pt]
\delta(\DIAM{\rho_1+\rho_2}\eta,a)
  &=\delta(\DIAM{\rho_1}\eta,a)
    \lor\delta(\DIAM{\rho_2}\eta,a),\\
\delta(\BOX{\rho_1+\rho_2}\eta,a)
  &=\delta(\BOX{\rho_1}\eta,a)
    \land\delta(\BOX{\rho_2}\eta,a),\\[3pt]
\delta(\DIAM{\rho_1;\rho_2}\eta,a)
  &=\delta(\DIAM{\rho_1}\DIAM{\rho_2}\eta,a),\\
\delta(\BOX{\rho_1;\rho_2}\eta,a)
  &=\delta(\BOX{\rho_1}\BOX{\rho_2}\eta,a),\\[3pt]
\delta(\DIAM{\rho^*}\eta,a)
  &=\delta(\eta,a)
    \lor\delta(
      \DIAM{\rho}
      \mathsf{ff}_{\DIAM{\rho^*}\eta},a),\\
\delta(\BOX{\rho^*}\eta,a)
  &=\delta(\eta,a)
    \land\delta(
      \BOX{\rho}
      \mathsf{tt}_{\BOX{\rho^*}\eta},a),\\[3pt]
\delta(\mathsf{ff}_\eta,a)&=\bot,\\
\delta(\mathsf{tt}_\eta,a)&=\top.
\end{aligned}
\]
The same recursive equations define
$\delta(\eta,\epsilon)$, except for atomic
path expressions, for which
\[
\delta(\DIAM{\phi}\eta,\epsilon)=\bot,
\qquad
\delta(\BOX{\phi}\eta,\epsilon)=\top.
\]
In particular, $\delta(q,\epsilon)$ evaluates
to a Boolean value, determining whether
$q$ is an accepting state.
Notice that the recursive computation may involve
auxiliary expressions, but the resulting transition
formulas contain only states in $\CL_\varphi$.

The recursive definition of $\delta$ is essentially based on the unfolding equivalences above. For Kleene star, however, a path expression may admit zero-length executions, so directly unfolding the starred modality could lead to recursive evaluation at the same position. The auxiliary expressions $\mathsf{ff}_\eta$ and $\mathsf{tt}_\eta$ handle this case, allowing the continuation to resume only after advancing in the trace.

The construction differs from the \AFA construction for \LTLf in several respects. First, while the \AFA for \LTLf has no accepting states and uses the special proposition $\Last$ to identify the end of the trace, the \AFA for \LDLf has accepting states determined by the evaluation of $\delta(q,\epsilon)$. This allows us to handle the empty trace directly, without introducing an additional proposition. Second, unlike the temporal operators of \LTLf, \LDLf modalities may involve path expressions that admit zero-length executions, due to tests and Kleene star. Such executions can be evaluated at the current position without advancing in the trace. In particular, they may also occur when the remaining suffix is empty. Finally, the auxiliary expressions $\mathsf{ff}_\eta$ and $\mathsf{tt}_\eta$ ensure that the recursive unfolding of Kleene star does not repeatedly evaluate the same formula at the current position without advancing in the trace. They distinguish zero-length executions from those that advance to a subsequent position, while the expansion function $e$ restores the underlying \LDLf formulas when advancing.
As in the \LTLf construction, we represent the
transition function symbolically, sharing common
subexpressions rather than expanding them repeatedly.

\begin{theorem}[Complexity of transition computation]
\label{thm:ldlf-transition-complexity}
Let $\varphi$ be an \LDLf formula and let
$Q=\CL_\varphi$ be its syntactic closure.
For every $q\in Q$ and $a\in2^\Prop$, the
computation of $\delta(q,a)$ terminates and
produces a positive Boolean formula over $Q$.
Moreover, the number of distinct recursive calls
to $\delta$ is $O(|q|)$. Consequently,
$\delta(q,a)$ admits a symbolic representation
of size $O(|q|)$ by sharing common subexpressions.
\end{theorem}
\begin{proof}
Termination follows from a well-founded measure
on the expressions occurring during the recursive
computation of $\delta$. In particular, the auxiliary
expressions $\mathsf{ff}_\eta$ and
$\mathsf{tt}_\eta$ prevent the unfolding of Kleene
star from returning to the same formula without
advancing in the trace.
The recursive computation follows the syntactic
decomposition of formulas and path expressions,
including the additional components introduced
by the syntactic closure. Each distinct recursive call can be associated with a bounded number of such components. Hence, the number of distinct recursive
calls is linear in $|q|$. By computing each distinct call only once and
sharing its result, we obtain a symbolic
representation of size $O(|q|)$.
The full proof is given in~\ref{app:ldlf-afw}.
\end{proof}
The resulting \AFA recognizes exactly the finite
traces satisfying the original \LDLf formula.

\begin{theorem}[Correctness of the alternating automaton]
\label{thm:ldlf-afa-correctness}
Let $\varphi$ be an \LDLf formula in NNF, and let $\A_\varphi$ be the \AFA constructed above. Then, for every  finite trace $\pi$,
\[
\pi\models\varphi
\quad\text{iff}\quad
\pi\in L(\A_\varphi).
\]
\end{theorem}
\begin{proof}
The proof proceeds by induction on the length of
the remaining trace, with a subsidiary induction
on the recursive computation of $\delta$.
The transition rules for Boolean connectives,
tests, choice, and sequencing follow directly
from the corresponding semantic clauses.
The key case is Kleene star. Every execution of
$\rho^*$ either leaves the current position
unchanged or advances to a subsequent position.
The auxiliary expressions $\mathsf{ff}_\eta$
and $\mathsf{tt}_\eta$ ensure that the recursive
continuation is considered only in the latter
case, avoiding recursive unfolding without
progress. Once the execution advances, the
expansion function $e$ restores the underlying
\LDLf formula, whose correctness follows from
the induction hypothesis on the remaining trace.
Finally, acceptance of the empty trace is
determined by $\delta(q,\epsilon)$, which agrees
with the semantics at the empty suffix.
The full proof is given in~\ref{app:ldlf-afw}.
\end{proof}

An alternative automata-theoretic approach to \LDLf was developed by Smith and Vardi~\cite{SmithVardi2025}, who introduced Automata Linear Dynamic Logic on Finite Traces (\ALDLf), in which regular-expression path specifications are replaced by finite automata, also allowing backward transitions. Their construction translates formulas into two-way alternating automata and can be applied to \LDLf by first translating regular expressions into finite automata. In contrast, our construction works directly on \LDLf formulas, using auxiliary expressions to handle zero-length executions and ensure termination of the recursive transition computation.

\medskip
We observe that the transition function $\delta$ can be viewed as computing symbolic Boolean derivatives of \LDLf formulas, generalizing the derivatives of regular expressions introduced by Brzozowski \cite{Brzozowski1964} and the partial derivatives
studied by Antimirov \cite{Antimirov1996}.
While Brzozowski derivatives produce a single
residual regular expression and Antimirov partial
derivatives produce a set of residual regular
expressions, our construction produces a positive
Boolean combination of states in the syntactic
closure, exploiting alternation to represent both
disjunction and conjunction.

To make this precise, let $L(q)$ denote the language
of finite traces satisfying an \LDLf formula $q$,
and extend $L$ to positive Boolean formulas over
$Q$ by interpreting $\top$ as $(2^\Prop)^*$,
$\bot$ as $\emptyset$, conjunction as intersection,
and disjunction as union.
By the correctness of the \AFA construction,
for every $q\in Q$ and $a\in2^\Prop$, we have
\[
a^{-1}L(q)=\llbracket\delta(q,a)\rrbracket_L,
\]
where
\[
a^{-1}L(q)=\{w\in (2^\Prop)^*\mid aw\in L(q)\}.
\]

An important difference from ordinary regular expressions
is that \LDLf path expressions may contain tests of
arbitrary \LDLf formulas. While an ordinary regular
expression either accepts or does not accept the empty
word, the existence of zero-length executions of an
\LDLf path expression may depend on the trace and
the current position. Specifically, a path expression
$\rho$ admits a zero-length execution at position $i$
precisely when $(i,i)\in R_\rho^\pi$.
For example, a test $\psi?$ admits such an execution
if and only if $\pi,i\models\psi$.

This distinction is particularly relevant for Kleene
star. The auxiliary expressions $\mathsf{ff}_\eta$
and $\mathsf{tt}_\eta$ ensure that the recursive
continuation is considered only after the execution
advances to a subsequent position in the trace,
while zero-length executions are handled at the
current position. In this way, the transition
computation avoids recursive unfolding of Kleene
star without advancing in the trace.

\subsection{Reasoning and Synthesis in \LDLf}
\label{sec:ldlf-reasoning}

The translation of \LDLf into \AFA allows us to apply the same
automata-theoretic techniques developed for \LTLf. Indeed, the \NFA is
obtained from $\mathcal{A}_\varphi$ exactly as in
Algorithm~\ref{alg:afa-nfa}, with two differences. First, the alphabet
is $2^\Prop$, since the end of the trace is detected through
$\delta(\cdot,\epsilon)$ rather than through the proposition $\Last$;
hence no elimination step is needed. Second, a state
$q\subseteq\mathit{CL}_\varphi$ of the \NFA is accepting iff $q\subseteq F$,
that is, iff $\delta(\psi,\epsilon)=\top$ for every $\psi\in q$.
The \DFA is then obtained by the subset construction, and the procedures
for reasoning, model checking, and synthesis remain unchanged.

Since the number of \AFA states is linear in the size of the input formula, the upper bounds
established for \LTLf carry over to \LDLf.
In particular, satisfiability, validity, and
logical implication are in PSPACE, while synthesis
is in 2EXPTIME. Model checking over finite executions remains polynomial in the size of the transition system and in PSPACE in the size of the specification. Moreover, since \LTLf is a fragment
of \LDLf, the corresponding lower bounds carry
over as well.
Unlike \LTLf, however, \LDLf is also interpreted
over the empty trace. Hence, when only nonempty
traces are of interest, as in the lower-bound
reductions and in synthesis, we add the conjunct
$\lnot\mathit{end}$ (cf.\ Theorem~\ref{thm:ltlf-ldlf}).
Thus, reasoning and synthesis have
the same worst-case complexity for \LDLf as for
\LTLf.

More importantly, the considerations underlying
the practical effectiveness of the automata-theoretic
approach for \LTLf continue to apply to \LDLf.
The constructions support symbolic representations
and on-the-fly exploration, avoiding the explicit
generation of unnecessary states and transitions.
The \AFA transition function can also be
represented symbolically by sharing common
subexpressions, without enumerating the alphabet
$2^\Prop$. Furthermore, determinization still
relies on the ordinary subset construction for
finite automata, and synthesis reduces to solving
a reachability game. Hence, the greater expressive
power of \LDLf does not require more complex
automata-theoretic techniques than those used for
\LTLf.

\section{Conclusions}
\label{sec:conclusions}

In this paper, we have developed an automata-theoretic account
of linear-time temporal and dynamic logics over finite traces.
While \LTLf has the expressive power of star-free regular expressions,
\LDLf captures all regular languages, combining the declarative nature
of temporal logic with regular path expressions and tests.
For both logics, we have studied translations into finite automata and
their use for reasoning and synthesis.
Importantly, the greater expressive power of \LDLf does not entail
higher worst-case complexity for these tasks. The constructions also
provide the basis for symbolic and on-the-fly algorithms.

Since their introduction, \LTLf and \LDLf have stimulated a substantial
body of research, particularly in Artificial Intelligence, where they
provide natural formalisms for specifying temporally extended goals,
constraints on executions, and desired behaviors of autonomous agents.
Notable developments include fully observable nondeterministic planning
\cite{DeGiacomoR18,CamachoBM19}, synthesis under partial observability
\cite{DegVa16,Alon26}, synthesis under environment specifications and assumptions
\cite{AminofGMR19,CamachoBM18}, best-effort synthesis \cite{ADR2021,AminofGPR24},
non-Markovian rewards in planning \cite{BDP18,BrafmanG2024}, reinforcement learning \cite{DIFP19,IcarteKVM22}, and runtime verification and monitoring
\cite{DeGiacomoMMM22,Aminof2026StrategySpaces}.
Another important development concerns pure-past temporal logics,
such as Pure-Past Linear Temporal Logic (\PPLTL) and its dynamic
counterpart, which retain the expressive power of their future
counterparts while admitting exponentially more succinct deterministic
automata constructions \cite{DeGiacomoSFR20}.
These advantages have also been exploited to obtain particularly
effective techniques for planning with temporally extended goals
\cite{BonassiGFFGS25}.

Beyond these research directions, finite-trace temporal specifications
have found applications in a broad range of domains, including business
process management \cite{DiCiccioM22,ACITELLI2025102573,11164993}, smart manufacturing and digital twins \cite{bagchi2026digitalguardianspastfuture,7573751}, the Internet
of Things \cite{11645427,Lampe023}, aerospace systems \cite{LI2022104923,10.1007/978-3-032-26220-2_33}, and intelligent robotics \cite{SchillingerBD18,10087331}. These applications
illustrate the usefulness of specifying tasks, constraints, and desired
behaviors over finite executions. More broadly, finite-trace temporal logics have established a fruitful connection between formal methods and AI, opening new perspectives on temporal specification, reasoning, and synthesis.

A particularly significant success has been the progress in the
practical scalability of \LTLf synthesis. Although synthesis is
2EXPTIME-complete in the worst case, its automata-theoretic realization
uses techniques closely related to those of \LTL model checking: an \LTLf
specification is translated into a finite-word automaton, the resulting
nondeterministic automaton is determinized, and synthesis is reduced
to solving a reachability game. Unlike synthesis for temporal logics
over infinite traces, determinization here concerns finite-word
automata, and symbolic representations can often control the size of
the constructions in practice. These features have enabled substantial progress in the practical scalability of \LTLf synthesis, increasingly approaching the effectiveness of established model-checking techniques. Recent evidence includes the Spot-based synthesis
tool \cite{DuretLutzZPGV25} and the
introduction in 2023 of a dedicated \LTLf track in the Reactive
Synthesis Competition (SYNTCOMP)\footnote{\url{https://www.syntcomp.org/}}, with its subsequent results.

These advances point to an important challenge for future research.
Industrial temporal specification languages such as ForSpec, PSL,
and SystemVerilog Assertions (SVA) combine temporal operators with
regular-expression constructs,
reflecting the practical
importance of specifications that go beyond the star-free fragment.
In this sense, \LDLf is a natural scientific counterpart to these
industrial languages: it provides a clean logical formalism with
precise finite-trace semantics and the full expressive power of
regular languages, supported by automata-theoretic foundations for
reasoning and synthesis. An important direction for future research is to bring \LDLf synthesis to a level of practical scalability comparable to that increasingly achieved for \LTLf. This would make the regular-expression
expressiveness already recognized as important in industrial
specification standards practically available for
finite-trace synthesis.

\appendix

\section{PSPACE-Hardness of \LTLf Model Checking}
\label{app:ltlf-mc-hardness}

We establish PSPACE-hardness of \LTLf\ model
checking in the size of the specification,
even when the transition system is fixed.
This parallels the classical PSPACE-hardness
result for \LTL\ model checking in specification
complexity~\cite{SiCl85,Schnoebelen02}.

\begin{theorem}
Model checking finite-state transition systems
against \LTLf\ specifications is PSPACE-hard
in the size of the specification, even for a
fixed transition system with two states and
one atomic proposition.
\end{theorem}

\begin{proof}
We give a polynomial-time reduction from
\LTLf\ unsatisfiability, which is PSPACE-hard.
The reduction uses a block encoding similar
to that of Demri and Schnoebelen
\cite{DemriSchnoebelen2002}, adapted to finite traces.

Let $\varphi$ be an \LTLf\ formula over
$\Prop=\{p_1,\ldots,p_m\}$, with $m\geq1$.
We construct an \LTLf\ formula
$\widehat{\varphi}$ over a single proposition
$p$ and a fixed transition system $\T$
such that
\[
  \varphi\text{ is unsatisfiable}
  \quad\mbox{iff}\quad
  \T\models\neg\widehat{\varphi}.
\]

\paragraph{The transition system}
Let
\[
  \T=(S,s_0,R,\lambda),
\]
where
\[
  S=\{s^0,s^1\},\qquad
  s_0=s^1,\qquad
  R=S\times S,
\]
and
\[
  \lambda(s^0)=\emptyset,
  \qquad
  \lambda(s^1)=\{p\}.
\]
Thus, every nonempty finite word over
$2^{\{p\}}$ whose first position satisfies $p$
is an execution of $\T$.
In particular, $\T$ is independent of $\varphi$.

\paragraph{Encoding of propositional interpretations}
Let
\[
  L=2m+3.
\]
We encode each propositional interpretation
$\Pi\subseteq\Prop$ by the binary block
\[
  \operatorname{enc}(\Pi)
    =11\,0v_1\,0v_2\cdots0v_m\,0,
\]
where $v_i=1$ if $p_i\in\Pi$, and $v_i=0$
otherwise. The final $0$ ensures that $11$
occurs only at the beginning of a block.

Each block has length $L$.
The initial marker $11$ identifies the
beginning of a block, while the $i$-th
proposition is represented by the bit at
offset $2i+1$ from that beginning.
A nonempty finite trace
$\pi=\pi_1\cdots\pi_n$ over $2^\Prop$
is encoded by concatenating its blocks:
\[
  \operatorname{enc}(\pi)
    =
  \operatorname{enc}(\pi_1)\cdots
  \operatorname{enc}(\pi_n).
\]

\paragraph{Well-formed encodings}
We define an \LTLf\ formula
$\mathit{WellFormed}_m$ that holds exactly
on nonempty concatenations of complete
blocks of length $L$.
Let
\[
  B=p\land\Next p
\]
identify block beginnings, and let
\[
  \mathit{Block}_m
    =
    p\land\Next p
    \land
    \bigwedge_{i=1}^{m+1}
       \Next^{2i}\neg p.
\]
The formula $\mathit{Block}_m$ requires
the marker $11$ and the zero bits at
offsets $2,4,\ldots,2m+2$.
The remaining bits are unconstrained.

We then define
\[
\begin{aligned}
  \mathit{WellFormed}_m
  ={}&
  \mathit{Block}_m
  \land
  \Box\bigl(
    B\rightarrow\mathit{Block}_m
  \bigr)
  \\ &{}\land
  \Box\bigl(
    B\rightarrow
    \bigl(
      \Next^{L-1}\Last
      \lor
      \Next^L B
    \bigr)
  \bigr).
\end{aligned}
\]
The first conjunct enforces a complete
initial block. The second requires every
block beginning to satisfy the block
pattern. The third requires each block
either to end at the last position of
the trace or to be followed by another
block beginning exactly $L$ positions
later.
Consequently, $\mathit{WellFormed}_m$
holds exactly on the encodings of
nonempty finite traces over $2^\Prop$.

\paragraph{Translation of formulas}
We define a translation $\tr$ from
\LTLf\ formulas over $\Prop$ into
\LTLf\ formulas over $\{p\}$.
For atomic propositions,
\[
  \tr(p_i)=\Next^{2i+1}p.
\]
Boolean connectives are translated
recursively:
\[
\begin{array}{rcl}
  \tr(\neg\psi)&=&\neg\tr(\psi),\\
  \tr(\psi_1\land\psi_2)
    &=&\tr(\psi_1)\land\tr(\psi_2).
\end{array}
\]
For strong next, we define
\[
  \tr(\Next\psi)
    =\Next^L\tr(\psi).
\]

For until, we define
\[
  \tr(\psi_1\Until\psi_2)
    =
    (\neg B\lor\tr(\psi_1))
    \Until
    (B\land\tr(\psi_2)).
\]
Since $B$ holds exactly at block
beginnings, this formula evaluates
the operands only at positions
corresponding to original instants.
Other temporal operators are treated
as abbreviations in terms of Boolean
connectives, strong next, and until.

Finally, let
\[
  \widehat{\varphi}
    =
  \mathit{WellFormed}_m
  \land\tr(\varphi).
\]

The construction is polynomial in
$|\varphi|$. Indeed, $L=O(m)$,
$\mathit{WellFormed}_m$ has polynomial
size in $m$, and each occurrence of
an atomic proposition or temporal
operator introduces at most $O(m)$
additional symbols.

\paragraph{Correctness}
Let
\[
  \pi=\pi_1\cdots\pi_n
\]
be a nonempty finite trace over
$2^\Prop$.
By construction, $\operatorname{enc}(\pi)$
satisfies $\mathit{WellFormed}_m$.
Moreover, the $j$-th block begins at
position $(j-1)L+1$.
We show, by structural induction on
$\psi$, that for every subformula
$\psi$ of $\varphi$ and every
$1\leq j\leq n$,
\[
  \pi,j\models\psi
  \quad\mbox{iff}\quad
  \operatorname{enc}(\pi),
  (j-1)L+1\models\tr(\psi).
\]

For an atomic proposition $p_i$,
the translation $\Next^{2i+1}p$
tests the corresponding data bit,
which is true exactly when
$p_i\in\pi_j$.
The Boolean cases follow immediately
from the induction hypothesis.

For $\Next\psi$, the translation
advances exactly $L$ positions,
reaching the beginning of the next
block. Such a position exists
exactly when $j<n$, preserving
the finite-trace semantics of
strong next.

For $\psi_1\Until\psi_2$, the
right-hand operand can hold only
at a block beginning, where $B$
is true. At each preceding block
beginning, the left-hand operand
requires $\tr(\psi_1)$, while
at intermediate positions it
holds automatically because
$\neg B$ is true.
By the induction hypothesis,
this is precisely the semantics
of until on the original trace.

Thus,
\[
  \pi\models\varphi
  \quad\mbox{iff}\quad
  \operatorname{enc}(\pi)
       \models\widehat{\varphi}.
\]

Conversely, every trace $\widehat{\pi}$ satisfying
$\widehat{\varphi}$ satisfies
$\mathit{WellFormed}_m$ and therefore
is the encoding of a unique nonempty
trace $\pi$ over $2^\Prop$, i.e., $\widehat{\pi} = \operatorname{enc}(\pi)$.
The equivalence above then applies.
Hence,
\[
  \varphi\text{ is satisfiable}
  \quad\mbox{iff}\quad
  \exists\sigma\in\L(\T):
       \sigma\models\widehat{\varphi}.
\]
that is,
\[
  \varphi\text{ is unsatisfiable}
  \quad\mbox{iff}\quad
  \T\models\neg\widehat{\varphi}.
\]
Since $\T$ is fixed and
$\widehat{\varphi}$ is constructible
in polynomial time from $\varphi$,
model checking is PSPACE-hard in
the size of the specification.
\end{proof}

\newcommand{\effect}{\mathit{effect}}
\newcommand{\action}{\mathit{action}}
\newcommand{\pre}{\mathit{pre}}
\section{Correspondence Between Agent-First and Environment-First Synthesis}
\label{app:synthesis-correspondence}

The two move orders introduced in
Section~\ref{sec:ltlf-synthesis} describe the same
kind of interaction, but use different conventions for grouping
actions and environment reactions into instants. In the
agent-first convention, an instant records an action just
executed and the resulting environment reaction. In the
environment-first convention, it records the current
environment state and the action just instructed.
We show that a one-position shift relates the two conventions.
The shift requires a corresponding translation of the
\LTLf\ specification, but preserves realizability and allows
winning strategies to be transformed in either direction.
Throughout this appendix, $\varphi$ is an \LTLf\ formula
over $\AgentP\cup\EnvP$, where $\done\notin\AgentP\cup\EnvP$.
The distinguished proposition $\done$ is controlled by the agent
and is used only to select the finite trace being evaluated.
Thus ordinary action valuations belong to $2^{\AgentP}$,
whereas strategies also determine the truth value of $\done$.

\subsection{From Agent-First to Environment-First}
\label{app:af-to-ef}

Consider a nonempty agent-first trace
\[
  \tau=(a_1,e_1)(a_2,e_2)\cdots(a_n,e_n).
\]
Its environment-first representation is
\[
  \widehat\tau=
  (a_1,e_0)(a_2,e_1)\cdots
  (a_n,e_{n-1})(a_{n+1},e_n).
\]
Here $e_0\in2^{\EnvP}$ is an arbitrary
\emph{initial dummy environment valuation}, and
$a_{n+1}\in2^{\AgentP}$ is an arbitrary
\emph{final dummy agent valuation}.
Neither is constrained to be empty or to have any
particular value. The first $n$ positions of
$\widehat\tau$ encode the original $n$ actions;
the additional final position carries the last
environment reaction.
In particular, the dummy environment valuation
$e_0$ is ignored, as is the final dummy agent
valuation $a_{n+1}$.

\paragraph{Translation of specifications}

Let $\varphi$ be an \LTLf\ formula over
$\AgentP\cup\EnvP$. We define a translation
$\tr_{\mathrm{AF}\to\mathrm{EF}}(\varphi)$ that accounts
for the one-position shift between the agent-first
and environment-first representations.
Note that $\lnot\Last$ holds precisely at the positions
preceding the additional final position.
The translation is defined inductively as follows.
For atomic propositions:
\[
\begin{array}{rcll}
\tr_{\mathrm{AF}\to\mathrm{EF}}(p)
  &=& p,
  & p\in\AgentP,\\[1mm]
\tr_{\mathrm{AF}\to\mathrm{EF}}(p)
  &=& \Next p,
  & p\in\EnvP.
\end{array}
\]
For Boolean connectives:
\[
\begin{aligned}
\tr(\neg\psi)
  &=\neg \tr(\psi),\\
\tr(\psi_1\land\psi_2)
  &=\tr(\psi_1)\land \tr(\psi_2).
\end{aligned}
\]
For the temporal operators:
\[
\begin{aligned}
\tr(\Next\psi)
  &=
  \Next(\lnot\Last\land \tr(\psi)),\\[1mm]
\tr(\Wnext\psi)
  &=
  \Wnext(\lnot\Last \rightarrow \tr(\psi)),\\[1mm]
\tr(\Diamond\psi)
  &=
  \Diamond(\lnot\Last\land \tr(\psi)),\\[1mm]
\tr(\Box\psi)
  &=
  \Box(\lnot\Last\rightarrow \tr(\psi)),\\[1mm]
\tr(\psi_1\Until\psi_2)
  &=
  (\lnot\Last\land \tr(\psi_1))
  \Until
  (\lnot\Last\land \tr(\psi_2)).
\end{aligned}
\]
Here and below, $\tr$ abbreviates
$\tr_{\mathrm{AF}\to\mathrm{EF}}$.
The additional final position is excluded from
the evaluation of temporal obligations corresponding
to original positions. Nevertheless, it remains
available for evaluating the final environment
reaction through the next operator.
Notice that the clauses for weak next, eventually,
and always are consistent with their definitions
in terms of negation, strong next, and until.
They are stated explicitly to make the translation
more transparent.
The translation $\tr_{\mathrm{AF}\to\mathrm{EF}}$ is linear in the size of the original formula, since each inductive clause introduces only a constant amount of additional syntax.

\paragraph{Example: preconditions, actions, and effects}

Let $\pre,\effect\in\EnvP$ and $\action\in\AgentP$.
Consider the agent-first specification
\[
  \varphi_{\mathrm{AF}}
  =
  \Box\bigl(
    \pre\rightarrow
    \Wnext(\action\rightarrow \effect)
  \bigr).
\]
In this convention, an action proposition denotes
an action just executed, paired with its resulting
environment reaction.
The formula says that whenever $\pre$ holds,
then at the following instant, if one exists,
executing $\action$ must have $\effect$ as a result.

The atomic translations are
\[
\begin{aligned}
\tr(\pre)&=\Next \pre,\\
\tr(\action)&=\action,\\
\tr(\effect)&=\Next \effect.
\end{aligned}
\]
Hence,
\[
  \tr(\action\rightarrow \effect)
  =
  \action\rightarrow\Next \effect.
\]
Applying the translation of weak next gives
\[
\begin{aligned}
&\tr\bigl(
  \Wnext(\action\rightarrow \effect)
\bigr)\\
&\qquad =
\Wnext\bigl(
  \lnot\Last\land \action\rightarrow \Next \effect
\bigr).
\end{aligned}
\]

Finally, using the direct translation of always,
we obtain
\[
\begin{aligned}
\tr(\varphi_{\mathrm{AF}})
={}&
\Box\Bigl(
\lnot\Last\rightarrow
\bigl(
  \Next \pre\rightarrow\\
&\qquad
  \Wnext(
    \lnot\Last\land \action\rightarrow\Next \effect
  )
\bigr)
\Bigr).
\end{aligned}
\]
This is the exact recursive translation.
The formula is evaluated at the first position
of the shifted trace. The initial dummy environment
valuation is not inspected, because $\pre$ is read
through $\Next$.
The additional final position may supply the last
shifted environment reaction, but cannot be used
as an original instant because of the guards $\lnot\Last$.
In particular, the inner guard makes the weak-next
obligation vacuous at the last original instant.

The familiar environment-first action-effect constraint
\[
  \Box\bigl(
    (\pre\land \action)
    \rightarrow
    \Wnext \effect
  \bigr)
\]
is a useful \emph{intuitive counterpart}: the current
state satisfies the precondition, the action is
instructed now, and its effect is tested at the
following state, if one exists.
It is not asserted to be literally equivalent to
the displayed exact translation on arbitrary finite
traces; the precise correspondence is given by
the shifted trace and its boundary guards.

\begin{lemma}[Agent-first to environment-first trace shift]
\label{lem:af-ef-trace}
For every nonempty agent-first trace $\tau$, every shifted
trace $\widehat\tau$ as above, and every \LTLf\ formula
$\varphi$ over $\AgentP\cup\EnvP$,
\[
  \tau\models\varphi
  \quad\Longleftrightarrow\quad
  \widehat\tau\models
  \tr_{\mathrm{AF}\to\mathrm{EF}}(\varphi).
\]
This holds for every choice of both dummy valuations.
\end{lemma}

\begin{proof}
We prove satisfaction preservation at every original
position by structural induction on $\varphi$.
For an agent proposition, the corresponding valuation
is read at the current position of the shifted trace.
For an environment proposition, it is read at the
following position. Hence the atomic cases follow
directly from the trace correspondence.
In particular, the initial dummy environment value
and final dummy agent value are never inspected.
The Boolean cases are immediate from the induction
hypothesis.
For strong next, the guard $\lnot\Last$ excludes the final
extra position, so that a successor corresponding
to an original position exists precisely when the
original position has a successor.
For weak next, the translated formula is true when
there is no next original position, and otherwise
requires the translated subformula at that position.
For until, the guard $\lnot\Last$ confines the witness and
all intermediate positions to original instants.
The induction hypothesis therefore preserves both
the witness condition and the intermediate conditions.
The cases of eventually and always follow similarly:
the guard restricts their temporal range to positions
corresponding to the original trace.
Thus, satisfaction is preserved at every original
position, and in particular at the initial position.
\end{proof}

\paragraph{Correspondence between strategies}

Let
\[
  \sigma_{\mathrm{AF}}:
  (2^{\EnvP})^*\longrightarrow 2^{\AgentP\cup\{\done\}}
\]
be an agent-first strategy.
The corresponding environment-first strategy discards
the first, dummy environment observation:
\[
  \sigma_{\mathrm{EF}}(e_0e_1\cdots e_k)
  =
  \sigma_{\mathrm{AF}}(e_1\cdots e_k),
  \qquad k\geq0.
\]
Thus, its first substantive action is independent of
$e_0$, and all later actions use exactly the environment
history available to the original agent-first strategy.
When the original strategy selects an agent-first prefix
of length $n$, the translated strategy selects the shifted
environment-first prefix of length $n+1$. In particular,
the first occurrence of $\done$ moves from agent-first
position $n+1$ to environment-first position $n+1$: it
is excluded from the former selected prefix and included
in the latter.
The ordinary agent valuation at the additional final
position is immaterial; the distinguished proposition
$\done$ signals selection of the shifted prefix there.
By Lemma~\ref{lem:af-ef-trace}, the selected prefixes
satisfy the respective specifications simultaneously.

Conversely, suppose $\sigma_{\mathrm{EF}}$ wins the
translated specification.
Its behavior may depend on the initial dummy environment
observation $e_0$. Choose \emph{any}
$e_0^*\in2^{\EnvP}$ and set
\[
  \sigma_{\mathrm{AF}}(e_1\cdots e_k)
  =
  \sigma_{\mathrm{EF}}(e_0^*e_1\cdots e_k).
\]
The translated strategy wins for every environment
behavior, hence also for those beginning with $e_0^*$.
Since the translated strategy selects a prefix of length
at least two, the resulting agent-first strategy selects
a nonempty prefix. Lemma~\ref{lem:af-ef-trace} implies
that this prefix satisfies the original specification.
No assumption on the actual initial dummy reaction
was needed; choosing $e_0^*$ merely extracts one
winning strategy from a possibly larger family.

\begin{theorem}[From agent-first to environment-first synthesis]
\label{thm:af-to-ef}
For every \LTLf\ specification $\varphi$ over
$\AgentP\cup\EnvP$, agent-first realizability of $\varphi$ is
equivalent to environment-first realizability of
$\lnot\Last\land \tr_{\mathrm{AF}\to\mathrm{EF}}(\varphi)$.
Winning strategies can be effectively transformed
in both directions, with unrestricted dummy choices.
The conjunct $\lnot\Last$ merely excludes a one-position
translated trace, which would represent an empty original
trace and is not covered by the trace-shift lemma.
\end{theorem}

\begin{proof}
A winning agent-first strategy induces the
environment-first strategy that ignores the initial
dummy observation and reproduces the same substantive
actions.
It selects the shifted prefix one round later.
Since the original selected prefix is nonempty, the shifted
prefix has length at least two and satisfies $\lnot\Last$.
By Lemma~\ref{lem:af-ef-trace}, it also satisfies
the translated formula.
Conversely, a winning environment-first strategy
wins for every initial dummy observation.
Fix any one such observation and restrict the strategy
to that case. The conjunct $\lnot\Last$ ensures that
the selected prefix contains at least one original position.
Discarding the dummy observation yields a winning
agent-first strategy, again by
Lemma~\ref{lem:af-ef-trace}.
No dummy valuation needs to be fixed in the game itself.
\end{proof}

\subsection{From Environment-First to Agent-First}
\label{app:ef-to-af}

Consider a nonempty environment-first trace
\[
  \tau=(a_1,e_1)(a_2,e_2)\cdots(a_n,e_n).
\]
Its agent-first representation is
\[
  \widehat\tau=
  (a_0,e_1)(a_1,e_2)\cdots
  (a_{n-1},e_n)(a_n,e_{n+1}),
\]
where $a_0\in2^{\AgentP}$ is an arbitrary
\emph{initial dummy agent valuation} and
$e_{n+1}\in2^{\EnvP}$ is an arbitrary
\emph{final dummy environment valuation}.
The translation ignores both dummy valuations.
The shifted trace has exactly one additional position.
Neither dummy valuation is restricted.

\paragraph{Translation of specifications}

We now define the reverse translation
$\tr_{\mathrm{EF}\to\mathrm{AF}}$.
For atomic propositions:
\[
\begin{array}{rcll}
\tr_{\mathrm{EF}\to\mathrm{AF}}(p)
  &=& \Next p,
  & p\in\AgentP,\\[1mm]
\tr_{\mathrm{EF}\to\mathrm{AF}}(p)
  &=& p,
  & p\in\EnvP.
\end{array}
\]
For Boolean connectives, the translation is defined recursively:
\[
\begin{aligned}
\tr(\neg\psi)
  &=\neg \tr(\psi),\\
\tr(\psi_1\land\psi_2)
  &=\tr(\psi_1)\land \tr(\psi_2).
\end{aligned}
\]
The temporal operators are translated by
\[
\begin{aligned}
\tr(\Next\psi)
  &=
  \Next(\lnot\Last\land \tr(\psi)),\\[1mm]
\tr(\Wnext\psi)
  &=
  \Wnext(\lnot\Last \rightarrow \tr(\psi)),\\[1mm]
\tr(\Diamond\psi)
  &=
  \Diamond(\lnot\Last\land \tr(\psi)),\\[1mm]
\tr(\Box\psi)
  &=
  \Box(\lnot\Last\rightarrow \tr(\psi)),\\[1mm]
\tr(\psi_1\Until\psi_2)
  &=
  (\lnot\Last\land \tr(\psi_1))
  \Until
  (\lnot\Last\land \tr(\psi_2)).
\end{aligned}
\]
Here $\tr$ abbreviates
$\tr_{\mathrm{EF}\to\mathrm{AF}}$.
The temporal clauses are identical to those of the
forward translation. Only the atomic clauses differ,
reflecting which component of an instant must be
shifted by one position.
As before, the boundary guard $\lnot\Last$ excludes the extra
final position as an original instant, while permitting
a shifted atomic proposition to be read there.
The translation $\tr_{\mathrm{EF}\to\mathrm{AF}}$ is linear in the size of the original formula, since each inductive clause introduces only a constant amount of additional syntax.

\paragraph{Example: preconditions, actions, and effects}

Consider the environment-first specification
\[
  \varphi_{\mathrm{EF}}
  =
  \Box\bigl(
    (\pre\land \action)
    \rightarrow
    \Wnext \effect
  \bigr),
\]
where $\pre,\effect\in\EnvP$ and $\action\in\AgentP$.
Here $\action$ denotes an instruction issued in the
current environment state. The specification says that
whenever $\pre$ holds and $\action$ is instructed,
$\effect$ must hold in the following environment state,
provided that such a state exists.

The atomic translations are
\[
\begin{aligned}
\tr(\pre)&=\pre,\\
\tr(\action)&=\Next \action,\\
\tr(\effect)&=\effect.
\end{aligned}
\]
Therefore,
\[
  \tr(\pre\land \action)
  =
  \pre\land\Next \action,
\]
and
\[
  \tr(\Wnext \effect)
  =
  \Wnext(\lnot\Last \rightarrow \effect).
\]
Applying the direct translation of always yields
\[
\begin{aligned}
\tr(\varphi_{\mathrm{EF}})
={}&
\Box\Bigl(
\lnot\Last\rightarrow
\bigl(
  (\pre\land\Next \action)
  \rightarrow \Wnext(\lnot\Last \rightarrow \effect)
\bigr)
\Bigr).
\end{aligned}
\]
This is the exact recursive translation.

The action proposition is read at the following
position, so the initial dummy agent valuation
is ignored.
The final dummy environment reaction is also
ignored: the guard $\lnot\Last$ prevents it from being used
to falsify an obligation at the last original position.
In particular, the translated weak-next obligation
is vacuous when the original environment-first
position has no successor.

The agent-first formula
\[
  \Box\bigl(
    \pre\rightarrow
    \Wnext(\action\rightarrow \effect)
  \bigr)
\]
provides the natural reading in terms of an action
just executed and its resulting reaction.
As in the preceding example, this intuitive formula
should not be substituted for the exact recursive
translation without checking the shifted initial
and final boundaries.

\begin{lemma}[Environment-first to agent-first trace shift]
\label{lem:ef-af-trace}
For every nonempty environment-first trace $\tau$,
every shifted trace $\widehat\tau$ as above, and
every \LTLf\ formula $\varphi$ over
$\AgentP\cup\EnvP$,
\[
  \tau\models\varphi
  \quad\Longleftrightarrow\quad
  \widehat\tau\models
  \tr_{\mathrm{EF}\to\mathrm{AF}}(\varphi).
\]
This holds for every choice of both dummy valuations.
\end{lemma}
\begin{proof}
Again, we proceed by structural induction at
corresponding positions.
Environment propositions are read at the current
position and agent propositions at the following
position, so the initial dummy agent value and
final dummy environment value are never inspected.
The Boolean cases are immediate.
For strong next, the guard $\lnot\Last$ ensures that the
successor corresponds to an original position.
At the last original position, the translated
strong-next formula is false.
For weak next, the translated formula is true
at the last original position, and otherwise
requires the translated subformula at the next
original position.
For until, the guard $\lnot\Last$ restricts both the witness
and intermediate positions to original instants.
The cases of eventually and always follow from
the same restriction of the temporal range.
Thus, satisfaction is preserved at every
corresponding position, including the initial one.
\end{proof}

\paragraph{Correspondence between strategies}

We first transform a winning environment-first
strategy into an agent-first strategy.
Let
\[
  \sigma_{\mathrm{EF}}:
  (2^{\EnvP})^+\longrightarrow
  2^{\AgentP\cup\{\done\}}
\]
be a winning environment-first strategy.
Choose an arbitrary initial dummy agent valuation
$a_0\in2^{\AgentP}$.
The agent-first strategy initially outputs $a_0$,
without $\done$.

After observing a nonempty environment history
$h=e_1\cdots e_k$, as long as the
environment-first strategy has not terminated,
the agent-first strategy outputs
\[
  \sigma_{\mathrm{EF}}(h)\setminus\{\done\}.
\]
If $\sigma_{\mathrm{EF}}$ raises $\done$ after
observing $h$, the agent-first strategy first
executes the corresponding ordinary action,
without $\done$, and raises $\done$ at the
following round, independently of the next
environment reaction.

Thus, an environment-first selected prefix
of length $n$ corresponds to an agent-first
selected prefix of length $n+1$.
The additional final environment reaction
is arbitrary and is ignored by the translated
specification.
Conversely, let
\[
  \sigma_{\mathrm{AF}}:
  (2^{\EnvP})^*\longrightarrow
  2^{\AgentP\cup\{\done\}}
\]
be a winning agent-first strategy for
$\lnot\Last\land
\tr_{\mathrm{EF}\to\mathrm{AF}}(\varphi)$.

We construct an environment-first strategy
$\sigma_{\mathrm{EF}}$ as follows.
After observing a nonempty environment history
$h=e_1\cdots e_k$, the strategy chooses the
ordinary agent valuation
\[
  a=\sigma_{\mathrm{AF}}(h)
       \setminus\{\done\}.
\]
It raises $\done$ together with $a$ if
\[
  \exists e\in2^{\EnvP}:
  \done\in\sigma_{\mathrm{AF}}(he).
\]
Otherwise, it continues without raising
$\done$.

To see why this construction is correct,
suppose that it raises $\done$ after a history
$h=e_1\cdots e_k$.
By construction, there exists
$e^*\in2^{\EnvP}$ such that
\[
  \done\in\sigma_{\mathrm{AF}}(he^*).
\]
Moreover, the constructed strategy has not
terminated at any preceding history.
Moreover, $\sigma_{\mathrm{AF}}$, being winning, never
raises $\done$ at one of the first two rounds, since it
would select an empty trace or a one-position trace,
which violates $\lnot\Last$.
Hence, along the corresponding agent-first
play, $\sigma_{\mathrm{AF}}$ has not raised
$\done$ before observing $he^*$.

The agent-first strategy therefore selects
a prefix of length $k+1$, consisting of
the initial dummy action followed by the
ordinary actions selected after the histories
$e_1,\ldots,e_1\cdots e_k$.
Its final environment reaction is $e^*$.
Since $\sigma_{\mathrm{AF}}$ is winning,
this prefix satisfies
$\tr_{\mathrm{EF}\to\mathrm{AF}}(\varphi)$.
By Lemma~\ref{lem:ef-af-trace}, the
corresponding environment-first prefix
of length $k$ satisfies $\varphi$.

Finally, the constructed environment-first
strategy must eventually terminate.
Otherwise, there would be an infinite
environment sequence along which, for every
nonempty prefix $h$ and every
$e\in2^{\EnvP}$,
\[
  \done\notin\sigma_{\mathrm{AF}}(he).
\]
As observed above, $\sigma_{\mathrm{AF}}$
does not raise $\done$ at the first two
rounds either.
Consequently, the corresponding infinite
agent-first play would never raise $\done$,
contradicting that $\sigma_{\mathrm{AF}}$
is winning.
Thus, the constructed environment-first
strategy terminates on every environment
behavior and always selects a prefix
satisfying $\varphi$.

\begin{theorem}[From environment-first to agent-first synthesis]
\label{thm:ef-to-af}
For every \LTLf\ specification $\varphi$ over
$\AgentP\cup\EnvP$, environment-first realizability
of $\varphi$ is equivalent to agent-first
realizability of
\[
  \lnot\Last\land
  \tr_{\mathrm{EF}\to\mathrm{AF}}(\varphi).
\]
Winning strategies can be effectively transformed
in both directions.
\end{theorem}

\begin{proof}
Suppose first that $\varphi$ is realizable
under the environment-first convention.
Let $\sigma_{\mathrm{EF}}$ be a winning strategy,
and construct $\sigma_{\mathrm{AF}}$ as described
above.

Every selected environment-first prefix
of length $n\geq1$ corresponds to an
agent-first selected prefix of length $n+1$.
By Lemma~\ref{lem:ef-af-trace}, the latter
satisfies $\tr_{\mathrm{EF}\to\mathrm{AF}}(\varphi)$.
Since its length is at least two, it also
satisfies $\lnot\Last$.
Hence the translated specification is
agent-first realizable.

Conversely, suppose that
$\lnot\Last\land
\tr_{\mathrm{EF}\to\mathrm{AF}}(\varphi)$
is agent-first realizable.
Let $\sigma_{\mathrm{AF}}$ be a winning
strategy and construct $\sigma_{\mathrm{EF}}$
using the existential termination condition
defined above.

As shown, this strategy is causal and
terminates on every environment behavior.
Whenever it terminates, there exists a
corresponding agent-first selected prefix
satisfying the translated specification.
By Lemma~\ref{lem:ef-af-trace}, the
environment-first selected prefix satisfies
$\varphi$.
Hence $\varphi$ is environment-first realizable.
\end{proof}

Together, the two theorems establish preservation
of realizability and effective transformations
of winning strategies.
They do not assert a literal bijection between
all strategies: for example, an environment-first
strategy may choose different winning
continuations for different initial dummy
observations.
Such distinctions do not affect realizability
or the correspondence of substantive plays.

\section{\texorpdfstring{$2$}{2}EXPTIME-Hardness of \LTLf Synthesis}
\label{app:ltlf-hardness}

\begin{theorem}[Hardness of \LTLf synthesis]
\label{thm:ltlf-synthesis-hardness}
\LTLf realizability and synthesis are $2$EXPTIME-hard.
\end{theorem}

\paragraph{Proof idea}
We prove the theorem by a polynomial-time reduction from the acceptance problem for alternating Turing machines (ATMs) using exponential space. Given an ATM $M$ and an input $w$, where $M$ uses at most $N=2^m$ tape cells with $m$ polynomial in $|w|$, we construct an \LTLf specification $\varphi_{M,w}$ of size polynomial in $|M|+|w|$ that is realizable if and only if $M$ accepts $w$.
The agent writes down a computation of $M$, one configuration after another, selecting the transitions at existential states, while the environment selects the transitions at universal states. The main difficulty is that each configuration has length $2^m$, whereas the specification must have size polynomial in $m$. In particular, a polynomial-size formula cannot directly compare every cell of a configuration with the corresponding cell of the next configuration, which lies $2^m$ positions later.
We overcome this difficulty by giving the environment a second role, that of a verifier. At any position, the environment may claim that the current tape cell is incorrect with respect to the preceding configuration and the selected transition. The play then stops, and the specification checks only that single claim. An agent that writes a correct computation survives every such challenge, while an agent that writes an incorrect cell can be caught at that cell.
Our construction is inspired by the $2$EXPTIME lower-bound proof for CTL$^*_f$, the variant of CTL$^*$ interpreted over finite paths, sketched by Vardi and Stockmeyer~\cite{VardiStockmeyer85} on the way to their lower bound for CTL$^*$. There, the same encoding of configurations with one state per tape cell and a binary address counter is used, a formula required to hold on every finite path checks that the cells at the end of the path follow legally from those at its start, and the last state of a path is accessed through $\mathit{true}\Until(g\land\neg\Next\mathit{true})$. In our setting, the universal quantification over finite paths becomes the environment's freedom to end the trace by raising $\mathit{err}$, and $\Diamond(\mathit{err}\land p)$ plays the role of the formula accessing the last state. The $2$EXPTIME-hardness of LTL realizability over infinite traces was established by Pnueli and Rosner~\cite{PnueliR89,Rosner92}, building on the Vardi-Stockmeyer lower bound. Here we adapt the proof to \LTLf realizability.

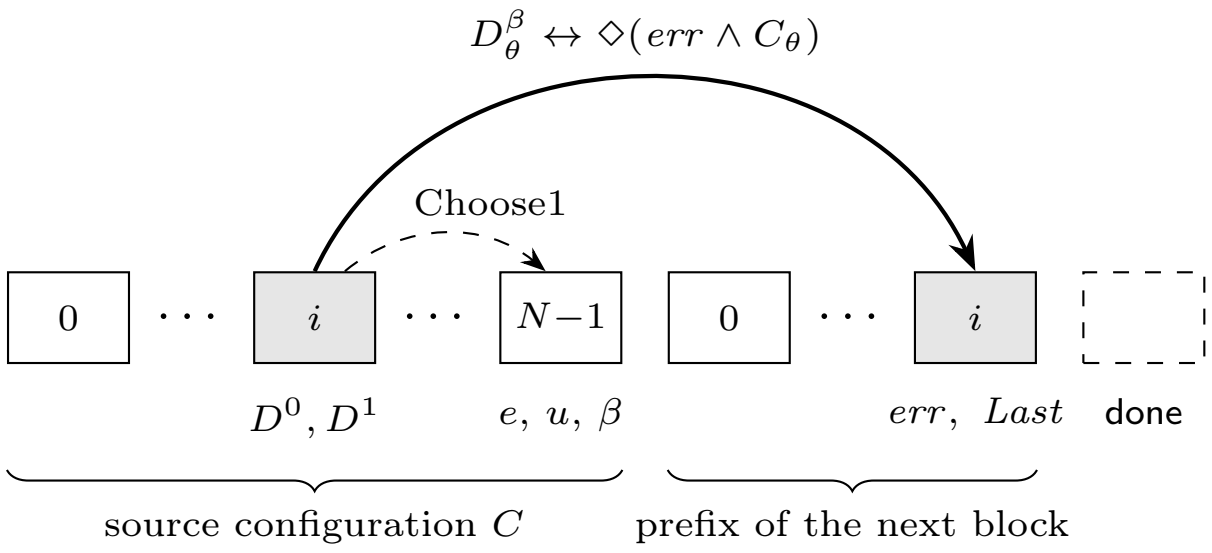
\begin{figure}[t]
\centering
\begin{tikzpicture}[
  cell/.style={draw, minimum width=8mm, minimum height=6mm, inner sep=0pt, font=\scriptsize},
  gap/.style={minimum width=8mm, minimum height=6mm, inner sep=0pt},
  node distance=0pt and 0pt]
  \node[cell] (s0) {$0$};
  \node[gap, right=of s0] (s1) {$\cdots$};
  \node[cell, right=of s1, fill=gray!20] (si) {$i$};
  \node[gap, right=of si] (s2) {$\cdots$};
  \node[cell, right=of s2] (sN) {$N{-}1$};
  \node[cell, right=3mm of sN] (t0) {$0$};
  \node[gap, right=of t0] (t1) {$\cdots$};
  \node[cell, right=of t1, fill=gray!20] (ti) {$i$};
  \node[cell, dashed, right=3mm of ti] (d) {};
  \node[below=1mm of si, font=\scriptsize] {$D^0,D^1$};
  \node[below=1mm of sN, font=\scriptsize] {$e,\,u,\,\beta$};
  \node[below=1mm of ti, font=\scriptsize] {$\mathit{err},\ \Last$};
  \node[below=1mm of d, font=\scriptsize] {$\done$};
  \draw[decorate, decoration={brace, mirror, amplitude=4pt}]
    ([yshift=-7mm]s0.south west) -- ([yshift=-7mm]sN.south east)
    node[midway, below=4pt, font=\scriptsize] {source configuration $C$};
  \draw[decorate, decoration={brace, mirror, amplitude=4pt}]
    ([yshift=-7mm]t0.south west) -- ([yshift=-7mm]ti.south east)
    node[midway, below=4pt, font=\scriptsize] {prefix of the next block};
  \draw[-{Stealth}, thick] (si.north) to[out=65, in=115, looseness=1.1]
    node[midway, above, font=\scriptsize]
      {$D^\beta_\theta\leftrightarrow\Diamond(\mathit{err}\land C_\theta)$}
    (ti.north);
  \draw[-{Stealth}, dashed] ([xshift=2mm]si.north) to[out=40, in=140]
    node[midway, above, xshift=3mm, font=\scriptsize] {$\operatorname{Choose1}$}
    ([xshift=-1mm]sN.north);
\end{tikzpicture}
\caption{Checking a challenge. The environment raises $\mathit{err}$ at address $i$ of a block, which becomes the last position of the checked trace; the agent raises $\done$ at the next position. The formula $\varphi_{\mathrm{check}}$ is evaluated at the position with the same address $i$ in the preceding (source) configuration, and both arrows show where it looks ahead. The solid arrow compares the precomputed candidate $D^\beta$ with the symbol at the challenged position, read through $\Diamond(\mathit{err}\land\cdot)$; the dashed arrow shows how $\operatorname{Choose1}$ reads the transition bit $\beta=(t_\exists\land e)\lor(\neg t_\exists\land u)$ selected at the end of the source configuration from the agent's choice $e$ (existential states) or the environment's choice $u$ (universal states).}
\label{fig:hardness-check}
\end{figure}

\paragraph{How the reduction works}
The finite trace produced by a play is divided into \emph{blocks} of $N$ consecutive positions. Each block encodes one configuration of $M$, with one trace position per tape cell, ordered by tape address. A play proceeds as follows.
\begin{itemize}
\item The agent writes the configurations cell by cell, starting from the initial configuration. Together with each cell, it writes the binary address of the cell and some auxiliary information described below.
\item At the last position of each block, the transition leading to the next configuration is chosen (0 or 1) --  by the agent, through a proposition $e$, if the control state is existential, and by the environment, through a proposition $u$, if it is universal. We write $\beta$ for the resulting transition bit.
\item At every position, the environment may raise a proposition $\mathit{err}$, thereby \emph{challenging} the cell written at that position. The play is then interrupted: the agent must raise $\done$ at the next position, and the trace ending at the challenged position is checked against the specification. Provided the trace is otherwise well formed, the specification is satisfied by such an interrupted trace exactly when the challenged cell is correct.
\item If the environment never raises $\mathit{err}$, the agent must eventually complete an accepting configuration and then raise $\done$.
\end{itemize}
Three ideas make a polynomial-size specification possible.
\begin{enumerate}
\item \emph{The environment as verifier.} No formula checks all cells of a configuration. Instead, the universal quantification over the environment's behavior, and in particular over the position at which it may raise $\mathit{err}$, provides the quantification over all cells.
\item \emph{Pointing to the challenged cell.} The proposition $\mathit{err}$ occurs at most once, and only at the last position of the trace. Hence, for any proposition $p$, the formula $\Diamond(\mathit{err}\land p)$ evaluated at an earlier position simply states that $p$ holds at the challenged position. This lets a position in the preceding configuration ``look at'' the challenged cell without counting the exponentially many positions in between. Comparing the $m$ address bits in this way identifies the cell with the same address in the preceding configuration.
\item \emph{Precomputing both successors.} The symbol at a given address in a successor configuration is determined by the symbols at that address and its two neighbors in the current configuration. At every position, the agent therefore writes, in addition to the current symbol, the symbols $D^0$ and $D^1$ that the same address would carry in the successor configurations obtained by transitions $0$ and $1$. Both candidates are recorded because the transition is selected only at the last position of the block; when a cell is challenged, the specification selects the candidate corresponding to the transition actually chosen. These candidates are uniquely determined by the neighboring symbols, so recording them is a convenience that keeps the check simple rather than a source of additional choices for the agent.
\end{enumerate}
Figure~\ref{fig:hardness-check} illustrates how a challenge is checked.

\paragraph{Alternating Turing machines}
Let
\[
M=(Q_\exists,Q_\forall,\Gamma,\delta,q_0,q_{\mathrm{acc}},q_{\mathrm{rej}})
\]
be an ATM~\cite{CHANDRA:1981cr}. Its nonhalting states are partitioned into existential states $Q_\exists$ and universal states $Q_\forall$. We assume, without loss of generality, that $q_0\in Q_\exists$ and that, for each nonhalting state and scanned tape symbol, there are exactly two transitions, indexed by $0$ and $1$. Thus each nonhalting configuration $C$ has two uniquely determined successors
\[
\operatorname{Succ}_0(C),\qquad \operatorname{Succ}_1(C).
\]
We call a configuration \emph{legal} if it is reachable from the initial configuration of $M$ on $w$.
A configuration whose control state is existential is accepting if at least one successor is accepting, whereas one whose control state is universal is accepting if both successors are accepting.

We consider machines that, on input $w$, use at most
\[
N=2^{p(|w|)}
\]
tape cells, for a polynomial $p$. Their acceptance problem is $2$EXPTIME-complete, since $\mathrm{AEXPSPACE}=\mathrm{2EXPTIME}$~\cite{CHANDRA:1981cr}. We assume that every computation branch eventually halts. Indeed, the number of configurations is at most exponential in $N$, so a step counter with $O(N)$ bits suffices to force branches that run longer to reject, without increasing the asymptotic space bound.
We also assume that the head never moves outside the allocated tape interval $\{0,\ldots,N-1\}$.

We assume that the input $w$ is nonempty and that
\[
m=p(|w|)\ge 1,\qquad N=2^m\ge |w|.
\]
The first condition ensures that addresses have at least one bit, so that $\operatorname{Zero}(a)$ and $\operatorname{Max}(a)$ below are distinct; the second ensures that the input fits on the tape, as required by the initial configuration. Neither condition is restrictive. Since $N$ is only an upper bound on the space used, we can replace $p$ by a larger polynomial, for instance $p(n)+n+1$, which satisfies both inequalities. An empty input can be replaced by the one-symbol input consisting of a blank, which leaves the initial tape unchanged. Throughout, we write $n=|w|$.

\paragraph{The game convention and interruptions}
We use the agent-first convention of Section~\ref{sec:ltlf-synthesis}: at each position, the agent chooses its propositions before the environment chooses its propositions. In particular, the environment sees the cell written by the agent at a position before deciding whether to challenge it. The agent's distinguished completion proposition $\done$ is raised \emph{after} the finite trace to be checked. Hence, if the environment raises $\mathit{err}$ at position $j$, the agent can raise $\done$ at position $j+1$, so that the challenged position $j$ remains in the checked trace.

Because a play may be interrupted at any position, the checked trace may end in the middle of a block. Constraints that relate a position to the next one, written with the strong next operator $\Next$, would then fail at the last position, where $\Next$ is false. We therefore guard each such constraint by
\[
\operatorname{Continue}=\neg\mathit{err}\land\neg\Last,
\]
which holds exactly at the positions that are followed by another position of the checked trace and are not challenged. (Once we require $\mathit{err}$ to occur only at the last position, $\operatorname{Continue}$ is equivalent to $\neg\Last$; we keep the conjunct $\neg\mathit{err}$ to make the role of interruptions explicit.)
Table~\ref{tab:hardness-props} lists all propositions used in the construction, which we now introduce together with the formulas constraining them.

\begin{table}[t]
\centering
\small
\begin{tabular}{lll}
\hline
Proposition & Controlled by & Intended meaning at a position\\
\hline
$a_0,\ldots,a_{m-1}$ & determined & binary address of the current cell ($a_0$ least significant)\\
$C_\theta$, $\theta\in\Delta$ & agent & symbol of the current cell\\
$s$ & determined & the head occurs at an earlier address of the current block\\
$\mathsf{init}$ & determined & the current block is the initial configuration\\
$L_\theta,R_\theta$, $\theta\in\Delta$ & determined & symbols of the left and right neighboring cells\\
$D^0_\theta,D^1_\theta$, $\theta\in\Delta$ & determined & symbol at this address in the successor via transition $0$, resp.\ $1$\\
$t_\exists$ & determined & the control state of the current block is existential\\
$e$ & agent & agent's transition choice (relevant at existential states)\\
$u$ & environment & environment's transition choice (relevant at universal states)\\
$\mathit{err}$ & environment & challenge: the current cell is claimed to be incorrect\\
\hline
$\done$ & agent & completion signal (does not occur in $\varphi_{M,w}$)\\
\hline
\end{tabular}
\caption{Propositions of the reduction. The second column says who controls the proposition. Some propositions are \emph{determined}, i.e., their value is uniquely fixed by the specification once the values of the remaining propositions $C_\theta$, $e$, $u$, and $\mathit{err}$ are fixed, except possibly in a block interrupted by a challenge. We assign determined propositions to the agent. The cell symbols $C_\theta$ are not determined: the specification does not force them to encode correct successor configurations. Correctness is enforced by the game instead, since the environment can challenge any incorrect cell by raising $\mathit{err}$.}
\label{tab:hardness-props}
\end{table}

\paragraph{Configuration encoding}
Let
\[
Q=Q_\exists\cup Q_\forall\cup\{q_{\mathrm{acc}},q_{\mathrm{rej}}\},
\qquad \Delta=\Gamma\cup(Q\times\Gamma).
\]
The symbol $\gamma\in\Gamma$ represents a cell without the head, while $(q,\gamma)$ represents the head scanning $\gamma$ in state $q$. Thus the control state is encoded at the unique head position, without separate state propositions.
For each $\theta\in\Delta$, the agent-controlled proposition $C_\theta$ states that the current cell carries the symbol $\theta$, and the agent-controlled address bits $a_0,\ldots,a_{m-1}$ give the address of the current cell. When no confusion arises, we write $C$ for the whole family $\{C_\theta\mid\theta\in\Delta\}$, and similarly $L$, $R$, $D^0$, and $D^1$ for the families introduced below. When $C$ instead denotes a configuration of $M$, we write $C[i]$ for its symbol at address $i$.

\paragraph{Address counter}
Define
\[
\operatorname{Zero}(a)=\bigwedge_{j<m}\neg a_j,
\quad \operatorname{Max}(a)=\bigwedge_{j<m}a_j,
\quad \kappa_j=\bigwedge_{k<j}a_k,
\]
where an empty conjunction is true. The formula $\kappa_j$ states that a carry reaches bit $j$ when the counter is incremented. Thus incrementing the counter is expressed by
\[
\operatorname{Inc}(a,\Next a)=\bigwedge_{j<m}
\bigl(\Next a_j\leftrightarrow(a_j\oplus\kappa_j)\bigr),
\]
where $\oplus$ denotes exclusive disjunction (XOR). The counter starts at zero, is incremented at each uninterrupted position, and wraps around from the maximal address to zero, which starts a new block:
\[
\begin{aligned}
\varphi_{\mathrm{counter}}={}&\operatorname{Zero}(a)\land
\Box\Bigl(\operatorname{Continue}\rightarrow
\bigl[(\neg\operatorname{Max}(a)\rightarrow\operatorname{Inc}(a,\Next a))\\
&\qquad\land(\operatorname{Max}(a)\rightarrow\Next\operatorname{Zero}(a))\bigr]\Bigr).
\end{aligned}
\]
Hence blocks are delimited by addresses: a block starts at a position with address zero and ends at a position with maximal address. The last position of a block also carries the transition choice; no separate choice position is used.

\paragraph{Well-formed configurations}
For a family of propositions $V=\{V_\theta\mid\theta\in\Delta\}$, let
\[
\operatorname{One}(V)=
\left(\bigvee_{\theta\in\Delta}V_\theta\right)
\land\bigwedge_{\substack{\theta,\theta'\in\Delta\\\theta\ne\theta'}}
\neg(V_\theta\land V_{\theta'})
\]
state that exactly one proposition of the family holds, and let
\[
H=\bigvee_{q\in Q,\gamma\in\Gamma}C_{(q,\gamma)}
\]
state that the head is at the current cell. The agent-controlled flag $s$ records that the head has already occurred at an earlier address of the current block. It is false at address zero, is propagated within the block, forbids a second head, and requires a head to have occurred by the end of every completed block:
\[
\begin{aligned}
\varphi_{\mathrm{well}}={}&
\Box\operatorname{One}(C)
\land\Box(\operatorname{Zero}(a)\rightarrow\neg s)
\land\Box(s\rightarrow\neg H)\\
&\land\Box\left(\operatorname{Continue}\land\neg\operatorname{Max}(a)
\rightarrow((s\lor H)\leftrightarrow \Next s)\right)\\
&\land\Box\left(\operatorname{Max}(a)\land\neg\mathit{err}
\rightarrow(s\lor H)\right).
\end{aligned}
\]
Here $\operatorname{One}(C)$, applied to the family of cell-symbol propositions, states that every position carries exactly one symbol of $\Delta$.

\paragraph{Initial configuration}
Let $w=w_0\cdots w_{n-1}$, and let $\blank\in\Gamma$ be the blank symbol. Since $n\le N$, the input occupies the first $n$ tape cells, while the remaining cells, if any, are blank.

For $0\le i<N$, let $\operatorname{Addr}_i(a)$ be the conjunction of the $m$ address literals expressing the binary expansion of $i$. The initial configuration is described by the following propositional formula over the address bits $a$ and the cell-symbol propositions $C$:
\[
\begin{aligned}
\operatorname{Init}(a,C)={}&
(\operatorname{Zero}(a)\rightarrow C_{(q_0,w_0)})\\
&\land\bigwedge_{1\le i<n}(\operatorname{Addr}_i(a)\rightarrow C_{w_i})\\
&\land\left(\bigwedge_{0\le i<n}\neg\operatorname{Addr}_i(a)
\rightarrow C_{\blank}\right).
\end{aligned}
\]
The formula $\operatorname{Init}(a,C)$ holds at a position exactly when the symbol written there is the one that the initial configuration has at that position's address: the head in state $q_0$ scanning $w_0$ at address $0$, the input symbol $w_i$ at address $i$ for $1\le i<n$, and a blank at every other address. The flag $\mathsf{init}$ is true exactly throughout the first block, and $\operatorname{Init}(a,C)$ must hold at every position of that block:

\[
\begin{aligned}
\varphi_{\mathrm{init}}={}&\mathsf{init}
\land\Box(\mathsf{init}\rightarrow\operatorname{Init}(a,C))\\
&\land\Box\left(\operatorname{Continue}\land\mathsf{init}
\land\neg\operatorname{Max}(a)\rightarrow\Next\mathsf{init}\right)\\
&\land\Box\left(\operatorname{Continue}\land\mathsf{init}
\land\operatorname{Max}(a)\rightarrow\Next\neg\mathsf{init}\right)\\
&\land\Box\left(\operatorname{Continue}\land\neg\mathsf{init}
\rightarrow\Next\neg\mathsf{init}\right).
\end{aligned}
\]

\paragraph{Local successor computation}
This component implements the third idea above. For each $\theta\in\Delta$, we introduce the agent-controlled propositions
\[
L_\theta,\quad R_\theta,\quad D^0_\theta,\quad D^1_\theta.
\]
The families $L$ and $R$ encode the symbols of the left and right neighboring cells, while $D^b$, for $b\in\{0,1\}$, encodes the symbol at the current address in the successor configuration obtained using transition $b$.

Since a Turing-machine transition changes only the scanned cell and moves the head by at most one position, the symbol at any address in a successor configuration depends only on the symbols at that address and its two neighbors in the current configuration. Thus, for each transition index $b\in\{0,1\}$, the transition function of $M$ determines a local successor function
\[
F_b:\Delta^3\longrightarrow\Delta
\]
such that, for every legal nonhalting configuration $C$ and address $0\le i<N$,
\[
F_b(C[i-1],C[i],C[i+1])
=
\operatorname{Succ}_b(C)[i],
\]
where the missing neighbors at the tape boundaries are read as blanks, $C[-1]=C[N]=\blank$. These are not additional tape cells; the convention is sound because the head never leaves the allocated interval. The functions $F_b$ are determined by the transitions of $M$ on neighborhoods occurring in legal nonhalting configurations and are extended arbitrarily to all remaining triples, including those occurring in halting configurations.

Each candidate-successor family encodes exactly one symbol per position, and the neighbor families are linked to the symbols at adjacent positions of the same block, with blanks at the boundaries:
\[
\varphi_{\mathrm{onehot}}=
\Box\left(\operatorname{One}(L)\land\operatorname{One}(R)
\land\operatorname{One}(D^0)\land\operatorname{One}(D^1)\right),
\]
\[
\begin{aligned}
\varphi_{\mathrm{neighbors}}={}&
\Box\left(\operatorname{Continue}\land\neg\operatorname{Max}(a)
\rightarrow\bigwedge_{\theta\in\Delta}
(R_\theta\leftrightarrow\Next C_\theta)\right)\\
&\land\Box\left(\operatorname{Continue}\land\neg\operatorname{Max}(a)
\rightarrow\bigwedge_{\theta\in\Delta}
(C_\theta\leftrightarrow\Next L_\theta)\right),
\end{aligned}
\]
\[
\varphi_{\mathrm{boundary}}=
\Box(\operatorname{Zero}(a)\rightarrow L_{\blank})
\land\Box(\operatorname{Max}(a)\rightarrow R_{\blank}).
\]
The guard $\neg\operatorname{Max}(a)$ prevents the last cell of a block from being linked to the first cell of the next block. For each $b\in\{0,1\}$, the local successor function is encoded by the propositional formula
\[
\operatorname{Table}_b(L,C,R,D^b)=
\bigwedge_{\ell,c,r\in\Delta}
\left(L_\ell\land C_c\land R_r\rightarrow D^b_{F_b(\ell,c,r)}\right),
\]
which has size $O(|\Delta|^3)$. Put
\[
\varphi_{\mathrm{successors}}=
\bigwedge_{b\in\{0,1\}}
\Box\operatorname{Table}_b(L,C,R,D^b)
\]
and
\[
\varphi_{\mathrm{local}}=
\varphi_{\mathrm{onehot}}\land\varphi_{\mathrm{neighbors}}
\land\varphi_{\mathrm{boundary}}\land\varphi_{\mathrm{successors}}.
\]
Consequently, if a complete block encodes a legal nonhalting configuration $C$ and $\operatorname{Continue}$ holds at all its positions, then, at the position with address $i$, the family $D^b$ encodes $\operatorname{Succ}_b(C)[i]$, for $0\le i<N$ and $b\in\{0,1\}$.

\paragraph{Transition selection}
The transition leading to the next configuration is selected at the last position of the current block. Since the control state is encoded only at the head position, which may occur anywhere in the block, we introduce an auxiliary agent-controlled proposition $t_\exists$ stating that the control state of the current block is existential; it remains constant throughout the block. We assign $t_\exists$ to the agent for convenience, although its value is completely determined by the control state. Let
\[
H_\exists=
\bigvee_{q\in Q_\exists,\gamma\in\Gamma}C_{(q,\gamma)}.
\]
The flag $t_\exists$ agrees with $H_\exists$ at the head position and is constant within each block:
\[
\begin{aligned}
\varphi_{\mathrm{choice}}={}&
\Box\left(H\rightarrow(t_\exists\leftrightarrow H_\exists)\right)\\
&\land\Box\left(\operatorname{Continue}\land\neg\operatorname{Max}(a)
\rightarrow(t_\exists\leftrightarrow\Next t_\exists)\right).
\end{aligned}
\]
The agent-controlled proposition $e$ and the environment-controlled proposition $u$ represent the transition choices of the agent and of the environment, respectively. At the last position of a nonhalting block, the selected transition is given by the bit
\[
\beta=(t_\exists\land e)\lor(\neg t_\exists\land u).
\]
Thus the agent selects transitions from existential states, and the environment selects them from universal states. Under the agent-first convention, the environment chooses $u$ after observing the agent's output at the last position of the block, and the agent observes that choice before writing the next block. As explained above, by then the agent has already written both candidate successors $D^0$ and $D^1$ for every cell of the block.

\paragraph{The error-detection gadget}
This gadget is the core of the reduction: it implements the first two ideas above, checking a challenged cell against the cell with the same address in the preceding configuration, which may lie exponentially many positions earlier, by means of a formula of polynomial size.
The environment-controlled proposition $\mathit{err}$ marks a challenge. We require
\[
\varphi_{\mathrm{stop}}=\Box(\mathit{err}\rightarrow\Last),
\]
so that the checked trace ends at the challenged position; in particular, $\mathit{err}$ occurs at most once. The configuration preceding the block that contains the challenged position is called the \emph{source configuration}. Recall that, since $\mathit{err}$ occurs only at the last position, $\Diamond(\mathit{err}\land p)$ states that $p$ holds at the challenged position.

Outside the initial block, the challenged cell is correct if its symbol equals the candidate symbol $D^\beta$ written at the same address in the source configuration, where $\beta$ is the transition bit selected at the end of that configuration. We express this condition by temporal formulas that look ahead from the current position, which we denote by $x$. The formula
\[
\begin{aligned}
\operatorname{NextErr}={}&
\neg\operatorname{Max}(a)\ \Until\\
&\left(\operatorname{Max}(a)\land
\Next\left((\neg\operatorname{Max}(a)\land\neg\mathit{err})
\ \Until\ \mathit{err}\right)\right)
\end{aligned}
\]
states that $x$ lies in the source configuration: the outer until reaches the last position of the block of $x$, and the inner until reaches the challenged position in the following block without passing another maximal address. The right operand of each until may hold immediately, which covers challenges at address zero and at address $N-1$. The formula
\[
\operatorname{AddrEq}=
\bigwedge_{j<m}\left(a_j\leftrightarrow\Diamond(\mathit{err}\land a_j)\right)
\]
states that $x$ has the same address as the challenged cell.

The candidate to be compared with the symbol of the challenged cell is $D^1$ at $x$ if transition $1$ was selected at the end of the block of $x$, and $D^0$ at $x$ otherwise. When $x$ lies in the source configuration, the former case is expressed by
\[
\operatorname{Choose1}=
\neg\operatorname{Max}(a)\ \Until\
(\operatorname{Max}(a)\land\beta).
\]
For $b\in\{0,1\}$, the formula
\[
\operatorname{SymEq}_b=
\bigwedge_{\theta\in\Delta}\left(D^b_\theta\leftrightarrow
\Diamond(\mathit{err}\land C_\theta)\right)
\]
states that the candidate symbol $D^b$ at $x$ equals the symbol of the challenged cell. Hence
\[
\operatorname{SelectedEq}=
(\operatorname{Choose1}\rightarrow\operatorname{SymEq}_1)
\land(\neg\operatorname{Choose1}\rightarrow\operatorname{SymEq}_0)
\]
compares that symbol with the candidate for the transition actually chosen. The successor-consistency condition requires $\operatorname{SelectedEq}$ to hold at the single position identified by $\operatorname{NextErr}$ and $\operatorname{AddrEq}$:
\[
\varphi_{\mathrm{check}}=
\Box\left(\neg\mathit{err}\land\operatorname{NextErr}
\land\operatorname{AddrEq}\rightarrow\operatorname{SelectedEq}\right).
\]
If the challenged position lies in the initial block, there is no source configuration, $\operatorname{NextErr}$ holds nowhere, and $\varphi_{\mathrm{check}}$ is vacuous; this is correct, since the initial block is already fixed by $\varphi_{\mathrm{init}}$.

Observe that a challenge tests only the symbol of the challenged cell, whereas all determined propositions are constrained directly by the specification. Interrupting the trace may leave $R$, $D^0$, $D^1$, and $t_\exists$ open in the last block: for instance, if the challenged address is not maximal, $R$ is not linked to a next cell at the challenged position. This is harmless, since $\varphi_{\mathrm{check}}$ uses $D^0$, $D^1$, and $t_\exists$ only in the source configuration, which is complete. On the other hand, if the environment never raises $\mathit{err}$, the formula $\varphi_{\mathrm{acc}}$ defined below requires the last configuration to be complete as well, and no determined proposition is left open.

\paragraph{Acceptance and termination}
Define
\[
H_{\mathrm{acc}}=\bigvee_{\gamma\in\Gamma}C_{(q_{\mathrm{acc}},\gamma)},
\quad H_{\mathrm{rej}}=\bigvee_{\gamma\in\Gamma}C_{(q_{\mathrm{rej}},\gamma)},
\quad H_{\mathrm{halt}}=H_{\mathrm{acc}}\lor H_{\mathrm{rej}},
\]
and
\[
\operatorname{Accept}=
\operatorname{Zero}(a)\land
\left(\neg\operatorname{Max}(a)\ \Until\ H_{\mathrm{acc}}\right),
\qquad
\operatorname{FinalBlock}=
\operatorname{Zero}(a)\land
\left(\neg\operatorname{Max}(a)\ \Until\
(\operatorname{Max}(a)\land\Last)\right).
\]
At the first position of a block, $\operatorname{Accept}$ states that the block contains an accepting head, and $\operatorname{FinalBlock}$ states that the block is complete and is the last block of the trace. An uninterrupted trace must end with a complete accepting configuration:
\[
\varphi_{\mathrm{acc}}=
(\Box\neg\mathit{err})\rightarrow
\Diamond(\operatorname{FinalBlock}\land\operatorname{Accept}).
\]
A halting configuration cannot be followed by another configuration, unless the play is interrupted:
\[
\varphi_{\mathrm{halt}}=
\Box\left(H_{\mathrm{halt}}\rightarrow
\left(\Diamond\mathit{err}\lor
\left(\neg\operatorname{Max}(a)\ \Until\
(\operatorname{Max}(a)\land\Last)\right)\right)\right).
\]
Put
\[
\varphi_{\mathrm{term}}=
\varphi_{\mathrm{stop}}\land\varphi_{\mathrm{acc}}\land\varphi_{\mathrm{halt}}.
\]

\paragraph{The complete specification}
The partition of propositions, summarized in Table~\ref{tab:hardness-props}, is
\[
\begin{aligned}
\AgentP={}&\{a_0,\ldots,a_{m-1}\}
\cup\{C_\theta:\theta\in\Delta\}\\
&\cup\{L_\theta,R_\theta,D^0_\theta,D^1_\theta:\theta\in\Delta\}
\cup\{s,\mathsf{init},e,t_\exists\},\\
\EnvP={}&\{u,\mathit{err}\}.
\end{aligned}
\]
The distinguished agent-controlled completion proposition $\done$ does not occur in the specification. Define
\[
\boxed{\begin{aligned}
\varphi_{M,w}={}&
\varphi_{\mathrm{counter}}\land\varphi_{\mathrm{well}}
\land\varphi_{\mathrm{init}}\land\varphi_{\mathrm{local}}\\
&\land\varphi_{\mathrm{choice}}\land\varphi_{\mathrm{check}}
\land\varphi_{\mathrm{term}}.
\end{aligned}}
\]
No environment assumption is needed: both values of $u$ and every possible first occurrence of $\mathit{err}$ are legitimate environment choices.

\paragraph{Correctness of the reduction}
We first describe the traces that are never interrupted, and then show that a single challenge is checked correctly.

\begin{lemma}[Structure of uninterrupted traces]
\label{lem:hardness-structure}
Every finite trace satisfying $\varphi_{M,w}$ and $\Box\neg\mathit{err}$ encodes a sequence of complete, well-formed configurations $C_0,\ldots,C_k$, where $C_0$ is the initial configuration, $C_k$ is accepting, and no earlier configuration is halting.
\end{lemma}
\begin{proof}
Since $\mathit{err}$ never occurs, $\operatorname{Continue}$ holds at every position except the last one. The counter begins at zero and increments modulo $N$ at each nonfinal position, and $\varphi_{\mathrm{acc}}$ forces the final position to have maximal address. Thus the trace consists of complete blocks, each enumerating the addresses $0,\ldots,N-1$. The constraint $\Box\operatorname{One}(C)$ assigns one symbol to each cell. The flag $s$ starts false in each block, records earlier head occurrences, forbids a second head, and requires a head by the maximal address of every block. The flag $\mathsf{init}$ holds exactly on the first block, which is therefore $C_0$ by $\operatorname{Init}(a,C)$. The formula $\varphi_{\mathrm{acc}}$ makes the last block complete and accepting. Finally, $\varphi_{\mathrm{halt}}$ prevents any earlier block from containing a halting state.
\end{proof}

\begin{lemma}[Successor-consistency check]
\label{lem:hardness-successor-consistency-check}
Consider a trace satisfying $\varphi_{\mathrm{counter}}$, $\varphi_{\mathrm{well}}$, $\varphi_{\mathrm{local}}$, $\varphi_{\mathrm{choice}}$, and $\varphi_{\mathrm{stop}}$. Suppose that it contains a complete block encoding a legal nonhalting configuration $C$, followed by a prefix of another block, and that it ends with $\mathit{err}$ at address $i$ of that block. If $\beta$ is the transition bit selected at the last position of $C$, then $\varphi_{\mathrm{check}}$ holds if and only if the symbol of the challenged cell is $\operatorname{Succ}_\beta(C)[i]$.
\end{lemma}
\begin{proof}
We first determine the positions at which $\neg\mathit{err}\land\operatorname{NextErr}\land\operatorname{AddrEq}$ holds. From any position of $C$, the outer until in $\operatorname{NextErr}$ reaches the first maximal address, which is the last position of $C$, and the inner until then reaches the challenged position without crossing another maximal address; this also holds when $i=N-1$, since the right operand of the inner until may hold at a maximal address. From a position in an earlier block, the inner until would have to cross the maximal address at the end of $C$, so $\operatorname{NextErr}$ fails. From a position in the challenged block, the only maximal address that can be reached is the last position of the trace, where $\Next$ is false, so $\operatorname{NextErr}$ fails as well. Hence $\operatorname{NextErr}$ holds exactly at the positions of $C$. Among these, since $\mathit{err}$ occurs exactly once, $\operatorname{AddrEq}$ holds exactly at the position with address $i$.

At that position, $\operatorname{Choose1}$ reads $\beta$ at the last position of $C$, so $\operatorname{SelectedEq}$ states that the symbol of the challenged cell equals the symbol encoded by $D^\beta$. All positions of $C$ precede the last position of the trace and are not challenged, so $\operatorname{Continue}$ holds throughout $C$. By the local successor computation, $D^\beta$ at address $i$ of $C$ encodes $\operatorname{Succ}_\beta(C)[i]$. The claim follows.
\end{proof}

\begin{theorem}[Correctness of the reduction]
\label{thm:ltlf-hardness-reduction}
The formula $\varphi_{M,w}$ is realizable if and only if $M$ accepts $w$.
\end{theorem}
\begin{proof}
\emph{Completeness.} Suppose $M$ accepts $w$, and fix an accepting ATM strategy, that is, a choice of transition at each existential configuration such that every resulting branch reaches an accepting configuration. The agent writes the initial configuration and thereafter complete configurations, together with their addresses, the flags $s$, $\mathsf{init}$, and $t_\exists$, the neighbor encodings $L$ and $R$, and both candidate successors $D^0$ and $D^1$, all according to their intended meanings. At the last position of a block with an existential control state, it sets $e$ to the transition prescribed by the accepting strategy. In either case, it then writes the successor selected by $\beta$; for a universal control state, this is the successor selected by the environment's value of $u$. This is compatible with the agent-first convention, since that value is observed before the next block begins. The agent raises $\done$ at the position following either a completed accepting block or a position at which the environment raises $\mathit{err}$. We show that the checked trace satisfies $\varphi_{M,w}$ in both cases.

\emph{Case 1: the environment never raises $\mathit{err}$.} Since every branch of the accepting strategy reaches acceptance, the agent completes an accepting block after finitely many blocks and raises $\done$ at the next position. Only legal nonhalting configurations precede this block, so the checked trace satisfies every conjunct of $\varphi_{M,w}$; in particular, $\varphi_{\mathrm{check}}$ is vacuous, since $\mathit{err}$ does not occur.

\emph{Case 2: the environment raises $\mathit{err}$ at some position $j$.} The agent raises $\done$ at position $j+1$, so the checked trace ends at the challenged position $j$, and $\varphi_{\mathrm{stop}}$ holds. The formula $\varphi_{\mathrm{acc}}$ holds vacuously. The constraints guarded by $\operatorname{Continue}$ impose nothing at position $j$; in particular, the right-neighbor encoding at $j$ need not describe a following cell that does not exist in the checked trace. All other structural and local constraints hold, since the agent writes the intended values. If $j$ lies in the initial block, $\varphi_{\mathrm{check}}$ is vacuous. Otherwise, the preceding block is complete, legal, and nonhalting, and the symbol of the challenged cell agrees with its selected successor, so Lemma~\ref{lem:hardness-successor-consistency-check} gives $\varphi_{\mathrm{check}}$. Finally, no completed halting block precedes the block containing $j$, and if that block already contains a halting head, then $\Diamond\mathit{err}$ holds at that head. Hence $\varphi_{\mathrm{halt}}$ also holds.
Thus the agent wins against every environment behavior.

\emph{Soundness.} Suppose $\sigma$ is a winning agent strategy. Consider the environment histories in which $\mathit{err}$ is always false, and fix $u$ to false at all positions except the maximal-address positions of blocks whose control state is universal, where either value is permitted. These histories represent all possible sequences of universal transition choices of $M$. Since $\sigma$ is winning, each induced trace ends after finitely many positions and, by Lemma~\ref{lem:hardness-structure}, consists of complete well-formed blocks, beginning with the initial configuration, ending with an accepting configuration, and with no earlier halting configuration.

We show, by induction on the blocks of such a trace, that each block encodes the selected successor of the preceding one. The initial block is legal. Suppose that a block encodes a legal configuration $C$, which is nonhalting by Lemma~\ref{lem:hardness-structure} since it is followed by another block, and that the following block does not encode the successor selected at the end of $C$. Let $i$ be an address at which they disagree, and call the position with address $i$ in the following block the challenged position. Modify the environment history by keeping all reactions before the challenged position unchanged and raising $\mathit{err}$ at that position. Since the agent chooses its output at a position before observing the environment's reaction there, its outputs up to and including the challenged position are unchanged; in particular, the incorrect symbol has already been written. The checked trace ending at the challenged position satisfies $\varphi_{\mathrm{counter}}$, $\varphi_{\mathrm{well}}$, $\varphi_{\mathrm{local}}$, and $\varphi_{\mathrm{choice}}$: it is a prefix of the original uninterrupted trace, which satisfies them, and these formulas constrain the successor of a position only under $\operatorname{Continue}$, which holds at every earlier position in both traces and is false at the challenged one. It also satisfies $\varphi_{\mathrm{stop}}$. Hence Lemma~\ref{lem:hardness-successor-consistency-check} applies. The strategy $\sigma$ cannot have raised $\done$ before the challenged position, since the original uninterrupted trace includes that position and the two histories agree before it. If $\sigma$ raises $\done$ later than the position following the challenged one, $\varphi_{\mathrm{stop}}$ fails on the checked trace, since $\mathit{err}$ is not at its last position. If $\sigma$ raises $\done$ at the position immediately following, Lemma~\ref{lem:hardness-successor-consistency-check} shows that $\varphi_{\mathrm{check}}$ fails. In both cases $\sigma$ loses, contradicting that it is winning.
The same holds if $\sigma$ never raises $\done$,
since it then loses by definition.

Thus all transitions along these uninterrupted histories are legal transitions of $M$. At each existential configuration, choose the transition encoded by $e$ at the maximal address of the corresponding block; at each universal configuration, both values of $u$ are considered. Since all other environment choices are fixed, the resulting existential choices depend only on the preceding transition choices of $M$. Every branch reaches acceptance after finitely many transitions, because $\sigma$ wins against every such uninterrupted environment history. These choices therefore define an accepting strategy for $M$ on $w$.
\end{proof}

\paragraph{Complexity}
The construction uses
\[
m+5|\Delta|+4
\]
agent-controlled propositions and two environment-controlled propositions. Since $m=p(|w|)$ and $|\Delta|=|\Gamma|+|Q||\Gamma|$, the number of propositions is polynomial in $|M|+|w|$. The counter and address formulas have size polynomial in $m$, the initialization formula has size polynomial in $m$ and $n$, the local tables have size $O(|\Delta|^3)$, and the successor-consistency formulas have size polynomial in $m$ and $|\Delta|$. Hence
\[
|\varphi_{M,w}|=\operatorname{poly}(|M|+|w|),
\]
and the reduction is computable in polynomial time. By the $2$EXPTIME-hardness of acceptance for alternating exponential-space Turing machines~\cite{CHANDRA:1981cr}, agent-first \LTLf realizability, and hence synthesis, is $2$EXPTIME-hard.

\medskip
Although the reduction above is formulated under the agent-first convention, the $2$EXPTIME-hardness result also holds under the environment-first convention. Indeed, by the linear-size translations established in~\ref{app:synthesis-correspondence}, realizability under either convention reduces to realizability under the other. Hence, \LTLf synthesis is $2$EXPTIME-hard under both conventions.

\section{Complexity and Correctness of the
\AFA Construction for \LDLf}
\label{app:ldlf-afw}

We first establish that the recursive computation of the
transition function terminates, produces positive Boolean
formulas over the syntactic closure, and admits a symbolic
representation of linear size. These properties are proved
through a series of propositions and finalized in a theorem.

\begin{proposition}[Preservation of extended expressions]
\label{prop:extended-preservation}
Let $\eta$ be an extended expression. Every argument of a recursive call generated by the computation of $\delta(\eta,a)$, for $a\in 2^\Prop$, or of $\delta(\eta,\epsilon)$, is an extended expression. In particular, auxiliary expressions never occur within tests.
\end{proposition}
\begin{proof}
By induction on the depth of the recursive call. For a test $\psi?$, the new arguments are $\eta$ and either $\psi$ or $\nnf(\lnot\psi)$, where $\psi$, and hence $\nnf(\lnot\psi)$, is an \LDLf formula, since path expressions in extended expressions are those of \LDLf. In all other cases, the new arguments are built from subexpressions of the current one according to the definition of extended expressions; in particular, for iteration, they are $\eta$ and $\langle\rho\rangle\mathsf{ff}_{\langle\rho^*\rangle\eta}$, or $[\rho]\mathsf{tt}_{[\rho^*]\eta}$ for boxes.
\end{proof}

\begin{proposition}[Termination of transition computation]
\label{prop:delta-termination}
For every extended expression $\eta$ and every input
letter $a$, the recursive computations of $\delta(\eta,a)$
and $\delta(\eta,\epsilon)$ terminate.
\end{proposition}
\begin{proof}
We prove the claim by induction on a syntactic weight
$w(\eta)$. Auxiliary expressions
$\mathsf{ff}_{\psi}$ and $\mathsf{tt}_{\psi}$ have
weight $1$, independently of $\psi$.
The weight is defined as the usual syntactic size,
except that each sequencing constructor contributes
$2$ rather than $1$.
We show that every recursive call in the definition
of $\delta$ strictly decreases this weight.
For Boolean connectives, tests, and choice, this
follows directly from the definition of $w$; in particular,
$\nnf(\lnot\psi)$ has the same weight as $\psi$, since $\psi$
is in NNF.
For sequencing, the transition rules replace
$\langle\rho_1;\rho_2\rangle\eta$ by
$\langle\rho_1\rangle\langle\rho_2\rangle\eta$,
and similarly for box modalities.
The extra weight assigned to sequencing ensures
that the recursive argument has strictly smaller
weight.
For iteration, the transition rules replace
$\langle\rho^*\rangle\eta$ by recursive calls on
$\eta$ and
$\langle\rho\rangle
\mathsf{ff}_{\langle\rho^*\rangle\eta}$,
and similarly for box modalities.
Both arguments have strictly smaller weight,
since the auxiliary expression is treated as
atomic, independently of the expression appearing
in its subscript.
Finally, the rules for auxiliary expressions return
Boolean values, while those for atomic path
expressions return Boolean values or successor states without
recursively evaluating $\delta$ on them.
Thus every recursive call strictly decreases a
natural-number measure, so the computation
terminates.
Moreover, the function $e$ terminates, since every recursive
call operates on a strict syntactic subexpression of its
argument.
\end{proof}

\begin{proposition}[Closure of transition computation]
\label{prop:delta-closure}
Let $Q$ be the syntactic closure of the input
formula $\varphi_0$. For every $q\in Q$ and every
$a\in2^\Prop$ the recursive computation of
$\delta(q,a)$ returns a positive Boolean formula
over $Q$.
\end{proposition}

\begin{proof}
We prove the stronger property that every extended
expression $\eta$ encountered during the recursive
computation of $\delta(q,a)$ satisfies $e(\eta)\in Q$.
Initially, this holds because $e(q)=q\in Q$.
We proceed by induction on the recursive computation
of $\delta$, which terminates by
Proposition~\ref{prop:delta-termination}.
For Boolean connectives, tests, and choice, the
property follows from the closure rules defining $Q$.
For sequencing, the recursive argument is obtained
by replacing $\langle\rho_1;\rho_2\rangle\eta$
with $\langle\rho_1\rangle\langle\rho_2\rangle\eta$,
or analogously for boxes. Applying $e$ to these
expressions gives formulas related by the
corresponding sequencing closure rule. Hence the
property is preserved.
For iteration, consider
$\zeta=\langle\rho^*\rangle\eta$.
The recursive arguments are $\eta$ and
$\langle\rho\rangle\mathsf{ff}_{\zeta}$.
Since
$e(\zeta)=\langle\rho^*\rangle e(\eta)\in Q$,
the iteration closure rule ensures that
\[
e(\langle\rho\rangle\mathsf{ff}_{\zeta})
=
\langle\rho\rangle
\langle\rho^*\rangle e(\eta)
\in Q.
\]
The argument for $[\rho^*]\eta$ is analogous.
The rules for auxiliary expressions return Boolean
values. The rules for atomic path expressions
return $e(\eta)$ as a successor state, which belongs
to $Q$ by the inductive hypothesis.
Consequently, every atom occurring in
$\delta(q,a)$ belongs to $Q$. Since the remaining
transition rules introduce only Boolean values,
conjunctions, and disjunctions, we conclude that
$\delta(q,a)\in\mathcal B^+(Q)$.
\end{proof}

\begin{proposition}[Number of auxiliary expressions]
\label{prop:auxiliary-bound}
Let $q$ be an \LDLf formula, and let $s(q)$ denote
the number of occurrences of Kleene star in $q$.
For every $a\in2^\Prop$ the computation of
$\delta(q,a)$ generates at most $s(q)$ distinct
auxiliary expressions of the form $\mathsf{ff}_{\eta}$
or $\mathsf{tt}_{\eta}$.
\end{proposition}
\begin{proof}
Each auxiliary expression is introduced by an
iteration rule. We show that each occurrence of
Kleene star is processed with at most one distinct
expression following it.
The key observation is that the expression following
each occurrence of a path expression is fixed by
its position within the enclosing formula.

In particular, sequencing transforms
$\langle\rho_1;\rho_2\rangle\eta$ into
$\langle\rho_1\rangle\langle\rho_2\rangle\eta$.
Thus $\rho_1$ is processed with
$\langle\rho_2\rangle\eta$ following it, while
$\rho_2$, whenever reached, is processed with
$\eta$ following it. This remains true under
nested sequencing, since each decomposition
preserves the remaining expression unchanged.
Choice may lead to repeated evaluations, but
passes the same expression to both alternatives:
$\langle\rho_1+\rho_2\rangle\eta$ is processed as
$\langle\rho_1\rangle\eta$ and
$\langle\rho_2\rangle\eta$.
Tests evaluate their formulas independently and
preserve the expression following them:
$\langle\psi?\rangle\eta$ is processed by
evaluating $\psi$ and $\eta$ separately.
Finally, for iteration, consider
$
\delta(\langle\rho^*\rangle\eta,a)
=
\delta(\eta,a)
\lor
\delta(\langle\rho\rangle
\mathsf{ff}_{\langle\rho^*\rangle\eta},a).
$
The iteration rule introduces exactly one auxiliary
expression, $\mathsf{ff}_{\langle\rho^*\rangle\eta}$,
and proceeds with $\rho$. Although this auxiliary
expression contains the original starred formula,
its subscript is not recursively evaluated by
$\delta$. Consequently, the computation cannot
revisit the same occurrence of Kleene star through
its own recursive unfolding. The box case is analogous.

These observations establish, by induction on
the structure of formulas and path expressions,
that every occurrence of Kleene star is processed
with the same expression following it whenever
it is reached.
Hence each such occurrence introduces at most
one distinct auxiliary expression, proving the
bound.
\end{proof}

\begin{proposition}[Linear number of distinct transition calls]
\label{prop:linear-transition}
Let $q$ be an \LDLf formula. For every $a\in2^\Prop$
the computation of $\delta(q,a)$ generates $O(|q|)$
distinct recursive calls.
\end{proposition}

\begin{proof}
We count distinct calls, identifying repeated calls with
the same argument. By Proposition~\ref{prop:auxiliary-bound},
each occurrence of Kleene star introduces at most one
distinct auxiliary expression.
We examine the recursive calls generated by the
transition rules.
For $\mathsf{tt}$ and $\mathsf{ff}$, no recursive calls
are generated. For conjunction and disjunction, the
computation proceeds to the two component formulas.
Each component is processed independently.
For an atomic path expression $\phi$, the transition
returns either a Boolean value or $e(\eta)$ as a
successor state. In particular, it does not recursively
evaluate $\delta(e(\eta),a)$.
For a test $\psi?$, the computation evaluates the tested
formula $\psi$ and the expression $\eta$ following the
test. The former is independent of $\eta$, while the
latter is evaluated unchanged.
For choice $\rho_1+\rho_2$, the computation processes
both alternatives with the same expression $\eta$
following them. Thus choice introduces no additional
expressions beyond those associated with its two
components.

For sequencing $\rho_1;\rho_2$, the computation replaces
$\langle\rho_1;\rho_2\rangle\eta$ by
$\langle\rho_1\rangle\langle\rho_2\rangle\eta$,
and analogously for boxes. The first component is
processed with $\langle\rho_2\rangle\eta$ following it,
while the second, whenever reached, is processed with
$\eta$ following it.
These expressions are fixed by the position
of each path expression within the original
sequencing expression.

For iteration $\rho^*$, the computation evaluates
$\eta$ and processes $\rho$ with the auxiliary expression
introduced by the iteration rule. By
Proposition~\ref{prop:auxiliary-bound}, each occurrence
of Kleene star introduces at most one such expression.
Moreover, the starred formula inside the auxiliary
expression is not recursively evaluated on the current
letter.
Finally, the auxiliary expressions
$\mathsf{ff}_{\eta}$ and $\mathsf{tt}_{\eta}$ return
Boolean values and generate no further recursive
calls.

It follows that the distinct recursive calls can be
associated with occurrences of formulas and path
expressions in $q$. Each formula occurrence gives
rise to a constant number of calls, while each
path-expression occurrence is processed with the
same expression following it whenever it is reached,
as established in Proposition~\ref{prop:auxiliary-bound}.
The decomposition rules introduce only a constant
number of calls for each such occurrence, and
repeated evaluations yield identical calls.
In particular, although the expression following
a path expression may be large, it is passed
unchanged and does not give rise to additional
distinct calls.
Since $q$ contains $O(|q|)$ occurrences, the number
of distinct calls is $O(|q|)$.
\end{proof}

\begin{theorem}[Complexity of transition computation]
\label{thm:transition-complexity}
Let $\varphi$ be an \LDLf formula and let $Q$ be
its syntactic closure. For every $q\in Q$ and
$a\in2^\Prop$ the computation of $\delta(q,a)$
terminates and produces a positive Boolean formula
over $Q$.
Consequently, $\delta(q,a)$ admits a
symbolic representation of size $O(|q|)$
by sharing common subexpressions.
\end{theorem}

\begin{proof}
Termination and closure follow from
Propositions~\ref{prop:delta-termination}
and~\ref{prop:delta-closure}, respectively.
By Proposition~\ref{prop:linear-transition},
the computation generates $O(|q|)$ distinct
recursive calls.
By computing each distinct call only once and
sharing its result, repeated computations are
avoided. Since each transition rule introduces
at most a constant number of Boolean connectives,
the resulting symbolic representation has
size $O(|q|)$.
\end{proof}

\paragraph{Correctness of the \AFA for \LDLf}
We now prove that the \AFA constructed from an \LDLf
formula recognizes exactly the traces satisfying the
formula. The proof proceeds by induction on the length
of the remaining trace, using a subsidiary induction
on the recursive computation of the transition function.
To handle Kleene star, we introduce a semantics for
auxiliary expressions that distinguishes the current
position from subsequent positions, and establish
the properties needed for the induction.

Let $L_q$ denote the language accepted by $\mathcal A_\varphi$
from state $q$. Recall that $\epsilon\in L_q$ iff $q\in F$,
and $au\in L_q$ iff $\delta(q,a)$ is satisfied by the truth
assignment that makes each state $q'$ true exactly when
$u\in L_{q'}$.

For the correctness proof, we extend the semantics to the auxiliary
expressions. Fix a trace $\pi$ and a reference position $i$. At $i$,
$\mathsf{ff}_{\eta}$ is false and $\mathsf{tt}_{\eta}$ is true.
At any $j>i$, both have the meaning of $e(\eta)$ at $j$.
All other constructs are interpreted as usual, keeping the reference
position $i$ fixed. Since path expressions contain no auxiliary
expressions, the path relation $R^\pi_\rho$ is unchanged.
We write $\pi,j\models_i\xi$ for satisfaction of an extended
expression $\xi$ at position $j$ with reference position $i$ fixed.
For ordinary \LDLf formulas this agrees with the usual semantics.
Observe that path relations are forward-moving: $(j,k)\in R^\pi_\rho$
implies $k\geq j$.

\begin{lemma}[Expansion beyond the reference position]
\label{lem:ldlf-expansion}
For every extended expression $\xi$, trace $\pi$, reference position $i$,
and $j>i$,
\[
 \pi,j\models_i\xi\ \Longleftrightarrow\ \pi,j\models e(\xi).
\]
\end{lemma}
\begin{proof}
By structural induction on $\xi$. For auxiliary expressions the
assertion holds by definition, since $j>i$; for $\mathsf{tt}$,
$\mathsf{ff}$, and Boolean connectives it is immediate. For
$\langle\rho\rangle\eta$ and $[\rho]\eta$, every $k$ with
$(j,k)\in R^\pi_\rho$ satisfies $k\geq j>i$, so the induction hypothesis
applies to $\eta$ at $k$.
\end{proof}

\begin{lemma}[Positive-length iteration]
\label{lem:ldlf-positive-star}
For any forward-moving path relation $R$ and positions $i<j$,
\[
 (i,j)\in R^*\quad\Longleftrightarrow\quad
 \exists k>i\;((i,k)\in R\ \land\ (k,j)\in R^*).
\]
In particular, this holds for $R=R^\pi_\rho$.
\end{lemma}
\begin{proof}
For the forward implication, take a finite sequence
$i=k_0\leq k_1\leq\cdots\leq k_m=j$ witnessing $(i,j)\in R^*$.
As $j>i$, at least one step is positive.  Remove the zero-length
steps before the first positive step; they leave the current position
unchanged.  That first positive step is now $(i,k)\in R$ with $k>i$;
the remaining steps witness $(k,j)\in R^*$.  Conversely, concatenate
the given $R$-step and $R^*$-execution.
\end{proof}

\begin{lemma}[Extended star unfolding]
\label{lem:ldlf-star-unfold}
Fix a trace $\pi$ and reference position $i$.
For every extended expression $\eta$ and path expression $\rho$,
\begin{align*}
 \pi,i\models_i\langle\rho^*\rangle\eta
 &\Longleftrightarrow
 \pi,i\models_i\bigl(\eta\vee
       \langle\rho\rangle
       \mathsf{ff}_{\langle\rho^*\rangle\eta}\bigr),\\
 \pi,i\models_i[\rho^*]\eta
 &\Longleftrightarrow
 \pi,i\models_i\bigl(\eta\wedge
       [\rho]\mathsf{tt}_{[\rho^*]\eta}\bigr).
\end{align*}
\end{lemma}

\begin{proof}
For the diamond, an execution of $\rho^*$ either ends at $i$,
which requires $\eta$ at $i$, or ends at some $j>i$.
By Lemma~\ref{lem:ldlf-positive-star}, the latter case holds
exactly when there is a $k>i$ with
$(i,k)\in R^\pi_\rho$ and
$\pi,k\models_i\langle\rho^*\rangle\eta$.
By Lemma~\ref{lem:ldlf-expansion}, the last condition is
equivalent to
$\pi,k\models_i\mathsf{ff}_{\langle\rho^*\rangle\eta}$.
At $k=i$ this auxiliary expression is false, so the second case
is precisely
$\langle\rho\rangle
\mathsf{ff}_{\langle\rho^*\rangle\eta}$
at $i$.

For the box, $[\rho^*]\eta$ requires $\eta$ at $i$ and at all
positive-length $\rho^*$ endpoints.
The same positive-length factorization says that the latter
requirement is equivalent to
$[\rho]\mathsf{tt}_{[\rho^*]\eta}$:
at a positive-length $\rho$ endpoint $k$ the auxiliary
expression means $e([\rho^*]\eta)$, hence
$[\rho^*]\eta$ by Lemma~\ref{lem:ldlf-expansion}, while at $k=i$ it is
automatically true.
This proves both equivalences.
\end{proof}

\paragraph{One-step correctness}
For a valuation $V:Q\to\{\bot,\top\}$, let $\widehat V$ denote its extension to $\mathcal B^+(Q)$, evaluating conjunctions and disjunctions according to their usual Boolean semantics.

\begin{lemma}[One-step correctness]
\label{lem:ldlf-onestep}
Fix $1\leq i\leq n$ and set
$V_i(q)=\top$ exactly when $\pi,i+1\models q$.
For every $q\in Q$, for $\xi=q$ and for every extended expression
$\xi$ occurring as an argument of a recursive call during the
computation of $\delta(q,\pi_i)$, we have
\[
 \widehat V_i\bigl(\delta(\xi,\pi_i)\bigr)=\top
 \quad\Longleftrightarrow\quad \pi,i\models_i\xi.
\]
\end{lemma}
\begin{proof}
We induct on the well-founded recursive-call relation of $\delta$.
For $\mathsf{tt}$, $\mathsf{ff}$, conjunction, and disjunction,
the assertion follows from the transition equations and the
subsidiary induction hypotheses.

For an atomic path $\phi$, if $\pi_i\not\models\phi$, the diamond
transition is $\bot$ and the box transition is $\top$, exactly as
required.  Otherwise each transition returns the successor-state atom
$e(\eta)\in Q$.  Consequently,
\[
 \widehat V_i\bigl(\delta(\langle\phi\rangle\eta,\pi_i)\bigr)
 =V_i(e(\eta))=\top
 \ \Longleftrightarrow\
 \pi,i+1\models e(\eta)
 \ \Longleftrightarrow\
 \pi,i+1\models_i\eta,
\]
where the last equivalence is
Lemma~\ref{lem:ldlf-expansion}.  This is exactly the diamond
semantics because $\phi$ consumes one letter.  The box case is
identical when $\pi_i\models\phi$.

For a test $\psi?$, the diamond rule computes
$\delta(\psi,\pi_i)\wedge\delta(\eta,\pi_i)$; by the subsidiary
induction hypotheses this holds precisely when the test and
continuation both hold at $i$.  The box rule computes
$\delta(\operatorname{nnf}(\neg\psi),\pi_i)\vee\delta(\eta,\pi_i)$,
which is true precisely when the test fails or the continuation
holds.
Here $\psi$ is an ordinary \LDLf formula, by
Proposition~\ref{prop:extended-preservation}. Hence its NNF negation has the
complementary semantics.

For sequencing, the recursive arguments
$\langle\rho_1\rangle\langle\rho_2\rangle\eta$ and
$[\rho_1][\rho_2]\eta$ are equivalent, respectively, to
$\langle\rho_1;\rho_2\rangle\eta$ and
$[\rho_1;\rho_2]\eta$ by relational composition.
The subsidiary induction hypothesis applies to these recursively
computed expressions, whether or not they are literal syntactic
subformulas; they are the decompositions represented by the
syntactic closure.

For diamond iteration put $\zeta=\langle\rho^*\rangle\eta$.
The rule is
\[
 \delta(\zeta,\pi_i)=\delta(\eta,\pi_i)\vee
 \delta(\langle\rho\rangle\mathsf{ff}_{\zeta},\pi_i).
\]
By the subsidiary induction hypotheses, the right-hand side
has the truth value of
$\eta\vee\langle\rho\rangle\mathsf{ff}_{\zeta}$ at $i$
relative to reference $i$.  By
Lemma~\ref{lem:ldlf-star-unfold}, this is precisely the
truth value of $\zeta$.  Crucially, no induction hypothesis is
used for $\zeta$ itself at position $i$: the recursive call is on
the smaller extended expression
$\langle\rho\rangle\mathsf{ff}_{\zeta}$, and $\zeta$ is restored
as a state only after an atomic path consumes a letter.
For box iteration, with $\zeta=[\rho^*]\eta$, the rule
\[
 \delta(\zeta,\pi_i)=\delta(\eta,\pi_i)\wedge
 \delta([\rho]\mathsf{tt}_{\zeta},\pi_i)
\]
represents $\eta\wedge[\rho]\mathsf{tt}_{\zeta}$ by the
subsidiary induction hypotheses; this is equivalent to $\zeta$
by Lemma~\ref{lem:ldlf-star-unfold}.

Finally, the auxiliary expressions $\mathsf{ff}_{\eta}$ and
$\mathsf{tt}_{\eta}$ evaluate to false and true at the reference
position, exactly matching their transition values $\bot$ and
$\top$.  These cases exhaust the recursive equations and complete
the subsidiary induction.
\end{proof}

\begin{lemma}[Empty-suffix correctness]
\label{lem:ldlf-empty}
For every $q\in Q$ and $i>n$,
\[
 \delta(q,\epsilon)=\top\quad\Longleftrightarrow\quad
 \pi,i\models q.
\]
\end{lemma}
\begin{proof}
We prove the stronger assertion
$\delta(\xi,\epsilon)=\top$ iff $\pi,i\models_i\xi$
for every extended expression encountered during a recursive
transition computation, by induction on the same well-founded
recursive-call relation.  Atomic paths cannot consume a letter:
$\delta(\langle\phi\rangle\eta,\epsilon)=\bot$ and
$\delta([\phi]\eta,\epsilon)=\top$.  Boolean values, Boolean
connectives, tests, choice, sequencing, and auxiliary expressions
follow exactly as in Lemma~\ref{lem:ldlf-onestep}, with
Boolean values instead of successor-state valuations.  For iteration,
Lemma~\ref{lem:ldlf-star-unfold} applies; there are no
positive-length executions from $i>n$, so the diamond auxiliary
term is false and the box auxiliary term is true.  Hence both starred
modalities have the value of their continuation at $i$.  For ordinary
$q$, the extended semantics agrees with ordinary semantics.
\end{proof}

\begin{theorem}[Correctness of the alternating automaton]
\label{thm:afa-correctness}
For every \LDLf formula $\varphi$, finite trace $\pi$ (including
$\epsilon$), state $q\in \CL_\varphi$, and position $i\geq1$,
\[
 \pi[i]\in L_q\quad\Longleftrightarrow\quad\pi,i\models q.
\]
In particular, $\pi\in L(\mathcal A_\varphi)$ if and only if
$\pi,1\models\varphi$.
\end{theorem}
\begin{proof}
We induct on the length of the remaining suffix $\pi[i]$.
If $\pi[i]=\epsilon$, the language equation for the AFA gives
\[
 \epsilon\in L_q\iff q\in F\iff\delta(q,\epsilon)=\top,
\]
which is equivalent to $\pi,i\models q$ by
Lemma~\ref{lem:ldlf-empty}.

For $i\leq n$, assume the assertion for all states at position
$i+1$.  Let $W_i(q')=\top$ iff $\pi[i+1]\in L_{q'}$.
By the primary induction hypothesis, $W_i(q')=\top$ iff
$\pi,i+1\models q'$, so $W_i$ is exactly the valuation $V_i$
of Lemma~\ref{lem:ldlf-onestep}.  By the language equation
for alternating transitions and that lemma,
\[
 \begin{aligned}
 \pi[i]\in L_q
 &\iff \widehat W_i(\delta(q,\pi_i))=\top\\
 &\iff \pi,i\models_i q\\
 &\iff \pi,i\models q.
 \end{aligned}
\]
The last equivalence holds because $q$ is an ordinary \LDLf
formula.  This completes the primary induction; take $q=\varphi$
and $i=1$ for the stated language equivalence.
\end{proof}

\section*{Declaration of gen-AI and AI-assisted technologies in the manuscript preparation process}
\noindent
During the preparation of this work, the authors used %
generative AI tools to improve the presentation of the manuscript and to double-check notation and proofs. The authors reviewed and edited the output as needed and take full responsibility for the content of the published article.

\section*{Acknowledgments}
\noindent
This work was supported by the ERC Advanced Grant WhiteMech (No. 834228), by EU Horizon euroFMX (ID: 101299128), and by the UKRI Erlangen AI Hub on Mathematical and Computational Foundations of AI (No. EP/Y028872/1).

\bibliographystyle{abbrv}
\bibliography{references}

\end{document}